\documentclass[11pt]{article}
\usepackage[margin=1in]{geometry}
\usepackage{graphicx}
\usepackage{amsmath,amssymb,amsthm,mathtools,bm}
\usepackage{booktabs,array,longtable}
\usepackage[dvipsnames]{xcolor}
\usepackage[round,authoryear]{natbib}
\usepackage{enumitem}
\usepackage{aliascnt}
\usepackage{pgfplots}
\pgfplotsset{compat=1.18}
\usepgfplotslibrary{groupplots}
\usepackage[colorlinks=true,linkcolor=blue!50!black,citecolor=blue!50!black,urlcolor=blue!50!black]{hyperref}
\usepackage[capitalise]{cleveref}
\crefname{fact}{Fact}{Facts}\Crefname{fact}{Fact}{Facts}
\crefname{assumption}{Assumption}{Assumptions}\Crefname{assumption}{Assumption}{Assumptions}

\newtheorem{theorem}{Theorem}[section]
\newcommand{\sharedthm}[2]{\newaliascnt{#1}{theorem}\newtheorem{#1}[#1]{#2}\aliascntresetthe{#1}}
\sharedthm{proposition}{Proposition}
\sharedthm{lemma}{Lemma}
\sharedthm{corollary}{Corollary}
\theoremstyle{definition}
\sharedthm{definition}{Definition}
\sharedthm{assumption}{Assumption}
\sharedthm{fact}{Fact}
\theoremstyle{remark}
\sharedthm{remark}{Remark}

\newcommand{\R}{\mathbb{R}}
\newcommand{\E}{\mathbb{E}}

\newcommand{\tr}{\operatorname{tr}}
\newcommand{\sym}{\operatorname{sym}}
\newcommand{\eps}{\varepsilon}
\newcommand{\ip}[2]{\langle #1,#2\rangle}
\newcommand{\norm}[1]{\lVert #1\rVert}
\title{A Matrix Gordon Inequality for Non-Convex Min--Max Problems\\ via Nested Gibbs Measures}
\author{David Bosch \\ \texttt{\href{mailto:david@davidbosch.net}{David@davidbosch.net}}}
\date{December 2026}

\begin{document}
\maketitle

\begin{abstract}
Gordon's Gaussian min--max theorem compares $\min_R\max_L[\,\tr(L^\top XR)+f(L,R)]$, with $X$ being a Gaussian matrix, to an
auxiliary problem driven by independent Gaussian vectors. One direction holds on arbitrary compact sets. The other, the
convex Gaussian min--max theorem, needs convexity. We study the \emph{matrix} version, in which $L\in\R^{n\times k}$ and
$R\in\R^{p\times k}$ are coupled through a full $k\times k$ Gram matrix. This is the structure of multi-index models and of
time-discretised training trajectories. We assume neither convexity nor anything about the number or arrangement of the
optimisers. Our main tool is a two-level nested Gibbs measure: a soft-max over $L$ inside a soft-min over $R$. It is a
two-level Ruelle cascade in min--max form. On Gram shells the interpolation derivative is exactly
$\frac{\beta nm}2\E\langle\Pi\rangle$, where $\Pi=\ip{\Gamma_L^{12}-Q_L}{\Gamma_R^{12}-Q_R}_F$ involves only pairs of solutions with
different outer replicas, weighted by the product of their displacements. For $k=1$ this reproves Gordon's inequality on
arbitrary compact sets, with an exact gap formula and an equality criterion. For $k>1$, $\Pi$ has a skew (rotational)
part with no sign. We locate it. Within a single basin it is $O(1)$ under concentration hypotheses on the nested measure. Pairs of
distinct saddle points contribute exactly through a level-crossing formula that does not depend on the temperatures. We then
perturb only the outer level and use Panchenko's synchronization of Ghirlanda--Guerra arrays. This shows that the skew part
vanishes asymptotically, and gives an asymptotic matrix Gordon inequality on Gram shells for every $k$. An explicit example
shows that no finite-$n$ version exists for $k\ge2$. The inequality extends to general compact sets, with the inner Gram matrix
maximised outside. An exact off-shell identity, with a matrix analogue of Gordon's $\gamma$-term, shows why it cannot be moved
inside. Numerical experiments confirm the identities and the predicted scalings. All rigorous results are formalised in Lean~4, with Panchenko's synchronization theorem as an explicit hypothesis.
\end{abstract}

\tableofcontents

\section{Introduction}\label{sec:intro}

Let $X\in\R^{n\times p}$ have i.i.d.\ $\mathcal N(0,1/p)$ entries. Let $\mathcal I_L$ and $\mathcal I_R$ be index sets, and $f$ a
deterministic function. Consider the random min--max value
\begin{equation}\label{eq:intro-V}
V=\min_{R\in\mathcal I_R}\max_{L\in\mathcal I_L}\big[\tr(L^\top XR)+f(L,R)\big].
\end{equation}
First take $k=1$, so that $L=\ell\in\R^n$ and $R=r\in\R^p$ are vectors and $\tr(L^\top XR)=\ell^\top Xr$. Gordon's min--max theorem
\citep{gordon1985,gordon1988}, in the general form of \citet[Thms.~1 and~3(i)]{thrampoulidis2015}, compares $V$ with an \emph{auxiliary} value $V_{\rm aux}$. In $V_{\rm aux}$ the bilinear term $\ell^\top Xr$ is replaced
by $p^{-1/2}(|\ell|\,g^\top r+|r|\,h^\top\ell)$, where $g\in\R^p$ and $h\in\R^n$ are independent standard Gaussian vectors. The comparison
holds for arbitrary compact index sets and arbitrary continuous $f$, and reads $\mathbb P(V<c)\le2\,\mathbb P(V_{\rm aux}\le c)$ for every
$c$. A variant adds an independent term $p^{-1/2}\gamma|\ell||r|$, with $\gamma\sim\mathcal N(0,1)$, to the original objective. Then the original
value is stochastically larger than the auxiliary one. (Without this term the original value is not larger in law. Take singletons $\{\ell\},\{r\}$ with $|\ell|^2=n$, $|r|^2=p$,
and $f=0$. Then $V$ has variance $|\ell|^2|r|^2/p=n$ and the auxiliary value has variance $2n$.) The convex Gaussian min--max theorem (CGMT)
\citep{stojnic2013,thrampoulidis2015,thrampoulidis2018} adds the reverse inequality when the sets are convex and $f$ is convex--concave.
Together these results are a standard tool for exact asymptotics of convex M-estimators \citep{salehi2019,miolane2021}. The one-sided
bound alone gives lower bounds for non-convex problems.

\paragraph{Matrix variables.} In many problems the natural variables are matrices with $k>1$ columns, coupled through
their full $k\times k$ Gram matrices $L^\top L/n$ and $R^\top R/p$. Examples are multi-index and multi-class models, where the
weights form a $p\times k$ matrix, and the time-discretised trajectories of training algorithms, where the $k=2M$ columns are the
fields at the $M$ time steps and their conjugates \citep{frozendynamics}. Such problems are usually reduced to the scalar theorem
through norms or low-dimensional projections \citep{thrampoulidis2020multiclass}, or are treated by AMP instead \citep{loureiro2021}. The matrix analogue of Gordon's
auxiliary process is
\[
p^{-1/2}\big[\tr(g^\top R|L|)+\tr(h^\top L|R|)\big],\qquad |L|=(L^\top L)^{1/2},
\]
with $g\in\R^{p\times k}$, $h\in\R^{n\times k}$ standard Gaussian. Under strict convexity--concavity, the expected optimal values of the original and auxiliary problems are equal \citep[Cor.~1]{bosch2025}. This raises a basic question: does Gordon's inequality hold for matrix
variables on arbitrary compact sets, without convexity?

\paragraph{The obstruction.} Gordon's inequality comes from a Gaussian comparison. One interpolates between the two processes
and checks the sign of the difference of their covariances on the relevant pairs of points. We call two such points
$(L^1,R^1)$ and $(L^2,R^2)$ \emph{replicas}. For $k=1$ and points on spheres the covariance difference is
$(\ip{\ell^1}{\ell^2}-|\ell^1||\ell^2|)(\ip{r^1}{r^2}-|r^1||r^2|)$. This is a product of two non-positive factors, so it is
non-negative. For $k>1$ the cross-Gram matrices $\Gamma_L^{12}=L^{1\top}L^2/n$ and $\Gamma_R^{12}=R^{1\top}R^2/p$ are not symmetric. On
sets of fixed Gram matrix the comparison involves $\ip{\Gamma_L^{12}-Q_L}{\Gamma_R^{12}-Q_R}_F$. Its symmetric part is still
non-negative. Its skew part, $\ip{\operatorname{skew}\Gamma_L^{12}}{\operatorname{skew}\Gamma_R^{12}}_F$, has no sign (\cref{lem:mcs}). It
measures the relative rotation of the frames of the two replicas. This is a direction in which $\tr(L^\top XR)$ is invariant
and the auxiliary process is not.

\paragraph{Approach.} We replace the min--max by a smooth version built from two nested Gibbs measures. For fixed $R$, the
\emph{inner} measure weights each $L$ by $e^{\beta H(L,R)}$, where $H$ is the objective and $\beta>0$ is an inverse temperature. As
$\beta\to\infty$ it concentrates on the maximisers, so it is a soft-max. Let $Z_R$ be its normalising sum. The \emph{outer} measure
weights each $R$ by $Z_R^{-m}$ with $m>0$. This is a soft-min of the inner soft-max, at inverse temperature $\beta m$. In the
language of spin glasses this is a two-level Ruelle cascade, as in Guerra's replica-symmetry-breaking interpolation
\citep{ruelle1987,guerra2003,aizenman2003}. Here it is arranged so that the $L$-replicas are nested inside the $R$-replicas, which is
the natural form for a min--max.

\paragraph{Results.}
\begin{enumerate}[label=(\arabic*),nosep]
\item \emph{An exact identity} (\cref{prop:rsb}). On sets with a fixed Gram matrix, the derivative of the nested free energy along
the interpolation is $\frac{\beta nm}2\E\langle\Pi\rangle_t$. The diagonal terms and the terms with the same outer replica cancel
exactly. So only pairs with \emph{different} outer replicas contribute, weighted by the product of their displacements on the
two sides.
\item \emph{The scalar case} (\cref{thm:rsb,cor:rsb-gap}). For $k=1$, $\Pi\ge0$. This reproves Gordon's inequality on arbitrary
compact sets, with an exact gap formula at finite temperature. It also gives an equality criterion without convexity:
near-optimal solutions from independent outer replicas must not be far apart on both sides at once.
\item \emph{Locating the skew term} (\cref{lem:skewdec,cor:intra,prop:crossing,cor:spacing}). An exact decomposition shows that,
under concentration hypotheses on a single basin of the nested measure, the skew contribution is $O(1)$. After division by $n$
it is $O(1/n)$. Pairs of distinct saddle points enter through an exact zero-temperature level-crossing identity that does not
depend on $\beta$ or $m$. They therefore matter only when their values are within $O(1)$ of each other with positive
density. This is the glassy regime.
\item \emph{An asymptotic matrix Gordon inequality} (\cref{thm:mgordon}). For every $k$, all compact subsets of sets of fixed
Gram matrix, and every $f$ with a uniform modulus of continuity at scale $n$, $\liminf_n\frac1n(\E V_1-\E V_0)\ge0$. Here $V_1$ is
the original value and $V_0$ the auxiliary one. The skew term is removed by perturbing the outer level alone, together with
Panchenko's synchronization of Ghirlanda--Guerra arrays (\cref{thm:panchenko}).
\item \emph{Sharpness} (\cref{prop:counter}). For $k\ge2$ the inequality is false at finite $n$, by an explicit amount of order one.
\item \emph{Off the shells} (\cref{thm:offshell,lem:offshell}). The inequality holds on general compact sets, with the inner Gram
matrix maximised outside the minimum over $R$. An exact identity with a matrix analogue of Gordon's $\gamma$-term shows that
the symmetric part loses its sign when the inner Gram matrix varies.
\end{enumerate}

\paragraph{Relation to the companion paper.} \citet{frozendynamics} treats training dynamics by a \emph{frozen} Gaussian
comparison. There the auxiliary process is linear, with covariance fixed at deterministic order parameters $Q$. An explicit
Onsager term $\tr(LS_LL^\top)+\tr(RS_RR^\top)$ compensates for the reaction of the environment. For convex--concave problems, and for
gradient descent (where causality replaces convexity), the saddle point is unique and the comparison is two-sided. On a set of
fixed Gram matrix the Onsager term is constant, and the frozen interpolation reduces to the interpolation $H_t$ studied here
(\cref{rem:frozen}). The present paper deals with the case the frozen comparison cannot handle: static problems with many
optimisers, where the comparison necessarily involves all pairs of them. Neither paper uses the other in a proof.

\paragraph{Formal verification.} All rigorous results of this paper have been formally verified in Lean~4 \citep{deMoura2021Lean4} with Mathlib \citep{mathlib2020}, with no
\texttt{sorry} and no added axioms (\cref{fact:sync} enters as an explicit hypothesis). A map from the results of this paper to
the Lean files is in the accompanying repository.\footnote{\url{https://github.com/DBosch0/Gaussian-Comparison-Formalization}.}

\paragraph{Organisation.} \Cref{sec:lit} discusses related work. \Cref{sec:setting} introduces the setting, the auxiliary
processes, and a $k=2$ example used throughout (\cref{sec:orbit}). \Cref{sec:two-level} proves the two-level identity and the
scalar results. \Cref{sec:skew} explains why the skew term is an obstruction and locates it. \Cref{sec:mgordon} proves the
asymptotic matrix Gordon inequality, and shows with a finite-$n$ counterexample (\cref{sec:counter}) that it is sharp.
\Cref{sec:offshell} treats general compact sets. \Cref{sec:discussion} reports numerical checks and discusses open problems,
and \cref{sec:conclusion} concludes. Longer proofs are in \cref{app:proofs}, and the synchronization argument is in
\cref{app:sync}.

\section{Related work}\label{sec:lit}

\paragraph{Gaussian comparison and the CGMT.} Gordon's min--max comparison \citep{gordon1985,gordon1988} goes back to Slepian's
lemma \citep{slepian1962}. Its convex form, the CGMT \citep{stojnic2013,thrampoulidis2015,thrampoulidis2018}, adds the reverse
inequality under convexity--concavity on compact convex sets. Recent work extends the pair of comparison processes to rows that are
independent but not identically distributed \citep{akhtiamov2025} and to repeated features \citep{bosch2025}. The latter includes a matrix (trace) form with $k$ columns, which compares expected values under
strict convexity--concavity. Problems with several weight vectors are usually reduced to the scalar theorem \citep{thrampoulidis2020multiclass},
or are treated by AMP instead \citep{loureiro2021}. These comparison theorems all use the norm-based auxiliary process, and their two-sided
statements need convexity. The present paper drops convexity; the counterexample of \cref{prop:counter} lives on non-convex sets. Universality in the distribution of $X$
\citep{hanshen2023,montanari2022universality,hulu2023} is not addressed here. For dynamics, where the variables are matrices but the
saddle point is unique, see \citet{frozendynamics} and the references there.

\paragraph{Interpolation and cascades.} The two-level identity of \cref{prop:rsb} is a Guerra-type interpolation
\citep{guerra2002,guerra2003} with a two-level Ruelle cascade \citep{ruelle1987,aizenman2003,talagrand2006,panchenko2014}, in a
min--max arrangement. Its key feature is that its only level sits at the diagonal of the shell. This is why the remainder keeps
a sign for $k=1$ (\cref{rem:rsb}(c)).

\paragraph{Vector spins and synchronization.} For $k>1$ the overlap matrices are not symmetric a priori, as in Potts and vector
spin glasses. There, a perturbation that enforces the Ghirlanda--Guerra identities \citep{ghirlanda1998} forces the overlaps of
different coordinates to be synchronized, and in particular symmetric
\citep{panchenko2013ultra,panchenko2015,panchenko2018potts,panchenko2018vector}; see also \citet{mourrat2023vector}. We apply this
mechanism to the outer level only. The outer marginal of the nested measure is an ordinary Gibbs measure, so the perturbation
stays convex, and the min--max structure is never perturbed.

\paragraph{Bipartite and multi-species models.} A matching upper bound in the glassy regime would be a min--max counterpart of
the bipartite problem \citep{barra2015,batessohn2022,mourrat2021nonconvex,mourrat2023vector,chenmourrat2025}. For the \emph{joint}
free energy, with one Gibbs measure over both species, there has been major recent progress.
\begin{itemize}[nosep]
\item The free energy of the bipartite spherical SK model was obtained earlier, at high temperature by \citet{auffingerchen2014}
and at every temperature by \citet{baiklee2020}.
\item For the bipartite model with $\xi(A)=A_{11}A_{22}$, \citet{mourrat2021nonconvex} showed that the natural conjectured limit is an
upper bound and that the relevant Hamilton--Jacobi non-linearity is non-convex. \citet{chenmourrat2025} showed that, if the limit
exists, it is a critical value of the associated functional. Simple variational formulas involving that functional were already
known to be invalid in general.
\item In 2026 the limit was identified without any convexity assumption: for multi-species Ising and spherical models
\citep{chenissamourrat2026,chenmourrat2026spherical,boursiermourrat2026}, for the Hopfield model via its bipartite Ising--spherical
representation \citep{ali2026hopfield}, and for vector spins, where the limit was shown to exist
\citep{ho2026} and then identified \citep{chenhoissa2026}. For multi-species models the limit is a sup--inf in which the order of
Parisi's formula is reversed (with external fields, an ``uninverted'' infimum over Brownian martingales). The lower bound comes
from the Hopf formula for a Hamilton--Jacobi equation, which replaces Guerra's interpolation, and it needs a convex initial
condition. Convexity holds in a transport sense for centred Ising spins \citep{chenissamourrat2026} and for all external fields in
the spherical model \citep{chenmourrat2026spherical}. With Ising spins and external fields it is obtained by fixing the
magnetisation \citep{boursiermourrat2026}. For vector spins the limit is a minimum over empirical measures of a relative entropy
plus the solution of a Hamilton--Jacobi equation.
\end{itemize}
These results concern positive-temperature joint free energies with product reference measures. They do not cover a minimum
over one species of a maximum over the other, with an arbitrary $f$ on Gram shells. So they do not directly give the bound we
would need in the glassy regime (\cref{rem:remaining}).

\section{Setting}\label{sec:setting}

\paragraph{Dimensions and data.} Let $p\to\infty$ with $n=\alpha p$ for a fixed $\alpha>0$, and let $X\in\R^{n\times p}$ have i.i.d.\
$\mathcal N(0,1/p)$ entries. Fix $k\ge1$ with $n,p\ge k$, so that the Gram shells below are non-empty. The variables are
$L\in\R^{n\times k}$ and $R\in\R^{p\times k}$. We write $x=(L,R)$ for a point and
\[
Z(x)=\tr(L^\top XR)=\sum_{i\le n}\sum_{j\le p}\sum_{a\le k}L_{ia}X_{ij}R_{ja}
\]
for the bilinear Gaussian process. Two conventions on $\alpha$ are used.
\begin{itemize}[nosep]
\item In the exact finite-$n$ statements (\cref{sec:two-level,sec:skew}), $\alpha$ denotes the exact ratio $n/p$. This makes the two
auxiliary processes below coincide on the shells.
\item In the asymptotic statements (\cref{sec:mgordon,sec:offshell}), $p\to\infty$ along a sequence with $n/p\to\alpha$, and the frozen
process $\Psi_Q$ below is defined with $\sqrt{n/p}$ in place of $\sqrt\alpha$. For rational $\alpha$ one can take $n=\alpha p$ exactly.
The limit $\alpha$ enters only through constants.
\end{itemize}

\paragraph{Matrix notation.} For two points $x=(L,R)$ and $y=(L',R')$ the \emph{cross-Gram matrices} are the $k\times k$ matrices
\[
\Gamma_L^{xy}=\tfrac1nL^\top L',\qquad \Gamma_R^{xy}=\tfrac1pR^\top R'.
\]
They are not symmetric in general. On the diagonal we write $\Gamma_L(x)=\Gamma_L^{xx}$ and $\Gamma_R(x)=\Gamma_R^{xx}$; these are symmetric
and positive semi-definite. For square matrices $A,B$ we write
\begin{itemize}[nosep]
\item $\sym A=\frac12(A+A^\top)$ and $\operatorname{skew}A=\frac12(A-A^\top)$, so that $A=\sym A+\operatorname{skew}A$;
\item $\ip AB_F=\tr(A^\top B)=\sum_{a,b}A_{ab}B_{ab}$ for the Frobenius inner product, and $\norm\cdot_F$ for the Frobenius norm;
\item $\norm\cdot$ for the Euclidean norm of vectors and the operator norm of matrices;
\item $A\succeq0$ ($A\succ0$) if $A$ is symmetric positive semi-definite (positive definite).
\end{itemize}
A symmetric and a skew matrix are always Frobenius-orthogonal: $\ip{\sym A}{\operatorname{skew}B}_F=0$. For a real number $a$ we write
$a_-=\max(-a,0)$ for its negative part.

\paragraph{Gram shells.} For $Q_L,Q_R\succ0$ the \emph{Gram shells} are the sets of points with a fixed Gram matrix:
\[
\mathbb S_L=\mathbb S_L(Q_L)=\{L\in\R^{n\times k}:L^\top L=nQ_L\},\qquad \mathbb S_R=\mathbb S_R(Q_R)=\{R\in\R^{p\times k}:R^\top R=pQ_R\}.
\]
For $k=1$ and $Q=1$ these are spheres of radius $\sqrt n$ and $\sqrt p$. The index sets $\mathcal I_L,\mathcal I_R$ will be subsets of the
shells, except in \cref{sec:offshell}.

\subsection{The auxiliary processes}\label{sec:gordon}
Let $g\in\R^{p\times k}$ and $h\in\R^{n\times k}$ have i.i.d.\ $\mathcal N(0,1)$ entries, independent of $X$. Put $\hat A=Q_L^{1/2}$ and
$\hat B=Q_R^{1/2}$. We use two auxiliary processes. The \emph{frozen} auxiliary process has its covariance fixed at $Q$:
\[
\Psi_Q(x)=\sqrt\alpha\tr(g^\top R\hat A)+\tr(h^\top L\hat B).
\]
The matrix \emph{Gordon} process uses the actual Gram matrices of the point:
\[
\Psi_{\rm Gor}(x)=p^{-1/2}\big[\tr(g^\top R|L|)+\tr(h^\top L|R|)\big],\qquad |L|=(L^\top L)^{1/2}=\sqrt n\,\Gamma_L(x)^{1/2},
\]
and likewise $|R|=\sqrt p\,\Gamma_R(x)^{1/2}$. Equivalently,
\[
\Psi_{\rm Gor}(x)=\sqrt{n/p}\,\tr\big(g^\top R\,\Gamma_L(x)^{1/2}\big)+\tr\big(h^\top L\,\Gamma_R(x)^{1/2}\big).
\]
On $\mathbb S_L\times\mathbb S_R$ we have $\Gamma_L(x)=Q_L$ and $\Gamma_R(x)=Q_R$, so $\Gamma_L(x)^{1/2}=\hat A$ and $\Gamma_R(x)^{1/2}=\hat B$, and the two processes
coincide. The frozen form is linear in $x$. This is what makes the covariance computation below exact. The Gordon form
$\Omega_{\rm Gor}=\Psi_{\rm Gor}+f$ is the auxiliary problem used off the shells (\cref{thm:offshell}).

Every comparison in this paper rests on the difference between the covariances of $Z$ and of $\Psi_Q$. The next lemma computes it.

\begin{lemma}[Covariances]\label{lem:cov}
For all $x=(L,R)$ and $y=(L',R')$,
\[
\E[Z(x)Z(y)]=n\ip{\Gamma_L^{xy}}{\Gamma_R^{xy}}_F,\qquad \E[\Psi_Q(x)\Psi_Q(y)]=n\ip{Q_L}{\Gamma_R^{xy}}_F+n\ip{\Gamma_L^{xy}}{Q_R}_F .
\]
Consequently the covariance difference $D(x,y):=\E[Z(x)Z(y)]-\E[\Psi_Q(x)\Psi_Q(y)]$ is
\begin{equation}\label{eq:D}
D(x,y)=n\ip{\Gamma_L^{xy}-Q_L}{\Gamma_R^{xy}-Q_R}_F-n\ip{Q_L}{Q_R}_F .
\end{equation}
\end{lemma}
\begin{proof}
\emph{The process $Z$.} We have $Z(x)=\sum_{i,j}X_{ij}\sum_aL_{ia}R_{ja}$, and the $X_{ij}$ are independent with variance $1/p$. Hence
\[
\E[Z(x)Z(y)]=\frac1p\sum_{i,j}\sum_{a,b}L_{ia}R_{ja}L'_{ib}R'_{jb}=\frac1p\sum_{a,b}(L^\top L')_{ab}(R^\top R')_{ab}=\frac1p\ip{L^\top L'}{R^\top R'}_F .
\]
Since $L^\top L'=n\Gamma_L^{xy}$ and $R^\top R'=p\Gamma_R^{xy}$, this is $n\ip{\Gamma_L^{xy}}{\Gamma_R^{xy}}_F$.

\emph{The process $\Psi_Q$.} Its two terms are independent, since $g$ and $h$ are. For the first term,
\[
\E[\tr(g^\top R\hat A)\tr(g^\top R'\hat A)]=\sum_{j,a}(R\hat A)_{ja}(R'\hat A)_{ja}=\tr(\hat AR^\top R'\hat A)=p\tr(Q_L\Gamma_R^{xy})=p\ip{Q_L}{\Gamma_R^{xy}}_F,
\]
using $\hat A^2=Q_L$ and the symmetry of $Q_L$. Multiplying by $(\sqrt\alpha)^2$ and using $\alpha p=n$ gives $n\ip{Q_L}{\Gamma_R^{xy}}_F$. In the same way
the second term gives $\tr(\hat BL^\top L'\hat B)=n\ip{\Gamma_L^{xy}}{Q_R}_F$.

\emph{The difference.} Expanding the product,
$\ip{\Gamma_L-Q_L}{\Gamma_R-Q_R}_F=\ip{\Gamma_L}{\Gamma_R}_F-\ip{Q_L}{\Gamma_R}_F-\ip{\Gamma_L}{Q_R}_F+\ip{Q_L}{Q_R}_F$. Multiplying by $n$ and
subtracting $n\ip{Q_L}{Q_R}_F$ gives exactly $\E[ZZ]-\E[\Psi_Q\Psi_Q]$.
\end{proof}

\begin{remark}[Relation to the frozen path]\label{rem:frozen}
In \citet{frozendynamics} the interpolation is
$\sqrt t\,Z+\sqrt{1-t}\,\Psi_Q+f+(1-t)\mathsf S$, with the Onsager term $\mathsf S(x)=\tr(LS_LL^\top)+\tr(RS_RR^\top)$ for fixed $k\times k$ matrices
$S_L,S_R$. On $\mathbb S_L\times\mathbb S_R$ we have $\tr(LS_LL^\top)=\tr(S_LL^\top L)=n\tr(S_LQ_L)$, and likewise for $R$. So $\mathsf S$ is a constant there,
and up to a deterministic shift that interpolation is the one of \cref{sec:two-level}. In the dynamical application
$k=2M$, and the columns of $L,R$ are the fields at the $M$ time steps and their conjugates.
\end{remark}

\subsection{A running example: rotation orbits}\label{sec:orbit}
Several statements below are illustrated on the following model, and one is shown to be sharp on it. Let $k=2$ and
$Q_L=Q_R=I$. Fix $L_0\in\mathbb S_L$ and $R_0\in\mathbb S_R$. For an angle $\psi$ let
\[
O_\psi=\begin{pmatrix}\cos\psi&-\sin\psi\\ \sin\psi&\cos\psi\end{pmatrix}\in SO(2)
\]
be the rotation by $\psi$, so that $O_\psi^\top O_{\psi'}=O_{\psi'-\psi}$. The index sets are the rotation orbits
\[
\mathcal I_L=\{L_\theta=L_0O_\theta:\theta\in[0,2\pi)\},\qquad \mathcal I_R=\{R_\varphi=R_0O_\varphi:\varphi\in[0,2\pi)\}.
\]
They lie on the shells, since $L_\theta^\top L_\theta=O_\theta^\top(nI)O_\theta=nI$. We write $f(\theta,\varphi)$ for $f(L_\theta,R_\varphi)$.

\paragraph{Reduction to six Gaussian coefficients.} Put
\[
G=\frac{L_0^\top XR_0}{\sqrt n},\qquad A=\frac{g^\top R_0}{\sqrt p},\qquad B=\frac{h^\top L_0}{\sqrt n}.
\]
These are independent $2\times2$ matrices with i.i.d.\ $\mathcal N(0,1)$ entries. (For $G$, for example,
$\E[G_{ab}G_{cd}]=\frac1{np}\ip{L_{0,\cdot a}}{L_{0,\cdot c}}\ip{R_{0,\cdot b}}{R_{0,\cdot d}}=\delta_{ac}\delta_{bd}$, because the columns of $L_0$ and $R_0$ are
orthogonal with squared norms $n$ and $p$.) Then
\begin{gather*}
\tr(L_\theta^\top XR_\varphi)=\sqrt n\tr(O_\theta^\top GO_\varphi)=\sqrt n\tr(GO_\varphi O_\theta^\top)=\sqrt n\,z(\varphi-\theta),\\
\Psi_Q(L_\theta,R_\varphi)=\sqrt n\,\big(a(\varphi)+b(\theta)\big),
\end{gather*}
where
\[
z(\psi)=\tr(GO_\psi)=g_1\cos\psi+g_2\sin\psi,\qquad g_1=G_{11}+G_{22},\quad g_2=G_{12}-G_{21},
\]
and $a(\varphi)=\tr(AO_\varphi)$, $b(\theta)=\tr(BO_\theta)$ are formed in the same way from $A$ and $B$, with coefficients $(a_1,a_2)$ and
$(b_1,b_2)$. (For $\Psi_Q$ we used $\hat A=\hat B=I$ and $\sqrt\alpha\sqrt p=\sqrt n$.) The six coefficients $g_1,g_2,a_1,a_2,b_1,b_2$ are
i.i.d.\ $\mathcal N(0,2)$.

The original field depends only on $\varphi-\theta$. This reflects the invariance of $\tr(L^\top XR)$ under $(L,R)\mapsto(LO,RO)$ for every
orthogonal $O$. The auxiliary field does not have this invariance.

\paragraph{The bracket $\Pi$ on the orbits.} For two points $(L_{\theta_1},R_{\varphi_1})$ and $(L_{\theta_2},R_{\varphi_2})$ put
$\Delta\theta=\theta_2-\theta_1$ and $\Delta\varphi=\varphi_2-\varphi_1$. Then $\Gamma_L^{12}=O_{\Delta\theta}$ and $\Gamma_R^{12}=O_{\Delta\varphi}$. With
$J=O_{\pi/2}$, we have $O_\psi=\cos\psi\,I+\sin\psi\,J$, so $\sym(O_\psi-I)=(\cos\psi-1)I$ and $\operatorname{skew}O_\psi=\sin\psi\,J$. Since
$\ip II_F=\ip JJ_F=2$, the symmetric and skew parts of $\Pi=\ip{\Gamma_L^{12}-I}{\Gamma_R^{12}-I}_F$ are
\[
\Pi_{\rm sym}=2(1-\cos\Delta\theta)(1-\cos\Delta\varphi),\qquad \Pi_{\rm skew}=2\sin\Delta\theta\,\sin\Delta\varphi .
\]
Landscapes that align $\theta\approx-\varphi$, such as $f=c\cos(\theta+\varphi)$, give $\Delta\theta\approx-\Delta\varphi$ and hence
$\Pi_{\rm skew}\approx-2\sin^2\Delta\varphi<0$ for nearby pairs. Since everything is a function of the six coefficients, the model can
be simulated at any $n$ (up to $n=25600$ in \cref{sec:numerics}).

\section{The two-level identity and the scalar case}\label{sec:two-level}

A static non-convex min--max problem may have many saddle points, possibly with equal values. Any comparison of values must
then involve all pairs of them. We smooth the extremum by a \emph{two-level} nested Gibbs measure: a soft-max over $L$ at
inverse temperature $\beta$, inside a soft-min over $R$ at inverse temperature $\beta m$. The resulting identity is exact. On Gram
shells it involves only pairs of solutions with \emph{different} outer replicas, weighted by the product of their displacements
on the two sides.

\paragraph{Index sets and landscape.} Fix $Q_L,Q_R\succ0$ and the Gram shells $\mathbb S_L,\mathbb S_R$ of \cref{sec:setting}. Let
$\mathcal I_L\subset\mathbb S_L$ and $\mathcal I_R\subset\mathbb S_R$ be non-empty finite sets. Let $f:\mathcal I_L\times\mathcal I_R\to\R$ be arbitrary. It may be
deterministic, or random and independent of $(X,g,h)$ with $\E\max_x|f(x)|<\infty$; this makes $\E V_t$ and $F_{\beta,m}(t)$ below finite.
No convexity, no uniqueness and no smoothness are assumed. When $f$ is random, $(H_t(x))_x$ below is Gaussian only conditionally on
$f$. All integrations by parts are therefore carried out conditionally on $f$, and the expectation over $f$ is taken last. Components
of $L,R$ that enter only $f$ (row-local variables, as in the MSR formulation of \citealp{frozendynamics}) may be included in the
indices; only the coupled components enter the covariances below.

\paragraph{The interpolation.} For $t\in[0,1]$ let
\[
H_t(L,R)=\sqrt t\,\tr(L^\top XR)+\sqrt{1-t}\,\Psi_Q(L,R)+f(L,R),\qquad V_t=\min_{R\in\mathcal I_R}\max_{L\in\mathcal I_L}H_t(L,R).
\]
So $V_1$ is the original value and $V_0$ is the auxiliary value. On the shells $\Psi_Q$ coincides with the Gordon process
$\Psi_{\rm Gor}$ of \cref{sec:gordon}, so $V_0$ is the matrix Gordon auxiliary value.

\paragraph{The nested Gibbs measure.} Fix $\beta>0$ and $m\neq0$. For each $R$, the \emph{inner} measure on $\mathcal I_L$ and its normalising
sum are
\[
\omega_R(L)=\frac{e^{\beta H_t(L,R)}}{Z_R},\qquad Z_R=\sum_{L\in\mathcal I_L}e^{\beta H_t(L,R)} .
\]
The \emph{outer} measure on $\mathcal I_R$ and the nested free energy are
\[
\pi(R)=\frac{Z_R^{-m}}{\sum_{R'\in\mathcal I_R}Z_{R'}^{-m}},\qquad F_{\beta,m}(t)=-\frac1{\beta m}\,\E\log\sum_{R\in\mathcal I_R}Z_R^{-m}.
\]
For $m>0$, $\beta^{-1}\log Z_R$ is a soft-max of $H_t(\cdot,R)$ and $F_{\beta,m}$ is a soft-min of it over $R$ (see the proof of \cref{thm:rsb}).
All of these depend on $t$ through $H_t$; we drop $t$ from the notation.

\paragraph{Replicas.} A \emph{replica} is a sample from the nested measure. The two-replica average $\langle\cdot\rangle_t$ is defined as
follows: draw $R^1,R^2$ i.i.d.\ from $\pi$, then draw $L^1\sim\omega_{R^1}$ and $L^2\sim\omega_{R^2}$ independently. So each $L^i$ is a soft
maximiser for its own $R^i$. We write $x^i=(L^i,R^i)$, and put
\[
\Gamma_L^{12}=\tfrac1nL^{1\top}L^2,\quad \Gamma_R^{12}=\tfrac1pR^{1\top}R^2,\quad \Delta_L=L^1-L^2,\quad \Delta_R=R^1-R^2,\quad
d_L=\tfrac{\norm{\Delta_L}_F}{\sqrt n},\quad d_R=\tfrac{\norm{\Delta_R}_F}{\sqrt p}.
\]
So $d_L,d_R$ are the normalised distances between the two replicas on each side. The key quantity is the bracket
\[
\Pi=\ip{\Gamma_L^{12}-Q_L}{\Gamma_R^{12}-Q_R}_F ,
\]
which is the first term of the covariance difference \eqref{eq:D}, divided by $n$.

The first result computes the derivative of $F_{\beta,m}$ along the interpolation. It holds for any finite index sets; on the
shells it takes a particularly simple form.

\begin{proposition}[Exact two-level identity]\label{prop:rsb}
Let the index sets be finite (not necessarily on shells), and let $D(x,y)=\E[Z(x)Z(y)]-\E[\Psi_Q(x)\Psi_Q(y)]$ as in \cref{lem:cov}. Then
$F_{\beta,m}$ is continuous on $[0,1]$, differentiable on $(0,1)$, and
\[
\frac d{dt}F_{\beta,m}(t)=\frac\beta2\Big(\E\langle D(x^1,x^1)\rangle_t-(1+m)\,\E\langle D(x^1,x^{1'})\rangle_{t,\rm same}+m\,\E\langle D(x^1,x^2)\rangle_t\Big).
\]
Here $\langle\cdot\rangle_{t,\rm same}$ is the average over two replicas that share the outer replica: $R^1\sim\pi$, and $L^1,L^{1'}$ are i.i.d.\
from $\omega_{R^1}$, with $x^1=(L^1,R^1)$ and $x^{1'}=(L^{1'},R^1)$. On the Gram shells,
\[
\frac d{dt}F_{\beta,m}(t)=\frac{\beta nm}2\,\E\langle\Pi\rangle_t .
\]
\end{proposition}
\begin{proof}
\emph{Step 0: regularity.} Condition on $f$. Since the index sets are finite, the conditional free energy is a smooth function
of the finite Gaussian vector $(H_t(x))_x$, which conditionally on $f$ has Gaussian moments. So differentiation under the
conditional expectation is justified on $(0,1)$, and continuity at the endpoints follows from dominated convergence. The
conditional derivative is the formula below with $\E$ replaced by $\E[\,\cdot\,|f]$. It is bounded by $C\beta(1+|m|)\max_{x,y}|D(x,y)|$
uniformly in $f$, since $D$ does not depend on $f$. Integrating over $f$ (Fubini, with $\E\max|f|<\infty$) gives the statement. We now
compute the conditional derivative, and drop the conditioning from the notation.

\emph{Step 1: the derivative is a Gibbs average.} Write $\log\sum_RZ_R^{-m}$ and differentiate in $t$. Since
$\partial_t(Z_R^{-m})=-mZ_R^{-m}\,\partial_tZ_R/Z_R$ and $\partial_tZ_R/Z_R=\beta\sum_L\omega_R(L)\,\partial_tH_t(L,R)$,
\[
\frac d{dt}F_{\beta,m}=-\frac1{\beta m}\,\E\sum_R\pi(R)\,(-m\beta)\sum_L\omega_R(L)\,\partial_tH_t(L,R)=\E\sum_xw(x)\,\partial_tH_t(x),
\]
with the joint weight $w(L,R)=\pi(R)\,\omega_R(L)$. Here $\partial_tH_t=\frac1{2\sqrt t}Z-\frac1{2\sqrt{1-t}}\Psi_Q$.

\emph{Step 2: Gaussian integration by parts.} The fields $Z$ and $\Psi_Q$ are independent and centred. For any smooth function
$G$ of the vector $(H_t(y))_y$ with bounded gradient, Gaussian integration by parts (Stein's lemma) gives
$\E[Z(x)G]=\sqrt t\sum_y\E[Z(x)Z(y)]\,\E[\partial G/\partial H(y)]$, and similarly for $\Psi_Q$ with the factor $\sqrt{1-t}$. The factors $\sqrt t$
and $\sqrt{1-t}$ cancel those in $\partial_tH_t$, so
\[
\E[\partial_tH_t(x)\,G]=\frac12\sum_yD(x,y)\,\E\Big[\frac{\partial G}{\partial H(y)}\Big].
\]
We apply this with $G=w(x)$, whose partial derivatives are bounded by $\beta(1+|m|)$ by Step 3 below.

\emph{Step 3: derivatives of the weights.} For $y=(L',R')$, direct differentiation gives
\[
\frac{\partial\omega_R(L)}{\partial H(y)}=\beta\,\delta_{RR'}\big(\delta_{LL'}-\omega_R(L')\big)\omega_R(L),\qquad
\frac{\partial\pi(R)}{\partial H(y)}=-m\beta\,\omega_{R'}(L')\big(\delta_{RR'}-\pi(R')\big)\pi(R).
\]
(The first is the usual derivative of a Gibbs weight; $H(y)$ enters $\omega_R$ only if $R'=R$. For the second, $\partial\log Z_{R''}/\partial H(y)=
\beta\delta_{R''R'}\omega_{R'}(L')$, so $\partial\log\pi(R)/\partial H(y)=-m\beta\delta_{RR'}\omega_{R'}(L')+m\beta\pi(R')\omega_{R'}(L')$.)

\emph{Step 4: collecting terms.} By the product rule $\partial w(x)/\partial H(y)=\omega_R(L)\,\partial\pi(R)/\partial H(y)+\pi(R)\,\partial\omega_R(L)/\partial H(y)$.
Multiplying by $D(x,y)$ and summing over $x,y$ produces four terms.
\begin{itemize}[nosep]
\item From $\partial\omega$, the part $\delta_{LL'}$ forces $y=x$ and gives $\beta\langle D(x^1,x^1)\rangle$.
\item From $\partial\omega$, the part $-\omega_R(L')$ with $R'=R$ gives $-\beta\langle D(x^1,x^{1'})\rangle_{\rm same}$.
\item From $\partial\pi$, the part $\delta_{RR'}$ gives $-m\beta\langle D(x^1,x^{1'})\rangle_{\rm same}$, since $L$ and $L'$ are then independent draws
from the same $\omega_R$.
\item From $\partial\pi$, the part $-\pi(R')$ gives $+m\beta\langle D(x^1,x^2)\rangle$, since $R,R'$ are then independent draws from $\pi$.
\end{itemize}
With the factor $\frac12$ from Step 2 this is the first formula.

\emph{Step 5: the shells.} By \eqref{eq:D}, $D(x,y)=n\ip{\Gamma_L^{xy}-Q_L}{\Gamma_R^{xy}-Q_R}_F-n\ip{Q_L}{Q_R}_F$ for all $x,y$. On the shells, if $x$ and
$y$ share $R$, then $\Gamma_R^{xy}=R^\top R/p=Q_R$, so the first term vanishes. Hence $D(x^1,x^1)=D(x^1,x^{1'})=-n\ip{Q_L}{Q_R}_F$. For pairs
with different outer replicas $D(x^1,x^2)=n\Pi-n\ip{Q_L}{Q_R}_F$. The constant $-n\ip{Q_L}{Q_R}_F$ appears with total coefficient
$1-(1+m)+m=0$, and only $m\,n\,\E\langle\Pi\rangle$ survives.
\end{proof}

\noindent The coefficients reduce to known cases. For $m=-1$ the outer weight is $Z_R$, so the nested measure is the single Gibbs
measure $e^{\beta H}$ on pairs $(L,R)$. The identity is then the standard one, $\frac\beta2(\langle D(x,x)\rangle-\langle D(x^1,x^2)\rangle)$. For $m\to0$ the
outer measure $\pi$ becomes uniform, so the outer variable is quenched. A Monte Carlo check of the identity, including all
constants, is in \cref{tab:rsb}.

To use the identity we need the sign of $\Pi$. The next lemma splits $\Pi$ into a symmetric part, which is always non-negative on
the shells, and a skew part.

\begin{lemma}[Matrix Cauchy--Schwarz on shells]\label{lem:mcs}
For $L^1,L^2\in\mathbb S_L$, with $\Delta_L=L^1-L^2$,
\[
Q_L-\sym\Gamma_L^{12}=\frac{\Delta_L^\top\Delta_L}{2n}\succeq0,\qquad\operatorname{skew}\Gamma_L^{12}=\frac{\Delta_L^\top L^1-L^{1\top}\Delta_L}{2n},
\]
and likewise for $R$. Consequently $\Pi=\Pi_{\rm sym}+\Pi_{\rm skew}$ with
\begin{gather*}
\Pi_{\rm sym}=\ip{\sym\Gamma_L^{12}-Q_L}{\sym\Gamma_R^{12}-Q_R}_F=\frac{\norm{\Delta_L\Delta_R^\top}_F^2}{4np}\in\big[0,\tfrac14d_L^2d_R^2\big],\\
\Pi_{\rm skew}=\ip{\operatorname{skew}\Gamma_L^{12}}{\operatorname{skew}\Gamma_R^{12}}_F,\qquad
|\Pi_{\rm skew}|\le\norm{Q_L}^{1/2}\norm{Q_R}^{1/2}\,d_Ld_R .
\end{gather*}
For $k=1$, $\Pi_{\rm skew}=0$ and $\Pi=\frac14d_L^2d_R^2\ge0$.
\end{lemma}
\begin{proof}
\emph{Symmetric part.} Expand
$\Delta_L^\top\Delta_L=L^{1\top}L^1+L^{2\top}L^2-L^{1\top}L^2-L^{2\top}L^1$. On the shell the first two terms are $nQ_L$ each, and
$L^{1\top}L^2+L^{2\top}L^1=n(\Gamma_L^{12}+\Gamma_L^{12\top})=2n\sym\Gamma_L^{12}$. So $\Delta_L^\top\Delta_L=2nQ_L-2n\sym\Gamma_L^{12}$.

\emph{Skew part.} Substitute $L^2=L^1-\Delta_L$. Then $L^{1\top}L^2-L^{2\top}L^1=-L^{1\top}\Delta_L+\Delta_L^\top L^1$, and dividing by $2n$ gives
$\operatorname{skew}\Gamma_L^{12}$.

\emph{Splitting $\Pi$.} Write $\Gamma^{12}-Q=(\sym\Gamma^{12}-Q)+\operatorname{skew}\Gamma^{12}$ on each side. The first part is symmetric (as $Q$ is), and
symmetric and skew matrices are Frobenius-orthogonal. So the two cross terms vanish and $\Pi=\Pi_{\rm sym}+\Pi_{\rm skew}$. By the first
part,
\[
\Pi_{\rm sym}=\frac{\tr(\Delta_L^\top\Delta_L\,\Delta_R^\top\Delta_R)}{4np}=\frac{\tr\big((\Delta_L\Delta_R^\top)^\top\Delta_L\Delta_R^\top\big)}{4np}=\frac{\norm{\Delta_L\Delta_R^\top}_F^2}{4np}\ge0,
\]
and $\norm{\Delta_L\Delta_R^\top}_F\le\norm{\Delta_L}_F\norm{\Delta_R}_F$ gives the upper bound $\frac14d_L^2d_R^2$.

\emph{Bound on the skew part.} By the second part (which uses no shell condition), $\operatorname{skew}\Gamma_L^{12}=\operatorname{skew}(\Delta_L^\top L^1)/n$, and
$\norm{\operatorname{skew}A}_F\le\norm A_F$. Since $L^{1\top}L^1=nQ_L$, we have $\norm{L^1}^2=\norm{L^{1\top}L^1}=n\norm{Q_L}$, so $\norm{L^1}=\sqrt{n\norm{Q_L}}$ and
$\norm{\operatorname{skew}\Gamma_L^{12}}_F\le\norm{\Delta_L^\top L^1}_F/n\le\norm{\Delta_L}_F\norm{L^1}/n=\norm{Q_L}^{1/2}d_L$. The same holds for $R$ (using only $L^1\in\mathbb S_L$ and
$R^1\in\mathbb S_R$), and Cauchy--Schwarz in the Frobenius inner product gives the bound on $|\Pi_{\rm skew}|$.

\emph{The case $k=1$.} A $1\times1$ matrix is symmetric, so $\Pi_{\rm skew}=0$. And $\Delta_L\Delta_R^\top$ has rank one, so its Frobenius norm is
exactly $\norm{\Delta_L}\norm{\Delta_R}$, which gives $\Pi=\frac14d_L^2d_R^2$.
\end{proof}

We now turn the identity into a comparison of values. The soft-max and soft-min differ from the true max and min by entropy
terms, and the sign of $\Pi$ controls the rest.

\begin{theorem}[One-sided comparison with many optimisers]\label{thm:rsb}
In the setting above, for all $\beta,m>0$,
\[
\Big|\E V_1-\E V_0-\frac{\beta nm}2\int_0^1\E\langle\Pi\rangle_t\,dt\Big|\le\eps_{\beta,m}:=\frac{\log|\mathcal I_L|}\beta+\frac{\log|\mathcal I_R|}{\beta m},
\]
and consequently
\[
\E V_1\ \ge\ \E V_0-\frac{\beta nm}2\int_0^1\E\langle(\Pi_{\rm skew})_-\rangle_t\,dt-\eps_{\beta,m}.
\]
In particular:
\begin{enumerate}[label=(\alph*),nosep]
\item ($k=1$) $\E V_1\ge\E V_0$, for every landscape $f$ and every number and arrangement of optimal or near-optimal saddle points;
\item ($k>1$) the same holds whenever the cross-Grams on one side are symmetric for all pairs of indices. Examples: the columns of
every $L\in\mathcal I_L$ lie in fixed mutually orthogonal subspaces; or, more generally, $\{L^\top L':L,L'\in\mathcal I_L\}$ consists of
symmetric matrices;
\item ($k>1$, general)
\[
\E V_1\ge\E V_0-\inf_{\beta,m>0}\Big[\frac{\beta nm}2\norm{Q_L}^{1/2}\norm{Q_R}^{1/2}\sup_t\E\langle d_Ld_R\rangle_t+\eps_{\beta,m}\Big].
\]
\end{enumerate}
\end{theorem}
\begin{proof}
\emph{Step 1: soft-max and soft-min.} Fix $t$ and a realisation. For each $R$ the sum $Z_R$ contains the term $e^{\beta\max_LH_t}$ and has
$|\mathcal I_L|$ terms, so
\[
\max_LH_t(L,R)\le\tilde\phi(R):=\beta^{-1}\log Z_R\le\max_LH_t(L,R)+\beta^{-1}\log|\mathcal I_L| .
\]
Since $Z_R^{-m}=e^{-\beta m\tilde\phi(R)}$, we have $F_{\beta,m}(t)=\E[\mathrm{smin}(\tilde\phi)]$ with the soft-min
\[
\mathrm{smin}(\tilde\phi):=-\frac1{\beta m}\log\sum_Re^{-\beta m\tilde\phi(R)}.
\]
In the same way, for any reals $(a_R)$,
\[
\min_Ra_R-\frac{\log|\mathcal I_R|}{\beta m}\le\mathrm{smin}(a)\le\min_Ra_R ,
\]
and $\mathrm{smin}$ is non-decreasing in each $a_R$. Combining the two displays,
$V_t-\log|\mathcal I_R|/(\beta m)\le\mathrm{smin}(\tilde\phi)\le V_t+\log|\mathcal I_L|/\beta$. Taking expectations,
\[
\E V_t-\frac{\log|\mathcal I_R|}{\beta m}\le F_{\beta,m}(t)\le\E V_t+\frac{\log|\mathcal I_L|}\beta .
\]

\emph{Step 2: the identity.} By \cref{prop:rsb}, $F_{\beta,m}(1)-F_{\beta,m}(0)=\frac{\beta nm}2\int_0^1\E\langle\Pi\rangle_t\,dt$. Applying Step 1 at $t=1$
and $t=0$ shows that $\E V_1-\E V_0$ differs from $F_{\beta,m}(1)-F_{\beta,m}(0)$ by at most $\eps_{\beta,m}$. This is the first display.

\emph{Step 3: the sign.} By \cref{lem:mcs}, $\Pi=\Pi_{\rm sym}+\Pi_{\rm skew}\ge\Pi_{\rm skew}\ge-(\Pi_{\rm skew})_-$. Inserting this into the first display
gives the second.

\emph{Step 4: the special cases.} In (a) and (b) we have $\Pi_{\rm skew}=0$. In (a) this is \cref{lem:mcs}. In (b), symmetric cross-Grams on one
side give $\operatorname{skew}\Gamma_L^{12}=0$ (or $\operatorname{skew}\Gamma_R^{12}=0$); if the column $a$ of every $L$ lies in a subspace $U_a$, with $U_a\perp U_b$ for
$a\ne b$, then $(L^\top L')_{ab}=\ip{L_{\cdot a}}{L'_{\cdot b}}=0$ for $a\ne b$, so $L^\top L'$ is diagonal. Hence $\E V_1\ge\E V_0-\eps_{\beta,m}$ for every $\beta$, and
letting $\beta\to\infty$ with $m$ fixed removes $\eps_{\beta,m}$. Part (c) follows from the second display and
$(\Pi_{\rm skew})_-\le|\Pi_{\rm skew}|\le\norm{Q_L}^{1/2}\norm{Q_R}^{1/2}d_Ld_R$ (\cref{lem:mcs}), optimised over $\beta,m$.
\end{proof}

The same argument also gives an upper bound on the gap, because $|\Pi|$ is controlled by the distances between replicas.

\begin{corollary}[Gap formula and equality criterion]\label{cor:rsb-gap}
Write $v_t=V_t/n$ and $c_Q=\norm{Q_L}^{1/2}\norm{Q_R}^{1/2}$. For all $\beta,m>0$,
\[
\big|\E v_1-\E v_0\big|\le\frac{\beta m}2\sup_t\E\big\langle\tfrac14d_L^2d_R^2+c_Q\,d_Ld_R\big\rangle_t+\frac{\eps_{\beta,m}}n ,
\]
and for $k=1$, $0\le\E v_1-\E v_0\le\frac{\beta m}8\sup_t\E\langle d_L^2d_R^2\rangle_t+\eps_{\beta,m}/n$. Consequently $\E v_1-\E v_0\to0$ as soon as there
are $\beta=\beta_n$, $m=m_n$ with $\eps_{\beta,m}/n\to0$ and $\beta m\sup_t\E\langle d_Ld_R\rangle_t\to0$ (for $k=1$: $\beta m\sup_t\E\langle d_L^2d_R^2\rangle_t\to0$).
\end{corollary}
\begin{proof}
By \cref{lem:mcs}, $|\Pi|\le\Pi_{\rm sym}+|\Pi_{\rm skew}|\le\frac14d_L^2d_R^2+c_Qd_Ld_R$. Insert this into the first display of \cref{thm:rsb}, bound the
time integral by the supremum over $t$, and divide by $n$. For $k=1$ use $\Pi=\frac14d_L^2d_R^2$ and \cref{thm:rsb}(a). For the last claim,
note that $d_L\le2(\tr Q_L)^{1/2}$ on the shell, since $\norm{L^1-L^2}_F\le\norm{L^1}_F+\norm{L^2}_F=2\sqrt{n\tr Q_L}$; likewise for $d_R$. So
$d_L^2d_R^2\le4(\tr Q_L\tr Q_R)^{1/2}d_Ld_R$, and both terms are controlled by $\beta m\sup_t\E\langle d_Ld_R\rangle_t$.
\end{proof}

\begin{remark}[What this says about multiple saddle points]\label{rem:rsb-mult}
\begin{enumerate}[label=(\alph*),nosep]
\item \emph{Only pairs with different outer replicas count.} By \cref{prop:rsb}, the diagonal and same-$R$ terms cancel exactly
on the shells. The gap involves only pairs $(L^1,R^1),(L^2,R^2)$ in which
$R^1,R^2$ are independent soft-minimisers and each $L^i$ is a soft-maximiser for its own $R^i$. It is weighted by the
\emph{product} of the displacements, $\frac14d_L^2d_R^2$ for $k=1$. Many saddle points with equal value are therefore harmless
whenever the optimal solutions agree on one side: many minimisers $R$ sharing essentially the same maximiser $L$, or the reverse.
\item \emph{Thermal versus genuine multiplicity, and the role of $m$} ($k=1$). Suppose one side, say $L$, concentrates only
thermally, $\E\langle d_L^2\rangle\lesssim1/\beta$, while the other has $O(1)$ separated optimisers. Since $d_R$ is bounded on the shell,
$\beta m\,\E\langle d_L^2d_R^2\rangle=O(m)$. The bound holds for every $m$, so take $m=\beta^{-1/2}$. The gap is then $O(\beta^{-1/2})$ plus the entropy
term $\log|\mathcal I_R|/(n\beta^{1/2})$, which vanishes for nets of size $e^{o(n\beta^{1/2})}$. The free cascade parameter $m$ trades multiplicity on
the outer side against entropy.
\item \emph{Infinite index sets.} Let $\mathcal I_L,\mathcal I_R$ be compact and $f$ uniformly continuous at scale $n$. Replace the sets by
$\delta$-nets in normalised Frobenius distance. Then $|\mathcal I|\le(C/\delta)^{nk}$, and $\E\sup|H_t(x)-H_t(x')|\le Cn\delta$ over $\delta$-close
pairs (using $\E\norm X<\infty$ and the Gaussian terms; see Step 1 of the proof of \cref{thm:mgordon}). So
$\eps_{\beta,m}/n\le Ck\log(C/\delta)(1/\beta+1/(\beta m))$. Hence \cref{thm:rsb}(a), and likewise (b), holds for all compact subsets of
shells. The limits are taken in this order. First fix $\delta$: the nets are finite, so \cref{thm:rsb} applies to them, and letting
$\beta\to\infty$ with $m$ fixed removes $\eps_{\beta,m}$. This gives $\E V_1\ge\E V_0$ for the nets. Passing from the nets to the compact sets
changes each side by at most $Cn\delta$. Finally let $\delta\to0$. The explicit dependence on $\delta$ in the bound on $\eps_{\beta,m}$ matters only
for quantitative statements such as \cref{cor:rsb-gap}, in which $\beta$ cannot be sent to infinity freely. There one takes
$\delta=\delta_n\to0$, and $\eps_{\beta,m}/n\to0$ requires $\beta$ and $\beta m$ to be large compared with $\log(1/\delta_n)$.
\item \emph{Beyond shells; relation to Gordon.} For $k=1$ one may take a union over shells. Replace $\Psi_Q$ by the Gordon term
$\Psi_{\rm Gor}$, and add an independent scalar term $\gamma\norm L\norm R/\sqrt p$, $\gamma\sim\mathcal N(0,1)$, to the original side. The same computation
as in \cref{lem:cov} gives
\[
D=n\Big(\Gamma_L^{12}-\frac{|L^1||L^2|}n\Big)\Big(\Gamma_R^{12}-\frac{|R^1||R^2|}p\Big)\ge0
\]
for all pairs, since both factors are $\le0$ by Cauchy--Schwarz. It vanishes on the diagonal and for pairs sharing $R$, so only the
last term of \cref{prop:rsb} remains, and it is non-negative. \Cref{thm:rsb}(a), applied to this modified
interpolation, is then Gordon's min--max comparison
\citep{gordon1988} (and the lower half of the CGMT, \citealp{thrampoulidis2015}) for arbitrary compact sets. For static non-convex
empirical risk minimisation, written as $\min_{w,z}\max_u[u^\top(Xw-z)+\sum_i\ell(z_i)+\sum_jr(w_j)]$ with $k=1$, it is the
classical lower bound without convexity. Here we find the exact gap formula of \cref{thm:rsb} at finite $(\beta,m)$. It
gives an upper bound, and hence equality (\cref{cor:rsb-gap}), with no convexity (see also \cite{stojnic2016genericliftedprobabilisticcomparisons}). The condition is that near-optimal solutions
from independent outer replicas are not far apart on both sides at once.
\end{enumerate}
\end{remark}

\section{Locating the skew term}\label{sec:skew}

For $k>1$ the two-level identity loses its sign, because of the skew part $\Pi_{\rm skew}$ of \cref{lem:mcs}. We first explain why the
skew term is a genuine obstruction. We then locate it: within one basin of the nested measure it is small, and between distinct
saddle points it enters only through ties.

\begin{remark}[The skew term for $k>1$]\label{rem:rsb}
\begin{enumerate}[label=(\alph*),nosep]
\item \emph{Order of the skew term.} By \cref{lem:mcs}, $\Pi_{\rm sym}$ is of fourth order in the displacements $(\Delta_L,\Delta_R)$ and
$\Pi_{\rm skew}$ of second order. So for nearby replicas the skew term dominates. It measures the relative \emph{rotation} of the frames
of the two replicas: $\tr(L^\top XR)$ is invariant under $(L,R)\mapsto(LO,RO)$ for $O\in O(k)$, while $\Psi_Q$ is not.

The skew term cannot be cancelled by adding an independent Gaussian field. Such a field, added to the original side with
covariance $C_Y$, changes $D$ by $+C_Y$; added to the auxiliary side, by $-C_Y$. To cancel the skew term one would need $C_Y=\mp nK$, where
$K(x,y)=\ip{\operatorname{skew}\Gamma_L^{xy}}{\operatorname{skew}\Gamma_R^{xy}}_F$ is a kernel on the product of the shells. But $K$ vanishes on the diagonal
($\Gamma^{xx}=Q$ is symmetric) and not identically. A positive semi-definite kernel with vanishing diagonal is zero, since
$|C(x,y)|^2\le C(x,x)C(y,y)$. So neither $K$ nor $-K$ is a covariance.
\item \emph{Monotonicity fails at finite $n$.} Take the orbit model of \cref{sec:orbit} with $f=c\cos(\theta+\varphi)$ (\cref{tab:rsb}). The
landscape aligns $\theta\approx-\varphi$ and makes $\Pi_{\rm skew}$ negative for pairs (\cref{sec:orbit}). Then $\frac d{dt}F_{\beta,m}(0)<0$, by
more than $45$ standard errors for $c=200$. So the interpolation is not monotone for $k>1$, and the proof of \cref{thm:rsb}(a) does
not extend directly. Under the hypotheses of \cref{cor:intra} below the failure is of order $1$ within a basin, which is negligible
after division by $n$. By \cref{thm:mgordon} the endpoint inequality holds asymptotically for every $k$. At finite $n$ the endpoint
inequality itself can fail (\cref{prop:counter}).
\item \emph{More levels.} One could split $\Psi_Q$ into independent increments $\Psi_{Q^{(l)}-Q^{(l-1)}}$, with a Ruelle cascade inside the
$R$-level (the construction with variances $\sigma_1-\sigma_2,\sigma_2-\sigma_3,\dots$). By the same computation, pairs separating at level $l$
then carry brackets $\ip{\Gamma_L^{12}-Q_L^{(l)}}{\Gamma_R^{12}-Q_R^{(l)}}_F$. With $Q^{(l)}\neq Q$ these brackets have no sign even for $k=1$,
because $Q^{(l)}-\Gamma^{12}$ is no longer a Gram matrix of differences as in \cref{lem:mcs}. Intermediate levels can therefore make
the remainder smaller, which is exactly what happens when the overlaps are ultrametric with values $Q^{(l)}$, but they cannot
make it one-sided. This is the bipartite obstruction. For $\xi(A)=A_{11}A_{22}$, \citet{mourrat2021nonconvex} shows that the natural
conjectured limit is an upper bound and that the relevant Hamilton--Jacobi non-linearity is non-convex. \citet{chenmourrat2025} show
that, if the limit exists, it is a critical value of the associated functional, simple variational formulas being known to fail
in general. (The limit has since been identified by Hamilton--Jacobi methods; see \cref{rem:remaining}(c).) The two-level
identity avoids the problem because its only level sits at $Q^{(1)}=Q$, the diagonal of the shell. That is why it keeps a sign.
\end{enumerate}
\end{remark}

\paragraph{Where the skew term comes from.} The next results locate the skew contribution exactly. Within one basin of
the nested measure it is $O(1)$, so $O(1/n)$ after division by $n$, under concentration hypotheses of the kind that a Laplace
approximation gives (\cref{cor:intra}). Between distinct saddle points it is given by a level-crossing formula that does not
depend on $\beta$ or $m$ (\cref{prop:crossing}). We start with an exact decomposition of the average of $\Pi_{\rm skew}$ under any
product measure.

\begin{lemma}[Exact skew decomposition]\label{lem:skewdec}
Let $\nu$ be a probability measure on $\R^{n\times k}\times\R^{p\times k}$ with finite support (no shell constraint is needed), and let
$x^1=(L^1,R^1)$ and $x^2=(L^2,R^2)$ be i.i.d.\ from $\nu$. Write $\langle\cdot\rangle_\nu$ for the mean under $\nu$, and put
$\bar L=\langle L\rangle_\nu\in\R^{n\times k}$, $\bar R=\langle R\rangle_\nu\in\R^{p\times k}$. Define the $k\times k$ skew matrices
\[
A_L(L)=\frac{\operatorname{skew}(\bar L^\top L)}{\sqrt n},\qquad A_R(R)=\frac{\operatorname{skew}(\bar R^\top R)}{\sqrt p},
\]
and, for $a,b\le k$, the $n\times p$ cross-covariance matrices $C_{ab}$ with entries $(C_{ab})_{ij}=\mathrm{Cov}_\nu(L_{ia},R_{jb})$. Then
\[
\langle\Pi_{\rm skew}\rangle_{\nu^{\otimes2}}=\frac2{\sqrt{np}}\,\tr\mathrm{Cov}_\nu(A_L,A_R)+\frac1{2np}\sum_{a,b}\big(\ip{C_{aa}}{C_{bb}}_F-\ip{C_{ab}}{C_{ba}}_F\big),
\]
where $\tr\mathrm{Cov}_\nu(A_L,A_R)=\langle\ip{A_L-\langle A_L\rangle}{A_R-\langle A_R\rangle}_F\rangle_\nu$. In particular
\[
\frac{\beta nm}2\big|\langle\Pi_{\rm skew}\rangle\big|\le\beta m\sqrt\alpha\,\big(\mathrm{Var}_\nu A_L\,\mathrm{Var}_\nu A_R\big)^{1/2}+\frac{(k+1)\beta m}{4p}\,\norm{\Sigma_L}\,\tr\Sigma_R ,
\]
with $\mathrm{Var}_\nu A=\langle\norm{A-\langle A\rangle}_F^2\rangle_\nu$, and $\Sigma_L$, $\Sigma_R$ the covariance matrices of $\mathrm{vec}\,L\in\R^{nk}$ and
$\mathrm{vec}\,R\in\R^{pk}$ under $\nu$.
\end{lemma}
\noindent The proof is in \cref{app:proofs}. The zeroth-order term, in which both replicas are replaced by their mean, vanishes
identically because $\bar L^\top\bar L$ is symmetric. So the skew remainder sees the measure only through two things. The first is the
covariance of $\frac{k(k-1)}2$-dimensional \emph{rotational} statistics. These are the projections of $L$ and $R$ onto the rotation
directions $\{\bar LA:A^\top=-A\}$ and $\{\bar RA:A^\top=-A\}$, which are tangent to the shells; indeed $\ip{A_L(L)}A_F=\ip L{\bar LA}_F/\sqrt n$ for
skew $A$. The second is a cross-covariance term.

If the nested measure sits in a single non-degenerate basin, its fluctuations are small, and the lemma gives a bound that does
not grow with $n$.

\begin{corollary}[Within one basin the skew term is $O(1)$; conditional]\label{cor:intra}
Apply \cref{lem:skewdec} with $\nu=\nu_t$, the joint law $\pi(R)\,\omega_R(L)$ of the nested measure, so that
$\langle\cdot\rangle_t=\langle\cdot\rangle_{\nu_t^{\otimes2}}$. Put $\beta_*=\beta\min(1,m)$. Suppose that for all $t$, with probability one,
\[
\mathrm{Var}A_L,\ \mathrm{Var}A_R\le\frac c{\beta m},\qquad\norm{\Sigma_L}\le\frac c{\beta_*},\qquad\tr\Sigma_R\le\frac{ckp}{\beta m}.
\]
Then
\[
\frac{\beta nm}2\int_0^1\big|\E\langle\Pi_{\rm skew}\rangle_t\big|\,dt\le c\sqrt\alpha+\frac{c^2k(k+1)}{4\beta_*},
\]
a bound independent of $n$, and at most $c\sqrt\alpha+c^2k(k+1)/4$ when $\beta_*\ge1$.
\end{corollary}
\begin{proof}
Insert the hypotheses into the bound of \cref{lem:skewdec}: the first term is at most $\beta m\sqrt\alpha\cdot c/(\beta m)=c\sqrt\alpha$, and the
second at most $\frac{(k+1)\beta m}{4p}\cdot\frac c{\beta_*}\cdot\frac{ckp}{\beta m}=\frac{c^2k(k+1)}{4\beta_*}$. This holds for every realisation and every $t$;
take expectations, using $|\E Y|\le\E|Y|$, and integrate over $t$. The expectations exist because $\Pi_{\rm skew}$ is bounded on the
shells and $\nu_t$ has finite support.
\end{proof}
\noindent The hypotheses are what a Laplace or Brascamp--Lieb \citep{brascamp1976} bound gives when the nested measure concentrates in a single
non-degenerate basin. The outer fluctuations are of size $(\beta m)^{-1/2}$ per coordinate. The inner ones are of size $\beta^{-1/2}$, and
the displacement of the inner maximiser with $R$ adds $(\beta m)^{-1/2}$; hence $\beta_*$ in the bound on $\Sigma_L$. Finally,
$A_R=\operatorname{skew}(\bar R^\top\delta R)/\sqrt p$, with $\delta R=R-\bar R$, is a normalised projection onto $\frac{k(k-1)}2$ directions. The corollary is
conditional on these hypotheses, which we do not verify in general.

In the orbit model of \cref{sec:orbit} the leading term can be computed. Take $f=nc_1\cos(\theta+\varphi)-nc_2\cos\varphi$, with a
single outer well of curvature $c_2n$ at $\varphi=0$. For large $n$ the inner maximiser is $\theta\approx-\varphi$, so
$\Pi_{\rm skew}\approx-2(\Delta\varphi)^2$ (\cref{sec:orbit}). The outer measure is approximately Gaussian with variance $1/(\beta mnc_2)$ per replica,
so $\E(\Delta\varphi)^2=2/(\beta mnc_2)$, and
$\frac{\beta nm}2\int\E\langle\Pi_{\rm skew}\rangle=-2/c_2$. \Cref{tab:skewscale} confirms this for $\beta\in\{1,4\}$ and
$m\in\{\frac14,\frac12\}$. At $n=6400$ all three estimates agree with $-2$ to three digits. At $n\le400$ they lie $0.01$--$0.08$ below it, up
to $3.7$ standard errors, and the deviation is gone by $n=1600$. The negative derivative $\frac d{dt}F_{\beta,m}(0)$ of \cref{rem:rsb}(b) is an
effect of this kind.

We now turn to distinct saddle points. At zero temperature the nested measure sits on the exact min--max solution, and the
next identity describes exactly how pairs of competing solutions enter.

\begin{proposition}[Zero-temperature level-crossing identity]\label{prop:crossing}
In the setting of \cref{thm:rsb}, let $|\mathcal I_R|\ge2$. Assume that for every $t\in(0,1)$ the Gaussian vector
$(\sqrt t\,Z(x)+\sqrt{1-t}\,\Psi_Q(x))_{x\in\mathcal I_L\times\mathcal I_R}$ has a non-degenerate covariance. Define, for each $t$:
\begin{itemize}[nosep]
\item for each $R$, the maximiser $L^*(R)$ of $H_t(\cdot,R)$ (a.s.\ unique), and the inner value $\phi_t(R)=H_t(L^*(R),R)$;
\item the best and second-best minimisers $R_1^*,R_2^*$ of $\phi_t$ (a.s.\ unique), and the corresponding points $x_i^*=(L^*(R_i^*),R_i^*)$;
\item the spacing $G_t=\phi_t(R_2^*)-\phi_t(R_1^*)$ between the two best outer candidates, which is a.s.\ positive.
\end{itemize}
(Uniqueness holds because, by the non-degeneracy hypothesis, every non-zero linear combination of the coordinates of the Gaussian
vector has positive variance. So for distinct points $x\neq y$ the difference $H_t(x)-H_t(y)$ has, given $f$, a non-degenerate Gaussian
law, and $\mathbb P(H_t(x)=H_t(y))=0$. There are finitely many pairs, so a.s.\ no two points tie. A tie between two inner maximisers
for the same $R$ is a tie between two points, and so is a tie $\phi_t(R)=\phi_t(R')$, between $(L^*(R),R)$ and $(L^*(R'),R')$. This holds even
when $f$ has symmetries, for instance when it depends on $R$ only through $\norm R$: the Gaussian terms break the tie, and the
hypothesis rules out the cases where they cannot.)
Then
\[
\E V_1-\E V_0=\frac n2\int_0^1\lim_{h\downarrow0}\frac1h\,\E\big[\Pi(x_1^*,x_2^*)\,\mathbf 1\{G_t<h\}\big]\,dt
=\frac n2\int_0^1p_{G_t}(0^+)\,\E\big[\Pi(x_1^*,x_2^*)\,\big|\,G_t=0\big]\,dt ,
\]
where the integrals over $t$ are improper at the endpoints. The second form is a rewriting of the first, with
$p_{G_t}(0^+)=\lim_{h\downarrow0}\mathbb P(G_t<h)/h$ the density of the spacing at $0$, and the conditional expectation defined as the
corresponding limit of ratios.
\end{proposition}
\noindent The proof is in \cref{app:proofs}. It passes directly to the $\beta\to\infty$ limit of \cref{prop:rsb} at $m=1$ by a change of
variables and dominated convergence, identifying both the limit of $\beta\,\E\langle\Pi\rangle_t$ and the limit of the tie ratio as $h\downarrow0$ with the
same explicit integral over the tie hyperplanes. (Geometrically, the same integral represents the distributional Hessian of the
piecewise-linear map $H\mapsto\min_R\max_LH$, which is carried by the polyhedral faces where two outer candidates tie.)

\begin{remark}[Size of the index sets; a jittered version]\label{rem:crossing-size}
The non-degeneracy hypothesis restricts the size of the index sets, in two ways.
\begin{itemize}[nosep]
\item The vector in question is a linear image of $(X,g,h)$, which has $np+(n+p)k$ coordinates. So the hypothesis requires
$|\mathcal I_L||\mathcal I_R|\le np+(n+p)k$. Indeed, $Z(x)=\tr(L^\top XR)$ is linear in $X$ and $\Psi_Q(x)$ is linear in $(g,h)$, so the vector is
$A\zeta$ for a standard Gaussian $\zeta\in\R^N$, $N=np+(n+p)k$, and a $|\mathcal I_L||\mathcal I_R|\times N$ matrix $A$. Its covariance $AA^\top$ has
rank at most $N$, and it can be non-degenerate only if its size $|\mathcal I_L||\mathcal I_R|$ is at most $N$.
\item For fixed $L$ the map $R\mapsto\sqrt t\,Z+\sqrt{1-t}\,\Psi_Q$ is affine. If the points of $\mathcal I_R$ were affinely dependent, i.e.\
$\sum_Rc_RR=0$ with $\sum_Rc_R=0$ and $c\neq0$, then $\sum_Rc_RH_t(L,R)$ would be deterministic. So the points must be affinely
independent in $\R^{p\times k}$, i.e.\ $|\mathcal I_R|\le pk+1$, and likewise $|\mathcal I_L|\le nk+1$.
\end{itemize}
For larger sets, in particular for fine nets, one can add a small independent noise (\emph{jitter}). The proof uses the
hypothesis only through the conditional law of $H_t$ given $f$. Let $(\xi_x)$ be i.i.d.\ standard Gaussian, independent of
everything, and replace $f$ by $f+\eta\xi$ with $\eta>0$, conditioning on $f$ only. Then the conditional covariance of $H_t$ is
$\Sigma_t+\eta^2I\succ0$ for every $t\in[0,1]$. And $D$ is unchanged, because $\eta\xi$ is not interpolated. The proof therefore gives the
identity for the jittered problem with no hypothesis on the index sets. Since
$\E|V_t^\eta-V_t|\le\eta\,\E\max_x|\xi_x|\le\eta\sqrt{2\log(2|\mathcal I_L||\mathcal I_R|)}$,
\[
\E V_1-\E V_0=\lim_{\eta\downarrow0}\frac n2\int_0^1\lim_{h\downarrow0}\frac1h\,\E\big[\Pi(x_1^{*,\eta},x_2^{*,\eta})\,\mathbf 1\{G^\eta_t<h\}\big]\,dt
\]
for all non-empty finite index sets with $|\mathcal I_R|\ge2$. \Cref{cor:spacing} below holds in the same way, with $\int_0^1p_{G_t}(0^+)\,dt$
replaced by its $\liminf_{\eta\downarrow0}$. Whether the limit $\eta\downarrow0$ can be taken inside, without any non-degeneracy, we have not
determined. \Cref{fig:static}(d) checks the formula in both regimes, with no jitter. For $12\times10$ sets at $p=10$ the hypothesis
holds (checked numerically for every set), and the check tests the proved statement. For $40\times40$ sets at $p=20$ it fails,
since the rank is $840$ ($k=1$) or $879$ ($k=2$) out of $1600$. The agreement there is evidence that the formula itself holds more
generally.
\end{remark}

\paragraph{Mechanism of \cref{prop:crossing}.} The proof in \cref{app:proofs} realises \cref{prop:crossing} directly as the $\beta\to\infty$
limit of \cref{prop:rsb} at $m=1$. Near a tie between two outer candidates with gap $G$, the two-replica pair weight behaves like
$\sigma'(\beta G)=\sigma(\beta G)\big(1-\sigma(\beta G)\big)=e^{-\beta G}/(1+e^{-\beta G})^2$, where $\sigma(u)=1/(1+e^{-u})$ is the logistic
function. In the proof the gap is signed: for an ordered pair of candidates, $v=\beta$ times the difference of their values ranges
over $\R$, and $|v|=\beta G$. Integrating over $v$ uses $\int_{\R}\sigma'(v)\,dv=1$ and cancels $\beta$, leaving $\frac n2 p_G(0^+)$. Pairs of saddle points thus
enter only at the instants where they tie for the optimum, weighted by the density of ties and by their $\Pi$ (which for $k=1$ is
$\frac14 d_L^2 d_R^2$).

\begin{corollary}[Spacing criterion]\label{cor:spacing}
Under the assumptions of \cref{prop:crossing}, put $\bar\Pi=\max_{x,y}|\Pi(x,y)|$, so that $\bar\Pi\le\frac14\max d_L^2d_R^2+c_Q\max d_Ld_R$ by \cref{lem:mcs}.
Then
\[
\big|\E v_1-\E v_0\big|\le\frac{\bar\Pi}2\int_0^1p_{G_t}(0^+)\,dt ,
\]
and for $k=1$ the left side is non-negative. The normalised gap therefore vanishes whenever the spacing between the two best
competing saddle points spreads on a scale $\gg1$, for every $k$ and regardless of the sign of $\Pi_{\rm skew}$.
\end{corollary}
\begin{proof}
In the first form of \cref{prop:crossing}, bound $|\Pi(x_1^*,x_2^*)|\le\bar\Pi$; then $\frac1h\E[|\Pi|\mathbf 1\{G_t<h\}]\le\bar\Pi\,\mathbb P(G_t<h)/h\to\bar\Pi\,p_{G_t}(0^+)$.
Divide by $n$. For $k=1$, $\Pi\ge0$ by \cref{lem:mcs}.
\end{proof}

\begin{remark}[Combining the two regimes; heuristic]\label{rem:regimes}
For continuous index sets, split the outer measure into basins. \Cref{lem:skewdec,cor:intra} control pairs within a basin:
$O(1)$ for the skew part and $O(n/\beta)$ for the non-negative symmetric part. \Cref{prop:crossing} controls pairs in different
basins. Ties in $f$ are generically broken by the Gaussian terms at scale $\sqrt n$, so $p_G(0)=O(n^{-1/2})$ and the normalised gap is
$O(n^{-1/2})$. \Cref{tab:skewscale} shows this for three exactly tied wells:
\begin{itemize}[nosep]
\item the skew part grows like $\sqrt n$;
\item the ratio of skew to symmetric part lies between $-0.32$ and $-0.39$, close to the zero-temperature value
$\Pi_{\rm skew}/\Pi_{\rm sym}=-\frac13$ for wells $2\pi/3$ apart;
\item the normalised gap decays like $n^{-1/2}$, and there is no visible $\beta$-dependence.
\end{itemize}
The only regime in which pairs of saddle points contribute at order $n$ is the \emph{glassy} one, where distinct saddle points
have values within $O(1)$ of each other with positive density. There the gap is genuinely of order $n$, and for $k>1$ its sign is the
question settled, asymptotically, by \cref{thm:mgordon} below. We have not written out the basin decomposition in general, so this
remark is a heuristic combination of two rigorous statements.
\end{remark}

\section{An asymptotic matrix Gordon inequality}\label{sec:mgordon}

This section removes the skew term in the limit $n\to\infty$. The tool comes from vector spin glasses, and we first describe it.

\paragraph{Removing the skew term: synchronization.} In vector spin glasses the overlap matrix $\sigma^1\sigma^{2\top}/N$ of two replicas
is not symmetric a priori either. A small perturbation of the Hamiltonian enforces the Ghirlanda--Guerra (GG) identities
\citep{ghirlanda1998}, defined below, and these force the antisymmetric part of the overlap to vanish in the limit. This is
Panchenko's synchronization mechanism for the Potts and vector-spin models \citep{panchenko2018potts,panchenko2018vector}, which
builds on the multi-species case \citep{panchenko2015}; see also \citet{mourrat2023vector}. Two features of the two-level identity
make it applicable here.
\begin{itemize}[nosep]
\item $|\Pi_{\rm skew}|\le\norm{\operatorname{skew}\Gamma_L^{12}}_F\norm{\operatorname{skew}\Gamma_R^{12}}_F$. So it is enough to make \emph{one} side symmetric; we choose
the outer side $R$.
\item A perturbation acting on $R$ alone leaves every inner measure $\omega_R$ unchanged, and turns the outer marginal $\pi$ into an
ordinary Gibbs measure. Its log-partition function is convex in the perturbation parameters, which is what the derivation of
the GG identities needs. The min--max structure itself is never perturbed.
\end{itemize}

\paragraph{Overlap arrays and the GG identities.} Let $R^1,R^2,\dots$ be i.i.d.\ samples (replicas) from a random probability measure
on $\mathbb S_R(Q)$, and let $\mathcal R_{\ell\ell'}=R^{\ell\top}R^{\ell'}/p$ be their $k\times k$ overlap matrices. We use a calligraphic $\mathcal R$ for
overlaps, to distinguish them from the configurations $R^\ell$. Averaged over the randomness of the measure, the array
$(\mathcal R_{\ell\ell'})_{\ell,\ell'\ge1}$ is \emph{exchangeable}: its law does not change when a finite permutation is applied to both indices.
It is also a Gram array, with diagonal $\mathcal R_{\ell\ell}=Q$, and $\mathcal R_{\ell'\ell}=\mathcal R_{\ell\ell'}^\top$. The GG identities say, in words, the
following. Given the overlaps among the first $s$ replicas, the overlap of replica $1$ with a new replica $s+1$ is, in law,
\begin{itemize}[nosep]
\item with probability $\frac1s$, an independent copy of $\mathcal R_{12}$;
\item with probability $\frac1s$ each, a copy of $\mathcal R_{1\ell}$, for $\ell=2,\dots,s$.
\end{itemize}
Below this is stated for a rich family of scalar functions of the overlaps. For $u\in\R^k$ and a $k\times k$ matrix $A$ we write
$(Au,u)=u^\top Au$, and $A^{\circ q}$ for the Hadamard (entrywise) power, $(A^{\circ q})_{ab}=A_{ab}^q$.

\begin{theorem}[Symmetry of Ghirlanda--Guerra overlap arrays]\label{thm:panchenko}
Fix $Q\succ0$, and let $(\mathcal R_{\ell\ell'})_{\ell,\ell'\ge1}$ be an exchangeable array of $k\times k$ matrices that is a limit in distribution of
overlap arrays $R^{\ell\top}R^{\ell'}/p$ of configurations on $\mathbb S_R(Q)$. In particular it has bounded entries, the array
$(\mathcal R^{ab}_{\ell\ell'})_{(\ell,a),(\ell',b)}$ is positive semi-definite, and $\mathcal R_{\ell\ell}=Q$. Suppose it satisfies the Ghirlanda--Guerra
identities
\[
\E\,\Phi\,\mathcal Q_{1,s+1}=\frac1s\,\E\Phi\,\E\mathcal Q_{1,2}+\frac1s\sum_{\ell=2}^s\E\,\Phi\,\mathcal Q_{1,\ell}
\]
for all $s\ge2$, all bounded measurable functions $\Phi$ of $(\mathcal R_{\ell\ell'})_{\ell,\ell'\le s}$, and all
\[
\mathcal Q_{\ell\ell'}=\varphi\big((\mathcal R^{\circ q}_{\ell\ell'}\lambda^1,\lambda^1),\dots,(\mathcal R^{\circ q}_{\ell\ell'}\lambda^r,\lambda^r)\big)
\]
with $q,r\ge1$, $\lambda^j\in[-1,1]^k$ and $\varphi:\R^r\to\R$ bounded measurable. Then $\mathcal R_{\ell\ell'}=\mathcal R_{\ell\ell'}^\top$ almost surely for
$\ell\ne\ell'$.
\end{theorem}
\noindent The proof is given in full in \cref{app:sync} (\cref{prop:sym}). It follows Panchenko's argument for the Potts model
\citep[Section~6, proof of Theorem~3, Step~5]{panchenko2018potts}. Where Panchenko finds two vertex sets with all edges oriented one
way by the Erd\H{o}s--Hajnal--Pach theorem, we use the elementary \cref{lem:tourn}. The proof cites one structural result on GG
arrays, synchronization (\cref{fact:sync}), whose hypotheses are abstract and are verified there. It also uses the positivity of
near-equal configurations, which follows directly from the GG identities (\cref{lem:near}). The idea is as follows. By
synchronization, the diagonal entries $\mathcal R^{aa}$, the sums $\mathcal R^{ab}+\mathcal R^{ba}$ and the sums $(\mathcal R^{ab})^2+(\mathcal R^{ba})^2$ are all
functions of the trace $\tr\mathcal R$. So the pair $\{\mathcal R^{ab},\mathcal R^{ba}\}$ is determined by the trace up to order. Among many replicas with nearly
equal pairwise traces, a transitive subtournament orients all pairs between two large groups the same way. Averaging the Gram
vectors over the two groups then forces $\mathcal R^{ab}=\mathcal R^{ba}$.

We can now state the main result. Here $V_t$ is the value of the interpolation of \cref{sec:two-level}, so $V_1$ is the original
value and $V_0$ the matrix Gordon auxiliary value.

\begin{theorem}[Asymptotic matrix Gordon inequality on Gram shells]\label{thm:mgordon}
Fix $k$, $\alpha$, $Q_L,Q_R\succ0$, and let $p\to\infty$ with $n/p\to\alpha$. For each $n$ let $\mathcal I_L\subset\mathbb S_L$ and $\mathcal I_R\subset\mathbb S_R$ be
non-empty and compact. Measure distances by
\[
d\big((L,R),(L',R')\big)=\frac{\norm{L-L'}_F}{\sqrt n}+\frac{\norm{R-R'}_F}{\sqrt p}.
\]
Let $f=f_n$ be deterministic with $|f(x)-f(x')|\le n\,\varpi(d(x,x'))$ for a fixed modulus $\varpi$, i.e.\ a non-decreasing
$\varpi:[0,\infty)\to[0,\infty)$ with $\varpi(\delta)\to0$ as $\delta\downarrow0$. Then
\[
\liminf_{n\to\infty}\frac1n\big(\E V_1-\E V_0\big)\ge0,
\]
for every $k$, with no convexity and no assumption on the number or arrangement of saddle points. (Compactness of
$\mathcal I_L,\mathcal I_R$ is used only so that $\min$ and $\max$ are attained; the proof applies unchanged to arbitrary non-empty subsets of
the shells with $\inf$ and $\sup$.)
\end{theorem}

\subsection{Proof of the asymptotic matrix Gordon inequality}\label{sec:mgordon-proof}
The plan is as follows. We discretise the index sets (Step 1) and add a small random perturbation of the outer level (Step 2).
The perturbation costs $o(n)$ in the values, and it makes the outer replicas satisfy the GG identities approximately (Step 3). By
\cref{thm:panchenko}, the outer overlaps then become symmetric in the limit (Step 4). So the skew term in \cref{thm:rsb} vanishes
after division by $n$ (Step 5).

\begin{proof}[Proof of \cref{thm:mgordon}]
Fix $\beta\ge1$, $m=1$ and $\delta\in(0,1)$, and put $\tau_n=n^{3/8}$. Constants $C$ depend on $k$, $\alpha$ and $Q$ only.

\emph{Step 1: nets.} The shell $\mathbb S_L$ lies in the ball of radius $\sqrt{n\tr Q_L}$ in $\R^{n\times k}$. So there is a $\delta$-net
$\mathcal N_L\subset\mathcal I_L$ in the distance $\norm{L-L'}_F/\sqrt n$ with $|\mathcal N_L|\le(C/\delta)^{nk}$, and likewise $\mathcal N_R\subset\mathcal I_R$ with
$|\mathcal N_R|\le(C/\delta)^{pk}$. Both nets consist of points of the shells. Let $\omega_t=\sup\{|H_t(x)-H_t(x')|:x,x'\in\mathcal I_L\times\mathcal I_R,\ d(x,x')\le\delta\}$. Replacing
the index sets by the nets changes $V_t$ by at most $\omega_t$. (For each $R$, the maxima over $\mathcal I_L$ and $\mathcal N_L$ differ by at most
$\omega_t$; and every $R\in\mathcal I_R$ has a net point within $\delta$, which moves the inner maximum by at most $\omega_t$.) To bound $\omega_t$, use $|\tr(A^\top XB)|\le\norm X\norm A_F\norm B_F$ together with $\norm{L'}_F=\sqrt{n\tr Q_L}$ and $\norm R_F=\sqrt{p\tr Q_R}$ on the shells:
\[
|\tr(L^\top XR)-\tr(L'^\top XR')|\le\norm X\big(\norm{L-L'}_F\norm R_F+\norm{L'}_F\norm{R-R'}_F\big)\le C\norm X\sqrt{np}\,d(x,x'),
\]
and the analogous bounds $|\Psi_Q(x)-\Psi_Q(x')|\le C(\norm g_F\sqrt p+\norm h_F\sqrt n)\,d(x,x')$. Since $\E\norm X\le C$, $\E\norm g_F\le\sqrt{pk}$ and
$\E\norm h_F\le\sqrt{nk}$, and $f$ contributes at most $n\varpi(\delta)$, we get $\E\omega_t\le n(C\delta+\varpi(\delta))$.

\emph{Step 2: perturbation of the outer level.} Let $\Theta$ be the countable set of parameters
\[
\theta=(q,r,\lambda^1,\dots,\lambda^r,n_1,\dots,n_r),\qquad q,r\ge1,\ n_j\ge0,\ \lambda^j\in([-1,1]\cap\mathbb Q)^k\setminus\{0\},
\]
enumerated as $\theta\mapsto j(\theta)\in\{1,2,\dots\}$. For each $\theta$ let $Y_\theta$ be a centred Gaussian process on $\mathbb S_R$, independent of
everything else, with covariance
\[
C_\theta(R,R')=\E Y_\theta(R)Y_\theta(R')=\prod_{j\le r}\big((\Gamma^{\circ q}\lambda^j,\lambda^j)\big)^{n_j},\qquad \Gamma=R^\top R'/p .
\]
We check that this is a valid covariance with constant diagonal.
\begin{itemize}[nosep]
\item It is positive semi-definite: $(\Gamma^{\circ q}\lambda,\lambda)=\sum_{a,b}\lambda_a\lambda_b\Gamma_{ab}^q=p^{-q}\ip{\sum_a\lambda_aR_{\cdot a}^{\otimes q}}{\sum_b\lambda_bR'^{\otimes q}_{\cdot b}}$
is a Gram kernel, and products of positive semi-definite kernels are positive semi-definite (Schur product theorem).
\item On the shell its diagonal is the constant $c_\theta=\prod_j(Q_R^{\circ q}\lambda^j,\lambda^j)^{n_j}$. This is strictly positive: $Q_R^{\circ q}\succ0$ by the
Schur product theorem applied $q-1$ times to $Q_R\succ0$, and $\lambda^j\neq0$. (This is why $\lambda^j=0$ is excluded. For $\lambda^j=0$ and $n_j\ge1$ the
covariance vanishes identically, and its GG identity is the trivial $0=0$.)
\item By Cauchy--Schwarz for positive semi-definite kernels, $|C_\theta(R,R')|\le\sqrt{C_\theta(R,R)C_\theta(R',R')}=c_\theta$. We divide $Y_\theta$ by
$\sqrt{c_\theta}$, so that $|C_\theta|\le1$ and $C_\theta=1$ on the diagonal. This does not change the GG identities, which are linear in
$C_\theta$.
\end{itemize}
For $u=(u_\theta)\in[1,2]^\Theta$ put $Y_u=\sum_\theta2^{-j(\theta)}u_\theta Y_\theta$. Then $\mathrm{Var}\,Y_u(R)\le\sum_j4^{1-j}\le C$. Replace $f$ by
\[
f_u(L,R)=f(L,R)-\frac{\tau_n}{\beta m}Y_u(R).
\]
This term is independent of $(X,g,h)$, as \cref{thm:rsb} allows. By the Gaussian maximal inequality over the net,
$\E\sup_{\mathcal N_R}|Y_u|\le C\sqrt{pk\log(C/\delta)}$, so the values change by at most $C\tau_n\sqrt{p\log(C/\delta)}/\beta=o(n)$, since $\tau_n=n^{3/8}$, $\sqrt p=O(n^{1/2})$ and $3/8+1/2<1$.
The perturbation does not depend on $L$, so it cancels in every inner measure $\omega_R$. In the outer weight,
$Z_R^{-m}$ acquires the factor $(e^{-\beta\tau_nY_u(R)/(\beta m)})^{-m}=e^{\tau_nY_u(R)}$. So the outer marginal becomes
\[
\pi^u_t(R)\propto Z_R(t)^{-m}\,e^{\tau_nY_u(R)},\qquad R\in\mathcal N_R ,
\]
where $Z_R(t)$ is computed without the perturbation. We write $V_t^u$ for the values of the perturbed problem on the nets, and $\E_u$ for
the average over $u$ uniform on $[1,2]^\Theta$.

\emph{Step 3: Ghirlanda--Guerra identities for $\pi^u_t$.} The measure $\pi^u_t$ is a Gibbs measure on a finite subset of $\mathbb S_R$. Its random
Hamiltonian $\mathcal H=-m\log Z_R(t)$ is independent of $Y_u$, and it is perturbed by $\tau_nY_u$. \Cref{lem:gg} in \cref{app:sync}, which is
Panchenko's argument written out, derives the GG identities from such a perturbation. It uses three facts.
\begin{enumerate}[label=(\roman*),nosep]
\item The perturbation has constant self-covariance on the configuration space. This holds on the shell, by Step 2.
\item $\log\mathcal Z^u$, with $\mathcal Z^u=\sum_RZ_R^{-m}e^{\tau_nY_u(R)}$, is convex in each coefficient $\tau_n2^{-j(\theta)}u_\theta$, being a log-sum-exp of
affine functions.
\item Its fluctuations are $o(\tau_n^2)$.
\end{enumerate}
For (iii), $\log\mathcal Z^u$ is a Lipschitz function of the standard Gaussian variables underlying $X$, $g$, $h$ and $(Y_\theta)$. The variable
$\sqrt pX$ is a standard Gaussian matrix, and the gradient of $\log\mathcal Z^u$ in it is $-m\beta\sqrt{t/p}\,\langle LR^\top\rangle$, an average over the
nested measure. Its Frobenius norm is at most
\[
\frac{m\beta}{\sqrt p}\max\norm{LR^\top}_F=\frac{m\beta}{\sqrt p}\max\sqrt{\tr(R^\top R\,L^\top L)}=\frac{m\beta}{\sqrt p}\sqrt{np\tr(Q_RQ_L)}=m\beta\sqrt{n\tr(Q_LQ_R)},
\]
using $L^\top L=nQ_L$ and $R^\top R=pQ_R$ on the shells.
The gradients in $g$ and $h$ are bounded in the same way. The gradient in the perturbation is at most $\tau_n\max_R\mathrm{Var}(Y_u(R))^{1/2}\le C\tau_n$.
Gaussian concentration then gives
\[
\E|\log\mathcal Z^u-\E\log\mathcal Z^u|\le C(\beta m\sqrt n+\tau_n)=o(\tau_n^2),
\]
because $\tau_n^2=n^{3/4}\gg\sqrt n$. By \cref{lem:gg}, for every $t$, every $\theta$, $s\ge2$ and every $\Phi$ with $|\Phi|\le1$, the \emph{GG defect}
$\Delta^{\rm GG}_n(\Phi,\theta,s;t,u)$ of the overlap matrices $\Gamma_R^{\ell\ell'}=R^{\ell\top}R^{\ell'}/p$ of i.i.d.\ samples from $\pi^u_t$ (the difference of the two
sides of the GG identity, defined in \cref{lem:gg}) satisfies $\E_u|\Delta^{\rm GG}_n|\to0$. The identities extend from the covariance
functions $C_\theta$ to all test functions of \cref{thm:panchenko} by Stone--Weierstrass and approximation, as in Panchenko's proof (see
the verification at the end of \cref{app:sync}).

\emph{Step 4: symmetrization.} We claim
\[
\lim_{n\to\infty}\E_u\int_0^1\E\langle\norm{\operatorname{skew}\Gamma_R^{12}}_F\rangle_{\pi^u_t}\,dt=0 .
\]
The integrand is bounded by a constant $C$ (as $\norm{\Gamma_R^{12}}_F\le\tr Q_R$), so by dominated convergence it suffices to prove this for
each fixed $t$. Suppose it fails at some $t$. Then along a subsequence $\E_u\E\langle\norm{\operatorname{skew}\Gamma_R^{12}}_F\rangle\ge c>0$, and since the
integrand is at most $C$,
\[
\mathbb P_u\big(\E\langle\norm{\operatorname{skew}\Gamma^{12}_R}_F\rangle\ge c/2\big)\ge\frac c{2C}.
\]
Fix a countable family of test functions $(\Phi_i,\theta_i,s_i)_{i\ge1}$ that is dense in the sense of the verification in \cref{app:sync}.
For each $i$, $\E_u|\Delta^{\rm GG}_n(\Phi_i,\theta_i,s_i)|\to0$ by Step 3. By Markov's inequality and a diagonal argument there are $\eta_n\to0$ and
$i_n\to\infty$ such that $\mathbb P_u(|\Delta^{\rm GG}_n(\Phi_i,\theta_i,s_i)|>\eta_n\text{ for some }i\le i_n)\to0$. For large $n$ this probability is below
$c/(2C)$. So there are deterministic $u^n$ at which all the defects with $i\le i_n$ are at most $\eta_n$, and
$\E\langle\norm{\operatorname{skew}\Gamma^{12}_R}_F\rangle\ge c/2$.

Under $\E(\pi^{u^n}_t)^{\otimes\infty}$ the array $(\Gamma_R^{\ell\ell'})$ is exchangeable, has bounded entries, is a Gram array, and has diagonal
$Q_R$. Bounded arrays are tight, so a further subsequence converges in finite-dimensional distributions to an array $(\mathcal R_{\ell\ell'})$.
The limit has the same four properties, and it satisfies the GG identities for every $(\Phi_i,\theta_i,s_i)$, since each defect tends to
zero. By the verification at the end of \cref{app:sync} it therefore satisfies the hypotheses of \cref{thm:panchenko}, so its
off-diagonal entries are symmetric. But $\E\norm{\operatorname{skew}\mathcal R_{12}}_F$ is a bounded continuous functional of the array, so it is the limit of
$\E\langle\norm{\operatorname{skew}\Gamma^{12}_R}_F\rangle\ge c/2$. This is a contradiction.

\emph{Step 5: conclusion.} Apply \cref{thm:rsb} to the perturbed problem on the nets. By Cauchy--Schwarz,
$|\Pi_{\rm skew}|\le\norm{\operatorname{skew}\Gamma_L^{12}}_F\norm{\operatorname{skew}\Gamma_R^{12}}_F\le c_L\norm{\operatorname{skew}\Gamma_R^{12}}_F$, with $c_L=(\norm{Q_L}\tr Q_L)^{1/2}$,
because $\norm{\Gamma^{12}_L}_F=\norm{L^{1\top}L^2}_F/n\le\norm{L^1}\norm{L^2}_F/n=\sqrt{n\norm{Q_L}}\sqrt{n\tr Q_L}/n=c_L$. The entropy term is
$\eps_{\beta,m}\le nk\log(C/\delta)/\beta+pk\log(C/\delta)/(\beta m)$. So \cref{thm:rsb} gives
\[
\E V_1^u-\E V_0^u\ge-\frac{\beta nm}2c_L\int_0^1\E\langle\norm{\operatorname{skew}\Gamma_R^{12}}_F\rangle_{\pi^u_t}\,dt-\frac{nk\log(C/\delta)}\beta-\frac{pk\log(C/\delta)}{\beta m}.
\]
Average over $u$ and divide by $n$. The skew term tends to zero by Step 4, since $\beta$ and $m=1$ are fixed. Going back from $V_t^u$ to
$V_t$ costs $n(C\delta+\varpi(\delta))$ for each $t\in\{0,1\}$ by Step 1, and $o(n)$ by Step 2. Since $p/n\to1/\alpha$,
\[
\liminf_n\frac1n(\E V_1-\E V_0)\ge-k\log(C/\delta)\Big(\frac1\beta+\frac1{\alpha\beta}\Big)-2(C\delta+\varpi(\delta)).
\]
Let $\beta\to\infty$ and then $\delta\to0$.
\end{proof}

\begin{remark}[Scope of \cref{thm:mgordon}]\label{rem:mgordon}
\begin{enumerate}[label=(\alph*),nosep]
\item The perturbation acts on the outer replicas only, and the min--max structure is never perturbed. This avoids the lack of
convexity of the nested functional in perturbations of the inner level. Symmetrizing $L$ instead would require GG identities for
the inner measures $\omega_R$ jointly over different $R$, which is not needed.
\item The statement is asymptotic and one-sided. For $k=1$, \cref{thm:rsb}(a) gives it at every $n$. For $k>1$ the finite-$n$
monotonicity genuinely fails (\cref{rem:rsb}(b)), and so does the endpoint inequality (\cref{prop:counter}), but within a basin only
by $O(1)$: exactly so in \cref{prop:counter}, and under its hypotheses by \cref{cor:intra}. The reverse inequality, and hence
equality, needs either convexity (a CGMT-type min--max exchange, which requires leaving the shells) or the spacing criterion of
\cref{cor:spacing}.
\item The proof is complete except for one published structural result on Ghirlanda--Guerra arrays, synchronization
(\cref{fact:sync}). Its hypotheses are abstract properties of the limiting arrays and are verified in \cref{app:sync}. The GG
identities for the non-Gaussian outer Hamiltonian $-m\log Z_R$ are proved there (\cref{lem:gg}), and so is the symmetry argument
(\cref{prop:sym}).
\end{enumerate}
\end{remark}

\subsection{Sharpness: no finite-\texorpdfstring{$n$}{n} version for \texorpdfstring{$k\ge2$}{k ≥ 2}}\label{sec:counter}

\Cref{thm:mgordon} is asymptotic, and this cannot be improved. For $k\ge2$ Gordon's inequality is false at finite $n$, by an amount
of order one. The example is the orbit model of \cref{sec:orbit} with one outer well.

\begin{proposition}[A finite-$n$ counterexample]\label{prop:counter}
Consider the orbit model of \cref{sec:orbit} ($k=2$, $Q_L=Q_R=I$) with
\[
f(\theta,\varphi)=n\,c_1\cos(\theta+\varphi)-n\,c_2\cos\varphi,\qquad c_1,c_2>0 .
\]
Then $\E V_t=n(c_1-c_2)+\frac1{c_1}-\frac{2+2t}{c_2}+O(n^{-1/2})$. In particular
\[
\E V_1-\E V_0=-\frac2{c_2}+O(n^{-1/2}),
\]
which is negative for $n$ large. For $k>2$ take $Q_L=Q_R=I_k$, let the orbits act on the first two columns, and keep the
remaining columns fixed and orthogonal to the first two. Let the landscape be a bounded function of the first two columns only,
for example $f$ above. Since $Q=I_k$, both $\tr(L^\top XR)$ and $\Psi_Q$ are sums over columns. So the fixed columns add the same
centred Gaussian variable to $H_t$ at every index. The rest of $H_t$ is bounded on the orbits, so $V_t$ shifts by this variable,
which has mean zero. This leaves $\E V_t$, and hence the conclusion, unchanged.
\end{proposition}
\noindent The proof, a second-order expansion of the inner maximisation and then of the outer minimisation, is in
\cref{app:proofs}. In words: the inner maximiser follows $\theta\approx-\varphi$, so along it the original field depends on
$\varphi-\theta\approx2\varphi$ and varies twice as fast as the auxiliary one. The outer minimum gains more from the faster field, which
lowers $\E V_1$.

Since $\max_\theta$ has a closed form here, $V_t$ can be computed exactly. \Cref{tab:skewscale} gives
$\E V_1-\E V_0=-2.005\pm0.035$ at $n=6400$ ($c_1=c_2=1$), and the three values of $t$ match $1/c_1-(2+2t)/c_2$ for $n$ from $100$ to $25600$. The
deficit equals the intra-basin skew contribution computed after \cref{cor:intra}. It is $O(1)$, and so invisible after division by $n$,
as \cref{thm:mgordon} requires.

\section{Off the shells}\label{sec:offshell}

So far the index sets lay on Gram shells. For general compact index sets the Gram matrices vary, and the frozen $\Psi_Q$ is replaced by
the Gordon auxiliary $\Omega_{\rm Gor}=\Psi_{\rm Gor}+f$ of \cref{sec:gordon}. The two sides behave differently.
\begin{itemize}[nosep]
\item Varying Gram matrices on the outer side are harmless: the index set is a union of thin shells, and a minimum over a union is
the minimum of the minima over the pieces.
\item On the inner side the Gram matrix has to be fixed, and then maximised outside the minimum over $R$.
\end{itemize}

\begin{theorem}[Off-shell asymptotic Gordon inequality]\label{thm:offshell}
Let $\mathcal I_L\subset\R^{n\times k}$ and $\mathcal I_R\subset\R^{p\times k}$ be non-empty and compact, with Gram matrices $\Gamma_L(L)$ and $\Gamma_R(R)$ in fixed compact
subsets $\mathcal K_L,\mathcal K_R$ of the positive definite cone. Let $f$ be as in \cref{thm:mgordon}, and let $V_1$ be the original value
\eqref{eq:intro-V}. For $Q\in\mathcal K_L$ and $\delta>0$ define the inner slice and the corresponding auxiliary value
\[
\mathcal I_L^{Q,\delta}=\{L\in\mathcal I_L:\norm{\Gamma_L(L)-Q}\le\delta\},\qquad V_{\rm aux}^{Q,\delta}=\min_{R\in\mathcal I_R}\max_{L\in\mathcal I_L^{Q,\delta}}\Omega_{\rm Gor}(L,R),
\]
with the convention $\max_\emptyset=-\infty$. (The slices depend on $n$ and may be empty.) Then, for every $\delta>0$,
\[
\liminf_{n\to\infty}\frac1n\Big(\E V_1-\sup_{Q\in\mathcal K_L}\E V_{\rm aux}^{Q,\delta}\Big)\ge-C\big(\delta+\varpi(C\delta)\big).
\]
\end{theorem}
\noindent The proof, in \cref{app:proofs}, reduces to thin shells, on which \cref{thm:mgordon} applies. The next exact identity shows
why the reduction is needed on the inner side. It is not used in the proof.

\begin{remark}[An exact off-shell identity]\label{lem:offshell}
Let $M(L)$ and $N(R)$ be measurable $k\times k$ factors with $M(L)M(L)^\top=\Gamma_L(L)$ and $N(R)N(R)^\top=\Gamma_R(R)$; for example symmetric
square roots or Cholesky factors. Write $M_x=M(L)$ and $N_x=N(R)$ for $x=(L,R)$. Let $\tilde G$ be a $k\times k$ standard Gaussian matrix
independent of everything, and put
\[
H_t=\sqrt t\big(\tr(L^\top XR)+\sqrt n\tr(\tilde G^\top M(L)^\top N(R))\big)+\sqrt{1-t}\big(\sqrt\alpha\tr(g^\top RM(L))+\tr(h^\top LN(R))\big)+f .
\]
The $\tilde G$ term is a matrix analogue of Gordon's term $\gamma\norm\ell\norm r$; with symmetric square roots it is the term used in \citet[Thm.~1]{bosch2025}, and it changes values by at most $C\sqrt n$. The three covariances
are:
\begin{itemize}[nosep]
\item $n\ip{\Gamma_L^{xy}}{\Gamma_R^{xy}}_F$ for $\tr(L^\top XR)$, by \cref{lem:cov};
\item $n\ip{M_xM_y^\top}{N_xN_y^\top}_F$ for the $\tilde G$ term, since $\E[\tr(\tilde G^\top A)\tr(\tilde G^\top B)]=\ip AB_F$ and
\[
\ip{M_x^\top N_x}{M_y^\top N_y}_F=\tr(N_x^\top M_xM_y^\top N_y)=\ip{M_xM_y^\top}{N_xN_y^\top}_F ;
\]
\item $n\ip{\Gamma_R^{xy}}{M_xM_y^\top}_F+n\ip{\Gamma_L^{xy}}{N_xN_y^\top}_F$ for the auxiliary term, as in \cref{lem:cov}.
\end{itemize}
So the covariance difference factorises:
\[
D(x,y)=n\,\ip{\Gamma_L^{xy}-M_xM_y^\top}{\Gamma_R^{xy}-N_xN_y^\top}_F .
\]
It vanishes on the diagonal, where $M_xM_x^\top=\Gamma_L^{xx}$, and for pairs sharing $R$. Hence the computation of \cref{prop:rsb} applies on
arbitrary finite index sets, with no constant and no Onsager term:
\[
\frac d{dt}F_{\beta,m}=\frac{\beta nm}2\,\E\big\langle\ip{\Gamma_L^{12}-M_1M_2^\top}{\Gamma_R^{12}-N_1N_2^\top}_F\big\rangle_t .
\]
For $k=1$ the factors are norms, the bracket is $(\ip{\ell^1}{\ell^2}-|\ell^1||\ell^2|)(\ip{r^1}{r^2}-|r^1||r^2|)/(np)\ge0$, and one recovers
Gordon's theorem on arbitrary compact sets (\cref{rem:rsb-mult}(d)). For $k>1$ and replicas on \emph{different} Gram shells, the
centring $M_1M_2^\top$ is a product of two different factors. Then $\sym(M_1M_2^\top)-\sym\Gamma^{12}$ is not positive semi-definite in general.
Already for $\Gamma^{12}=-M_1M_2^\top$ it equals $2\sym(M_1M_2^\top)$, which can be indefinite. With symmetric square roots this is realised by
$L^2=-L^1\Gamma_1^{-1/2}\Gamma_2^{1/2}$, where $\Gamma_i=\Gamma_L(L^i)$; indeed the symmetric part of a product of two positive definite matrices can be
indefinite. So even the symmetric sector loses its sign when the inner Gram matrix varies. This is why \cref{thm:offshell} fixes it
before the minimum over $R$.
\end{remark}

\section{Numerical verification and discussion}\label{sec:discussion}

\subsection{Numerical verification}\label{sec:numerics}
All checks use small, explicitly constructed problems in which every quantity of the identities can be computed. There are two
kinds:
\begin{itemize}[nosep]
\item finite index sets of random points on random shells, with an i.i.d.\ Gaussian landscape $f$ (\cref{tab:rsb});
\item the $k=2$ rotation orbits of \cref{sec:orbit}, on which the model reduces exactly to $2\times2$ Gaussian matrices and can be run up
to $n=25600$ (\cref{tab:skewscale}, \cref{fig:static}).
\end{itemize}
``$\pm$'' is one standard error. The scripts are listed in \cref{app:scripts}, the logs are in \texttt{results/}, and the data for the
figure are in \texttt{paper2\_data/} available on GitHub\footnote{\url{https://github.com/DBosch0/Gaussian-Comparison-Formalization/tree/master/python}.}

\paragraph{The two-level identity is exact.} The top block of \cref{tab:rsb} compares a finite-difference estimate of
$\frac d{dt}F_{\beta,m}$ (with common random numbers) with $\frac{\beta nm}2\E\langle\Pi\rangle_t$, including all constants, for $k=1,2$ and several
$(\beta,m,t)$. The two agree within $0.7$ standard errors. The skew part is exactly zero for $k=1$, and small but non-zero for $k=2$. The
exact skew decomposition of \cref{lem:skewdec} agrees with a direct evaluation to $10^{-10}$ on random measures for $k=2,3$
(\texttt{skewdecomp.py}). The covariance formula of the off-shell identity (\cref{lem:offshell}) agrees with a Monte Carlo estimate
for both symmetric square roots and Cholesky factors (\texttt{gammacheck.py}; e.g.\ $47.50$ against $47.43$, and $|D|\le0.25$ where the
formula gives $0$).

\paragraph{One-sided comparison.} At zero temperature, with random non-convex landscapes and many saddle points, $\E V_1-\E V_0$
is positive in all instances (middle block of \cref{tab:rsb}): about $6$ for $k=1$, and between $9.5$ and $16.6$ for $k=2$. This holds
even though, for $k=2$, $\Pi_{\rm skew}$ is negative for some pairs, down to $-0.70$.

\paragraph{The skew term at finite $n$.} On the rotation orbits with landscape $c\cos(\theta+\varphi)$, which aligns $\theta\approx-\varphi$
and makes $\Pi_{\rm skew}$ negative, $\frac d{dt}F_{\beta,m}$ is negative at $t=0$ for $c\ge20$ (bottom block of \cref{tab:rsb}). So the
interpolation is not monotone for $k>1$ (\cref{rem:rsb}(b)). \Cref{fig:static}(a) shows that in a single outer basin
the integrated skew contribution converges to the predicted value $-2/c_2=-2$ for $n$ up to $6400$, independently of $\beta$ and $m$,
as computed after \cref{cor:intra}. \Cref{fig:static}(b) shows the counterexample of \cref{prop:counter} at exact zero temperature. The
values $\E V_t-n(c_1-c_2)$ match the prediction $1/c_1-(2+2t)/c_2$ at $t=0,\frac12,1$ for $n$ from $100$ to $25600$, so
$\E V_1-\E V_0\to-2/c_2<0$.

\paragraph{Distinct saddle points.} With three exactly tied wells $2\pi/3$ apart, the skew part grows like $\sqrt n$ while the
normalised gap decays like $n^{-1/2}$ (\cref{fig:static}(c), \cref{tab:skewscale}), with no visible dependence on $\beta$, as described
in \cref{rem:regimes}. \Cref{fig:static}(d) checks the level-crossing identity of \cref{prop:crossing}. The windowed estimate
$\frac n2\E_t[\Pi\,\mathbf 1\{G_t<h\}]/h$, divided by the directly computed $\E V_1-\E V_0$, approaches $1$ as $h\downarrow0$ for $k=1$ and $k=2$.
It does so both for small sets that satisfy the non-degeneracy hypothesis and for larger sets that violate it. At $h=0.1$ the eight
ratios lie between $0.974\pm0.033$ and $1.024\pm0.022$, all within $1.1$ standard errors of $1$. The remaining bias at larger $h$ is the
expected windowing effect, between $3\%$ and $11\%$ at $h=0.4$.

\begin{figure}[!htbp]
\centering
\begin{tikzpicture}
\begin{groupplot}[
  group style={group size=2 by 2, horizontal sep=1.8cm, vertical sep=2.0cm},
  width=0.47\textwidth, height=0.40\textwidth,
  tick label style={font=\scriptsize}, label style={font=\small}, title style={font=\small},
  legend style={font=\scriptsize, draw=none, fill=white, fill opacity=0.8, text opacity=1},
  legend cell align=left,
  log ticks with fixed point,
]
\nextgroupplot[title={(a) skew term in one basin},
  xmode=log, xmin=70, xmax=9000, xtick={100,400,1600,6400},
  ymin=-2.16, ymax=-1.92, ytick={-2.15,-2.1,-2.05,-2,-1.95},
  yticklabel style={/pgf/number format/fixed, /pgf/number format/precision=2},
  xlabel={$n$}, ylabel={$\frac{\beta nm}2\int_0^1\E\langle\Pi_{\rm skew}\rangle_t\,dt$},
  legend pos=south east]
\addplot[only marks, mark=*, blue, error bars/.cd, y dir=both, y explicit]
  table[x expr=\thisrow{n}*0.9, y=b1m05, y error=b1m05_err] {orbit_single.dat};
\addlegendentry{$\beta=1$, $m=\frac12$}
\addplot[only marks, mark=square*, red, error bars/.cd, y dir=both, y explicit]
  table[x=n, y=b4m05, y error=b4m05_err] {orbit_single.dat};
\addlegendentry{$\beta=4$, $m=\frac12$}
\addplot[only marks, mark=triangle*, black!60!green, error bars/.cd, y dir=both, y explicit]
  table[x expr=\thisrow{n}*1.1, y=b4m025, y error=b4m025_err] {orbit_single.dat};
\addlegendentry{$\beta=4$, $m=\frac14$}
\addplot[dashed, gray, domain=70:9000, samples=2] {-2};
\addlegendentry{$-2/c_2$}
\nextgroupplot[title={(b) finite-$n$ counterexample, $k=2$},
  xmode=log, xmin=70, xmax=36000, xtick={100,400,1600,6400,25600},
  ymin=-3.5, ymax=-0.5, xlabel={$n$}, ylabel={$\E V_t-n(c_1-c_2)$},
  legend columns=3, legend style={at={(0.5,0.665)}, anchor=center}]
\addplot[only marks, mark=*, blue, error bars/.cd, y dir=both, y explicit]
  table[x=n, y=t0, y error=t0_err] {counter.dat};
\addlegendentry{$t=0$}
\addplot[only marks, mark=square*, red, error bars/.cd, y dir=both, y explicit]
  table[x=n, y=t05, y error=t05_err] {counter.dat};
\addlegendentry{$t=\frac12$}
\addplot[only marks, mark=triangle*, black!60!green, error bars/.cd, y dir=both, y explicit]
  table[x=n, y=t1, y error=t1_err] {counter.dat};
\addlegendentry{$t=1$}
\addplot[dashed, blue, domain=70:36000, samples=2, forget plot] {-1};
\addplot[dashed, red, domain=70:36000, samples=2, forget plot] {-2};
\addplot[dashed, black!60!green, domain=70:36000, samples=2, forget plot] {-3};
\nextgroupplot[title={(c) three tied wells: normalised gap},
  xmode=log, ymode=log, xmin=70, xmax=9000, xtick={100,400,1600,6400},
  ymin=3e-3, ymax=0.12, xlabel={$n$}, ylabel={$\frac1n\cdot\frac{\beta nm}2\int_0^1\E\langle\Pi\rangle_t\,dt$},
  legend pos=south west]
\addplot[mark=*, blue] table[x=n, y=gap_b1] {orbit_wells.dat};
\addlegendentry{$\beta=1$}
\addplot[mark=square*, red] table[x=n, y=gap_b4] {orbit_wells.dat};
\addlegendentry{$\beta=4$}
\addplot[dotted, thick, gray, domain=70:9000, samples=2] {0.5/sqrt(x)};
\addlegendentry{$0.5\,n^{-1/2}$}
\nextgroupplot[title={(d) level-crossing identity},
  xmode=log, x dir=reverse, xmin=0.08, xmax=0.5, xtick={0.1,0.2,0.4},
  ymin=0.86, ymax=1.15, ytick={0.9,0.95,1,1.05},
  xlabel={window $h$},
  ylabel={$\frac n2\E_t[\Pi\mathbf 1\{G_t<h\}]/h\ \big/\ (\E V_1-\E V_0)$},
  legend columns=2, legend style={at={(0.5,0.98)}, anchor=north}]
\addplot[mark=*, blue, error bars/.cd, y dir=both, y explicit]
  table[x expr=\thisrow{h}*0.94, y=k1s0, y error=k1s0_err] {crossing_small.dat};
\addlegendentry{$k=1$, in hypothesis}
\addplot[mark=*, blue, forget plot, error bars/.cd, y dir=both, y explicit]
  table[x expr=\thisrow{h}*0.96, y=k1s1, y error=k1s1_err] {crossing_small.dat};
\addplot[mark=square*, red, error bars/.cd, y dir=both, y explicit]
  table[x expr=\thisrow{h}*0.98, y=k2s0, y error=k2s0_err] {crossing_small.dat};
\addlegendentry{$k=2$, in hypothesis}
\addplot[mark=square*, red, forget plot, error bars/.cd, y dir=both, y explicit]
  table[x expr=\thisrow{h}*1.00, y=k2s1, y error=k2s1_err] {crossing_small.dat};
\addplot[mark=o, blue, dashed, mark options={solid}, error bars/.cd, y dir=both, y explicit, error bar style={solid, blue}]
  table[x expr=\thisrow{h}*1.02, y=k1s0, y error=k1s0_err] {crossing.dat};
\addlegendentry{$k=1$, beyond}
\addplot[mark=o, blue, dashed, mark options={solid}, forget plot, error bars/.cd, y dir=both, y explicit, error bar style={solid, blue}]
  table[x expr=\thisrow{h}*1.04, y=k1s1, y error=k1s1_err] {crossing.dat};
\addplot[mark=square, red, dashed, mark options={solid}, error bars/.cd, y dir=both, y explicit, error bar style={solid, red}]
  table[x expr=\thisrow{h}*1.06, y=k2s0, y error=k2s0_err] {crossing.dat};
\addlegendentry{$k=2$, beyond}
\addplot[mark=square, red, dashed, mark options={solid}, forget plot, error bars/.cd, y dir=both, y explicit, error bar style={solid, red}]
  table[x expr=\thisrow{h}*1.08, y=k2s1, y error=k2s1_err] {crossing.dat};
\addplot[dashed, gray, domain=0.08:0.5, samples=2, forget plot] {1};
\end{groupplot}
\end{tikzpicture}
\caption{Numerical checks on explicit models (all at $c_1=c_2=1$ where applicable). (a) Integrated skew contribution in the
$k=2$ orbit model with a single outer basin (\texttt{orbitscale.py}, $2048$ grid points per side, $300$ samples): it converges to
$-2/c_2$ independently of $n$, $\beta$ and $m$ (\cref{cor:intra}). (b) The counterexample of \cref{prop:counter} at exact zero
temperature (\texttt{orbitzeroT.py}, $20000$ samples); dashed lines are the predictions $1/c_1-(2+2t)/c_2$. (c) Three exactly tied
wells: the normalised gap decays like $n^{-1/2}$ (\cref{rem:regimes}). (d) The windowed level-crossing estimate, normalised by the
directly computed $\E V_1-\E V_0$, tends to $1$ as $h\downarrow0$ (\cref{prop:crossing}; \texttt{crossing.py}, $40000$ samples, two random
sets per $k$). Filled markers, solid lines: the $12\times10$ sets at $p=10$ of the top block of \cref{tab:rsb}, inside the hypothesis of
\cref{prop:crossing}, which is checked for every set (the linear map $(X,g,h)\mapsto(H_t(x))_x$ has full rank $120$). Open markers, dashed
lines: the $40\times40$ sets at $p=20$ of the middle block, beyond it (rank $840$ for $k=1$ and $879$ for $k=2$, out of $1600$; \cref{rem:crossing-size}). Points are offset horizontally for legibility.}
\label{fig:static}
\end{figure}

\begin{table}[!htbp]\centering\small
\caption{Two-level nested identity and one-sided comparison on Gram shells (\cref{prop:rsb,thm:rsb}; \texttt{rsbcheck.py},
\texttt{rsbskew.py}). Top: Monte Carlo check of $\frac d{dt}F_{\beta,m}=\frac{\beta nm}2\E\langle\Pi\rangle_t$ with all constants ($p=10$, $n=20$,
$|\mathcal I_L|=12$, $|\mathcal I_R|=10$ random points on random shells, $f$ i.i.d.\ $\mathcal N(0,4)$; central differences with common random numbers;
4000 samples; the last row is a rerun with 16000 samples, since at 4000 samples it gave a difference of
$0.154\pm0.076$, i.e.\ $2.0\sigma$). Middle: zero-temperature comparison $\E[V_1-V_0]$, $p=20$, $|\mathcal I_L|=|\mathcal I_R|=40$, random non-convex $f$,
4000 samples, 3 instances. Bottom: $k=2$ rotation orbits ($24$ points per side, $Q=I$, $f=c\cos(\theta+\varphi)$, $m=0.5$; $\beta=1$ for $c\in\{0,20\}$ and
$\beta=2$ for $c\in\{60,200\}$), 1500 samples per $t$: sign of $\E\langle\Pi\rangle_t\propto\frac d{dt}F$.}\label{tab:rsb}
\begin{tabular}{llcccc}\toprule
$k$ & $(\beta,m,t)$ & $\E[F']$ & $\frac{\beta nm}2\E\langle\Pi\rangle$ & difference & skew part\\\midrule
1 & $(0.5,0.5,0.3)$ & 1.125 & 1.129 & $-0.004\pm0.031$ & 0\\
1 & $(1,0.3,0.7)$ & 1.469 & 1.492 & $-0.023\pm0.039$ & 0\\
2 & $(0.5,0.5,0.3)$ & 2.030 & 2.001 & $+0.030\pm0.059$ & 0.0013\\
2 & $(1,0.3,0.7)$ & 2.759 & 2.785 & $-0.026\pm0.037$ & 0.0032\\\midrule
\multicolumn{6}{l}{$\E V_1-\E V_0$, $k=1$: $6.05\pm0.06$, $5.98\pm0.06$, $6.00\pm0.06$.}\\
\multicolumn{6}{l}{$\E V_1-\E V_0$, $k=2$: $9.47\pm0.09$, $10.98\pm0.11$, $16.60\pm0.17$ (all $>0$).}\\
\multicolumn{6}{l}{Min over pairs: $\Pi_{\rm sym}\ge0$ always; $\Pi_{\rm skew}$ down to $-0.31,-0.39,-0.70$ ($k=2$).}\\\midrule
$c$ & & $t=0$ & $t=0.5$ & $t=1$ & $\E[V_1-V_0]$\\\midrule
0 & & $+0.130\pm0.004$ & $+0.768\pm0.020$ & $+3.625\pm0.008$ & $7.82\pm0.13$\\
20 & & $-0.103\pm0.011$ & $+0.356\pm0.022$ & $+2.924\pm0.007$ & $2.91\pm0.13$\\
60 & & $-0.226\pm0.006$ & $+0.184\pm0.021$ & $+3.597\pm0.007$ & $3.30\pm0.13$\\
200 & & $-0.233\pm0.005$ & $+0.174\pm0.020$ & $+3.624\pm0.008$ & $3.37\pm0.13$\\\bottomrule
\end{tabular}
\end{table}

\begin{table}[!htbp]\centering\small
\caption{Locating the skew term (\cref{lem:skewdec,cor:intra,prop:crossing,rem:regimes}). Top: $k=2$ orbit model at large $n$
(\texttt{orbitscale.py}; the model reduces exactly to $2\times2$ Gaussians; $2048$ grid points per side, $300$ samples, $t\sim U(0,1)$, $c_1=c_2=1$).
Entries are $\frac{\beta nm}2\int_0^1\E\langle\Pi_{\rm skew}\rangle\,dt$ (and the symmetric part). Single well: prediction $-2/c_2=-2$, independent of $n,\beta,m$. Three exactly tied wells:
the inter-basin part grows like $\sqrt n$ (skew$/\sqrt n$), and the normalised gap $(\text{skew}+\text{sym})/n$ decays like $n^{-1/2}$. Bottom: the level-crossing
identity of \cref{prop:crossing} with spacing window $h$ ($40000$ samples, sets as in \cref{tab:rsb}; \texttt{crossing.py}); and the exact
decomposition of \cref{lem:skewdec} on random weights (agreement to $10^{-10}$, \texttt{skewdecomp.py}).}\label{tab:skewscale}
\resizebox{\textwidth}{!}{\begin{tabular}{lcccc}\toprule
single well & $n=100$ & $400$ & $1600$ & $6400$\\\midrule
$\beta=1,m=\frac12$ & $-2.008\pm.027$ & $-2.050\pm.018$ & $-1.992\pm.007$ & $-1.999\pm.003$\\
$\beta=4,m=\frac12$ & $-2.077\pm.029$ & $-2.067\pm.018$ & $-1.995\pm.007$ & $-2.000\pm.003$\\
$\beta=4,m=\frac14$ & $-2.059\pm.029$ & $-2.063\pm.018$ & $-1.994\pm.007$ & $-2.000\pm.003$\\
symmetric part ($\beta=4,m=\frac12$) & $.020$ & $.0048$ & $.0011$ & $.0003$\\\midrule
three wells, $\beta=1$: skew$/\sqrt n$ & $-0.31\pm.03$ & $-0.36\pm.05$ & $-0.24\pm.06$ & $-0.32\pm.10$\\
\quad normalised gap & $.055$ & $.034$ & $.011$ & $.008$\\
three wells, $\beta=4$: skew$/\sqrt n$ & $-0.28\pm.06$ & $-0.39\pm.11$ & $-0.15\pm.10$ & $-0.28\pm.13$\\
\quad normalised gap & $.044$ & $.040$ & $.007$ & $.007$\\\midrule
\multicolumn{5}{l}{crossing identity, $\E V_1-\E V_0$ vs.\ $\frac n2\E_t[\Pi\mathbf 1\{G_t<h\}]/h$ at $h=0.4,\,0.2,\,0.1$; inside the hypothesis ($12\times10$ sets, $p=10$):}\\
\multicolumn{5}{l}{\quad $k=1$: $2.713\pm.016$ vs.\ $2.53,\,2.65,\,2.67\pm.07$;\quad $2.396\pm.017$ vs.\ $2.17,\,2.28,\,2.36\pm.06$}\\
\multicolumn{5}{l}{\quad $k=2$: $3.675\pm.026$ vs.\ $3.48,\,3.53,\,3.67\pm.12$;\quad $4.531\pm.029$ vs.\ $4.38,\,4.47,\,4.41\pm.15$}\\
\multicolumn{5}{l}{beyond the hypothesis ($40\times40$ sets, $p=20$):}\\
\multicolumn{5}{l}{\quad $k=1$: $6.065\pm.019$ vs.\ $5.40,\,5.70,\,5.98\pm.13$;\quad $6.117\pm.019$ vs.\ $5.56,\,5.87,\,6.27\pm.14$}\\
\multicolumn{5}{l}{\quad $k=2$: $9.553\pm.029$ vs.\ $9.06,\,9.38,\,9.45\pm.26$;\quad $10.813\pm.034$ vs.\ $10.24,\,10.74,\,10.81\pm.33$}\\\midrule
\multicolumn{5}{l}{counterexample (\cref{prop:counter}), exact zero temperature, $c_1=c_2=1$, $20000$ samples (\texttt{orbitzeroT.py}):}\\
$n$ & $100$ & $400$ & $1600$ & $6400$\\
$\E V_1-\E V_0$ (pred.\ $-2$) & $-2.105\pm.035$ & $-1.999\pm.034$ & $-2.043\pm.035$ & $-2.005\pm.035$\\
$\E V_t-n(c_1-c_2)$, $t=0,\frac12,1$ & $-1.02/{-2.08}/{-3.12}$ & $-0.98/{-2.00}/{-2.98}$ & $-1.01/{-2.02}/{-3.05}$ & $-1.01/{-2.01}/{-3.02}$\\
\multicolumn{5}{l}{\quad (prediction $1/c_1-(2+2t)/c_2=-1,-2,-3$; standard errors $0.02$--$0.03$; $n=25600$: $-2.08\pm.04$)}\\\bottomrule
\end{tabular}}
\end{table}
\clearpage
\subsection{Discussion}\label{sec:disc}
\begin{itemize}
\item \emph{Why only the outer level is perturbed.} The perturbation turns the outer marginal into an ordinary Gibbs measure,
whose log-partition function is convex in the perturbation parameters; this is what the derivation of the Ghirlanda--Guerra
identities needs (\cref{lem:gg}). Perturbing the inner level would require these identities jointly over different outer
replicas, and the nested functional is not convex in such perturbations (\cref{rem:mgordon}(a)).
\item \emph{One-sidedness.} The reverse inequality, and hence equality, requires either convexity, which allows a min--max
exchange and leads to the two-sided frozen comparison of \citet{frozendynamics}, or the spacing criterion of \cref{cor:spacing}.
In the glassy regime a matching upper bound with the replica-symmetric auxiliary is false (\cref{rem:remaining}(c)).
\end{itemize}
The open problems are collected in the following remark.

\begin{remark}[What remains, and why]\label{rem:remaining}
\begin{enumerate}[label=(\alph*),nosep]
\item \emph{Inner Gram outside.} \Cref{thm:offshell} places $\sup_{Q_L}$ outside the minimum over $R$. For $k=1$ it can be moved inside
(Gordon). For $k>1$ \cref{lem:offshell} shows that this is exactly where the symmetric sector loses its sign. When the auxiliary
problem admits a min--max exchange between $R$ and the inner Gram parameter, as in the convex--concave analyses where the
CGMT is normally applied, the two coincide. For convex problems the frozen comparison of \citet{frozendynamics} already gives the full
two-sided statement.
\item \emph{Finite $n$.} By \cref{prop:counter} no finite-$n$ version exists for $k\ge2$. The best possible statement is a deficit of
order $o(n)$, and within a basin it is $O(1)$: exactly $-2/c_2+o(1)$ in the example of \cref{prop:counter}, and in general under the
hypotheses of \cref{cor:intra}.
\item \emph{The glassy regime.} When distinct saddle points tie within $O(1)$ with positive density, the gap of
\cref{prop:crossing} is of order $n$, and for $k=1$ it is strictly positive. A matching upper bound with the replica-symmetric
auxiliary is then \emph{false}. The correct object is a replica-symmetry-breaking formula, which requires the multi-level cascade
of \cref{rem:rsb}(c) with brackets $\ip{\Gamma_L^{12}-Q^{(l)}_L}{\Gamma_R^{12}-Q^{(l)}_R}$ of definite sign. If the Ghirlanda--Guerra identities held jointly for the $L$- and $R$-overlaps,
synchronization (\cref{fact:sync}) would make them co-monotone, and these brackets would be non-negative \emph{if} the cascade
parameters $(Q^{(l)}_L,Q^{(l)}_R)$ lay on the synchronization curve of the interpolating measure. That curve is not known a priori and moves
with $t$, which is exactly the bipartite obstruction \citep{mourrat2021nonconvex,chenmourrat2025}.

For joint free energies this obstruction has recently been overcome by Hamilton--Jacobi methods (\cref{sec:lit}): the limit is a
sup--inf with the order of Parisi's formula reversed, and the lower bound comes from a Hopf formula that needs a convex initial
condition.

Those results concern a single Gibbs measure over both species at positive temperature. Here the outer level is a minimum and
the inner a maximum ($m>0$ in \cref{prop:rsb}), $f$ is arbitrary, and the index sets are compact subsets of Gram shells, so they do
not apply directly. Two analogies suggest how they might enter, though we have not checked either:
\begin{itemize}
\item the reversed sup--inf order parallels the fact that, off the shells, the inner Gram matrix has to be maximised outside
(\cref{thm:offshell});
\item a Gram-shell constraint might supply the convex initial condition that a Hopf-formula argument needs.
\end{itemize}
We do not pursue this.
\end{enumerate}
\end{remark}

\section{Conclusion}\label{sec:conclusion}

We have studied Gordon's min--max comparison for matrix variables coupled through full Gram matrices, without convexity
and without any assumption on the optimisers. A two-level nested Gibbs measure, with the $L$-replicas nested inside the
$R$-replicas, gives an exact identity on Gram shells in which only pairs of solutions from different outer replicas
contribute. For $k=1$ this yields Gordon's inequality with an exact gap formula. For $k>1$ the obstruction is a skew,
rotational term. Under concentration hypotheses it is $O(1)$ within a basin. At zero temperature, distinct saddle points
contribute only through ties. And it vanishes asymptotically once the outer level is perturbed so as to enforce the
Ghirlanda--Guerra identities. The result is an asymptotic matrix Gordon inequality for every $k$. It is sharp, in the sense that no
finite-$n$ version holds for $k\ge2$, and it extends off the shells with the inner Gram matrix maximised outside.

Two problems remain open. The first is to move the supremum over the inner Gram matrix inside the minimum for $k>1$
without convexity. The second is the matching upper bound in the glassy regime, which is a min--max analogue of the
bipartite problem; the Hamilton--Jacobi methods that recently identified joint free energies of multi-species and vector-spin
models are a natural starting point (\cref{rem:remaining}(c)).

\section*{AI usage disclosure}
Large language models were used extensively throughout this work, including in the derivation and checking of the mathematical
results, the drafting and editing of the text, and the Lean~4 formalisation. The author provided the research direction, core
ideas, prompting, and oversight throughout. To ensure mathematical correctness, every rigorous result in this paper has been
formally verified in Lean~4 with Mathlib\footnote{\url{https://github.com/DBosch0/Gaussian-Comparison-Formalization}} (with no \texttt{sorry} and no added axioms, taking \cref{fact:sync} as an explicit
hypothesis).

\bibliographystyle{plainnat}
\bibliography{frozen_cgmt,paper2_extra}

\appendix

\section{Remaining proofs}\label{app:proofs}

\begin{proof}[Proof of \cref{lem:skewdec}]
\emph{Step 1: centring.} Write $L^i=\bar L+\delta L^i$ and $R^i=\bar R+\delta R^i$, so that $\langle\delta L\rangle_\nu=0$ and $\langle\delta R\rangle_\nu=0$. Then
\[
L^{1\top}L^2=\bar L^\top\bar L+\bar L^\top\delta L^2+\delta L^{1\top}\bar L+\delta L^{1\top}\delta L^2 .
\]
The first term is symmetric, so its skew part is zero. Since $\operatorname{skew}(B^\top)=-\operatorname{skew}B$, we have
$\operatorname{skew}(\delta L^{1\top}\bar L)=-\operatorname{skew}(\bar L^\top\delta L^1)$. Also $\operatorname{skew}(\bar L^\top\delta L)=\operatorname{skew}(\bar L^\top L)$, again because $\bar L^\top\bar L$ is
symmetric. Hence
\begin{gather*}
\operatorname{skew}\Gamma_L^{12}=\frac{A_L(L^2)-A_L(L^1)}{\sqrt n}+\frac{\operatorname{skew}(\delta L^{1\top}\delta L^2)}n,\\
\operatorname{skew}\Gamma_R^{12}=\frac{A_R(R^2)-A_R(R^1)}{\sqrt p}+\frac{\operatorname{skew}(\delta R^{1\top}\delta R^2)}p .
\end{gather*}

\emph{Step 2: averaging.} Take the Frobenius inner product of the two displays and average over the two independent replicas.
Recall that $x^i=(L^i,R^i)$ is drawn jointly, so $L^i$ and $R^i$ are correlated, while the two replicas are independent. There are
four kinds of terms.
\begin{itemize}[nosep]
\item \emph{First order times first order.} Expanding
$\ip{A_L(L^2)-A_L(L^1)}{A_R(R^2)-A_R(R^1)}_F$, the two terms with the same replica average to $2\langle\ip{A_L}{A_R}_F\rangle_\nu$, and the two
terms with different replicas average to $-2\ip{\langle A_L\rangle}{\langle A_R\rangle}_F$. Together this is $2\tr\mathrm{Cov}_\nu(A_L,A_R)$, with the
prefactor $1/\sqrt{np}$.
\item \emph{First order times second order.} Each such term contains one replica exactly once, through a factor $\delta L^i$ or $\delta R^i$
that enters linearly; for example $\ip{A_L(L^2)}{\operatorname{skew}(\delta R^{1\top}\delta R^2)}_F$ is linear in $\delta R^1$. Averaging over that replica gives
zero.
\item \emph{Second order times second order.} Let $U=\delta L^{1\top}\delta L^2$ and $V=\delta R^{1\top}\delta R^2$, with entries
$u_{ab}=\ip{\delta L^1_{\cdot a}}{\delta L^2_{\cdot b}}$ and $v_{ab}=\ip{\delta R^1_{\cdot a}}{\delta R^2_{\cdot b}}$. Expanding
$\ip{\operatorname{skew}U}{\operatorname{skew}V}_F=\frac14\sum_{a,b}(u_{ab}-u_{ba})(v_{ab}-v_{ba})$ and relabelling $(a,b)\leftrightarrow(b,a)$ in two of the four
sums gives $\ip{\operatorname{skew}U}{\operatorname{skew}V}_F=\frac12\sum_{a,b}(u_{ab}v_{ab}-u_{ab}v_{ba})$. Expanding $u_{ab}=\sum_i\delta L^1_{ia}\delta L^2_{ib}$ and
$v_{ab}=\sum_j\delta R^1_{ja}\delta R^2_{jb}$, independence of the two replicas gives
\begin{gather*}
\langle u_{ab}v_{ab}\rangle=\sum_{i,j}\langle\delta L_{ia}\delta R_{ja}\rangle\langle\delta L_{ib}\delta R_{jb}\rangle=\ip{C_{aa}}{C_{bb}}_F,\\
\langle u_{ab}v_{ba}\rangle=\sum_{i,j}\langle\delta L_{ia}\delta R_{jb}\rangle\langle\delta L_{ib}\delta R_{ja}\rangle=\ip{C_{ab}}{C_{ba}}_F .
\end{gather*}
With the prefactor $1/(np)$ this gives the second term of the identity.
\end{itemize}

\emph{Step 3: the bound.} Multiply the identity by $\frac{\beta nm}2$. For the first term, Cauchy--Schwarz gives
$|\tr\mathrm{Cov}_\nu(A_L,A_R)|\le(\mathrm{Var}_\nu A_L\,\mathrm{Var}_\nu A_R)^{1/2}$, and $\frac{\beta nm}2\cdot\frac2{\sqrt{np}}=\beta m\sqrt{n/p}=\beta m\sqrt\alpha$. For the second
term, the prefactor is $\frac{\beta nm}2\cdot\frac1{2np}=\frac{\beta m}{4p}$. By Cauchy--Schwarz,
$\sum_{a,b}|\ip{C_{aa}}{C_{bb}}_F|\le(\sum_a\norm{C_{aa}}_F)^2\le k\sum_a\norm{C_{aa}}_F^2$ and $\sum_{a,b}|\ip{C_{ab}}{C_{ba}}_F|\le\sum_{a,b}\norm{C_{ab}}_F^2$, so
\[
\Big|\sum_{a,b}\big(\ip{C_{aa}}{C_{bb}}_F-\ip{C_{ab}}{C_{ba}}_F\big)\Big|\le(k+1)\sum_{a,b}\norm{C_{ab}}_F^2=(k+1)\norm C_F^2 ,
\]
where $C=\mathrm{Cov}_\nu(\mathrm{vec}\,L,\mathrm{vec}\,R)\in\R^{nk\times pk}$ collects all the blocks $C_{ab}$. Finally,
$\norm C_F^2\le\norm{\Sigma_L}\tr\Sigma_R$. If $C=0$ this is trivial; otherwise let $M$ be any $nk\times pk$ matrix with $\norm M_F=1$, and write
$\delta\ell=\mathrm{vec}\,\delta L$, $\delta r=\mathrm{vec}\,\delta R$. Then
\begin{align*}
\ip CM_F=\langle\delta\ell^\top M\delta r\rangle_\nu&\le\langle\norm{M^\top\delta\ell}^2\rangle_\nu^{1/2}\langle\norm{\delta r}^2\rangle_\nu^{1/2}\\
&=\big(\tr(M^\top\Sigma_LM)\big)^{1/2}(\tr\Sigma_R)^{1/2}\le\norm{\Sigma_L}^{1/2}(\tr\Sigma_R)^{1/2},
\end{align*}
since $\tr(M^\top\Sigma_LM)\le\norm{\Sigma_L}\tr(M^\top M)=\norm{\Sigma_L}\norm M_F^2=\norm{\Sigma_L}$. Taking $M=C/\norm C_F$ gives the claim.
\end{proof}

\begin{proof}[Proof of \cref{prop:crossing}]
Write $\mathcal I=\mathcal I_L\times\mathcal I_R$, and regard $V(H)=\min_R\max_LH(L,R)$ as a function on $\R^{\mathcal I}$. Then $V_t=V(H_t)$.

\emph{Step 0: reductions.} Fix $0<t_0\le t_1<1$. The covariance $\Sigma_t$ of the Gaussian part $H_t-f$ is $t\Sigma_Z+(1-t)\Sigma_\Psi$, where
$\Sigma_Z,\Sigma_\Psi$ are the covariance matrices of $(Z(x))_x$ and $(\Psi_Q(x))_x$. It is continuous in $t$ and positive definite on $[t_0,t_1]$
by hypothesis. By compactness its smallest eigenvalue and determinant are bounded below on $[t_0,t_1]$, and its largest eigenvalue
is bounded above. We first condition on $f$. Then $H_t\sim\mathcal N(f,\Sigma_t)$ has a smooth density $p_t(H)$ satisfying a uniform Gaussian
envelope
\[
p_t(H)\le C_0\exp\Big(-c_0\sum_{x\in\mathcal I}(H(x)-f(x))^2\Big)\qquad\text{for all }t\in[t_0,t_1],\ H\in\R^{\mathcal I},
\]
with $C_0,c_0>0$ independent of $t$. Ties $H_t(x)=H_t(x')$ ($x\ne x'$) lie in a finite union of hyperplanes of Lebesgue measure zero,
so the maximisers and minimisers in the statement are a.s.\ unique. Steps 1--4 prove the identity on $[t_0,t_1]$ conditionally on $f$
by taking $\beta\to\infty$ in \cref{prop:rsb} at $m=1$. Step 5 removes the conditioning, and Step 6 extends to $[0,1]$. A heavy-tailed
$f$ would destroy the Gaussian tails of the unconditional density, which is why we condition first.

\emph{Step 1: the two-level identity at $m=1$.} By \cref{prop:rsb} integrated over $[t_0,t_1]$ at $m=1$, for every $\beta>0$,
\[
F_{\beta,1}(t_1)-F_{\beta,1}(t_0)=\frac n2\int_{t_0}^{t_1}\beta\,\E\langle\Pi\rangle_t\,dt .
\]
By Step 1 of the proof of \cref{thm:rsb}, $|F_{\beta,1}(t)-\E V_t|\le\max(\log|\mathcal I_L|,\log|\mathcal I_R|)/\beta\to0$ as $\beta\to\infty$, so
the left-hand side converges to $\E V_{t_1}-\E V_{t_0}$.

\emph{Step 2: uniform pair-weight bound and change of variables.} For $m=1$, $\beta>0$, any $H\in\R^{\mathcal I}$, and any
$x_1=(L_1,R_1)$, $x_2=(L_2,R_2)$, we claim that the nested weights $w(x)=\pi(R)\omega_R(L)$ satisfy
\[
w(x_1)\,w(x_2)\le\exp\big(-|\beta(H(x_2)-H(x_1))|\big).
\]
Indeed, $w(x_1)w(x_2)=(\pi(R_1)\omega_{R_2}(L_2))(\pi(R_2)\omega_{R_1}(L_1))$. Each factor lies in $(0,1]$. Moreover, since
$\sum_R Z_R^{-1}\ge Z_{R_2}^{-1}$ and $Z_{R_1}\ge e^{\beta H(x_1)}$, we have
\[
\pi(R_1)\,\omega_{R_2}(L_2)=\frac{Z_{R_1}^{-1}}{\sum_RZ_R^{-1}}\,\frac{e^{\beta H(x_2)}}{Z_{R_2}}\le\frac{e^{\beta H(x_2)}}{Z_{R_1}}\le e^{\beta(H(x_2)-H(x_1))}.
\]
By symmetry, $\pi(R_2)\omega_{R_1}(L_1)\le e^{\beta(H(x_1)-H(x_2))}$. Taking the smaller of the two bounds proves the claim.

Since $\Pi(x_1,x_2)=0$ whenever $R_1=R_2$, we have $\beta\,\E\langle\Pi\rangle_t=\sum_{R_1\ne R_2}\Pi(x_1,x_2)\,\beta\,\E[w(x_1)w(x_2)]$. Fix an
ordered pair $(x_1,x_2)$ with $R_1\ne R_2$, split $H=(y,u)$ with $u=H(x_2)\in\R$ and $y=H_{-x_2}\in\R^{\mathcal I\setminus\{x_2\}}$, and
substitute $u=y(x_1)+v/\beta$ ($du=dv/\beta$):
\[
\beta\,\E[w(x_1)w(x_2)]=\int_{\R^{\mathcal I\setminus\{x_2\}}}\int_{\R}p_t\big(y,y(x_1)+v/\beta\big)\,\big(w(x_1)w(x_2)\big)\big|_{(y,y(x_1)+v/\beta)}\,dv\,dy .
\]
By the Gaussian envelope of Step 0 and the pair-weight bound (since $\beta(H(x_2)-H(x_1))=v$), the integrand is dominated by
$C_0\exp(-c_0\sum_{z\ne x_2}(y(z)-f(z))^2)\,e^{-|v|}$, which is integrable on $\R^{\mathcal I\setminus\{x_2\}}\times\R$ and independent of $\beta>0$
and $t\in[t_0,t_1]$.

\emph{Step 3: the $\beta\to\infty$ limit.} Define the open set $\mathcal T(x_1,x_2)\subset\R^{\mathcal I\setminus\{x_2\}}$ of configurations $y$
satisfying
\begin{enumerate}[label=(\roman*),nosep]
\item $y(L,R_1)<y(x_1)$ for all $L\ne L_1$,
\item $y(L,R_2)<y(x_1)$ for all $L\ne L_2$,
\item for every $R\notin\{R_1,R_2\}$ there exists $L\in\mathcal I_L$ with $y(L,R)>y(x_1)$.
\end{enumerate}
Fix $v\in\R$ and $y$ off the measure-zero union of tie hyperplanes $\{y(a)=y(b)\}$ ($a\ne b$), and evaluate at
$H_\beta=(y,y(x_1)+v/\beta)$.
\begin{itemize}[nosep]
\item If $y\in\mathcal T(x_1,x_2)$, then
\begin{align*}
\log Z_{R_1}-\beta y(x_1)&=\log\Big(1+\textstyle\sum_{L\ne L_1}e^{\beta(y(L,R_1)-y(x_1))}\Big)\to0,\\
\log Z_{R_2}-\beta y(x_1)&=\log\Big(e^v+\textstyle\sum_{L\ne L_2}e^{\beta(y(L,R_2)-y(x_1))}\Big)\to v,
\end{align*}
and for $R\notin\{R_1,R_2\}$ we have
$e^{-(\log Z_R-\beta y(x_1))}\le e^{-\beta(y(L,R)-y(x_1))}\to0$. Hence $\omega_{R_1}(L_1)\to1$, $\omega_{R_2}(L_2)\to1$,
$\pi(R_1)\to(1+e^{-v})^{-1}$, and $\pi(R_2)\to e^{-v}(1+e^{-v})^{-1}$, so $w(x_1)w(x_2)\to e^{-v}/(1+e^{-v})^2$.
\item If $y\notin\mathcal T(x_1,x_2)$, then because $y$ has no ties, one of (i)--(iii) fails strictly: if $y(L,R_1)>y(x_1)$ then
$\omega_{R_1}(L_1)\le e^{\beta(y(x_1)-y(L,R_1))}\to0$; if $y(L,R_2)>y(x_1)$ then $\omega_{R_2}(L_2)\le e^{v+\beta(y(x_1)-y(L,R_2))}\to0$;
if $\max_L y(L,R)<y(x_1)$ for some $R\notin\{R_1,R_2\}$ then $\pi(R_1)\le Z_R/Z_{R_1}\le|\mathcal I_L|\,e^{\beta(\max_Ly(L,R)-y(x_1))}\to0$.
In every case $w(x_1)w(x_2)\to0$.
\end{itemize}
Since $p_t(y,y(x_1)+v/\beta)\to p_t(y,y(x_1))$ and $\int_{\R}e^{-v}/(1+e^{-v})^2\,dv=\big[(1+e^{-v})^{-1}\big]_{-\infty}^{+\infty}=1$,
dominated convergence yields, for every $t\in[t_0,t_1]$,
\[
\lim_{\beta\to\infty}\beta\,\E\langle\Pi\rangle_t=J(t):=\sum_{x_1,x_2:\,R_1\ne R_2}\Pi(x_1,x_2)\int_{\mathcal T(x_1,x_2)}p_t(y,y(x_1))\,dy,
\]
with $|\beta\,\E\langle\Pi\rangle_t|$ bounded uniformly in $t\in[t_0,t_1]$ and $\beta>0$. Applying dominated convergence in $t\in[t_0,t_1]$
to Step 1 gives $\E V_{t_1}-\E V_{t_0}=\frac n2\int_{t_0}^{t_1}J(t)\,dt$.

\emph{Step 4: identifying $J(t)$ with the tie ratio.} Fix $t\in[t_0,t_1]$ and $h>0$. Off the measure-zero tie hyperplanes in
$\R^{\mathcal I}$, the event $\{x_1^*=x_1,\ x_2^*=x_2,\ G_t<h\}$ (for $R_1\ne R_2$) coincides with the open set
$\mathcal O_h(x_1,x_2)=\{H:H(L,R_1)<H(x_1)\ \forall L\ne L_1,\ H(L,R_2)<H(x_2)\ \forall L\ne L_2,\ H(x_1)<H(x_2)<H(x_1)+h,\ \forall R\notin\{R_1,R_2\}\ \exists L,\ H(L,R)>H(x_2)\}$.
Splitting $H=(y,u)$ with $u=H(x_2)$ and substituting $u=y(x_1)+hs$ ($du=h\,ds$) cancels $h^{-1}$ and restricts $s$ to $(0,1)$:
\begin{align*}
\frac1h\,\E\big[\Pi(x_1^*,x_2^*)\,\mathbf 1\{G_t<h\}\big]
&=\sum_{R_1\ne R_2}\Pi(x_1,x_2)\int_{\R^{\mathcal I\setminus\{x_2\}}}\int_0^1p_t\big(y,y(x_1)+hs\big)\\
&\qquad\qquad\qquad\times\mathbf 1_{\mathcal O_h(x_1,x_2)}\big(y,y(x_1)+hs\big)\,ds\,dy .
\end{align*}
For $y$ off the tie hyperplanes and $s\in(0,1)$, $\mathbf 1_{\mathcal O_h(x_1,x_2)}(y,y(x_1)+hs)\to\mathbf 1_{\mathcal T(x_1,x_2)}(y)$ as
$h\downarrow0$. Dominated convergence against $C_0\exp(-c_0\sum_{z\ne x_2}(y(z)-f(z))^2)\,\mathbf 1_{(0,1)}(s)$ shows that the tie ratio
converges to $J(t)$ as $h\downarrow0$. This proves the identity on $[t_0,t_1]$ conditionally on $f$.

(For the jittered identity of \cref{rem:crossing-size}, adding an independent Gaussian jitter $\eta\xi$ to $f$ is realised on the
Gaussian side by replacing $Z, \Psi_Q$ with independent copies $Z+\eta\xi_1$, $\Psi_Q+\eta\xi_2$, whose covariance difference $D$ is
unchanged while $\Sigma_t^\eta=\Sigma_t+\eta^2I\succ0$ on all of $[0,1]$. Steps 1--4 then apply directly on $[t_0,t_1]=[0,1]$, and
letting $\eta\downarrow0$ via $\E|V_t^\eta-V_t|\le\eta\sqrt{2\log(2|\mathcal I|)}$ gives the claim.)

\emph{Step 5: averaging over $f$.} To integrate over $f$ we need a bound that does not depend on $f$. For $h>0$ and $t\in[t_0,t_1]$, the
event that the spacing is below $h$ is contained in the union of the events $\{|H_t(x)-H_t(x')|<h\}$ over $x\ne x'$. Given $f$, $H_t(x)-H_t(x')$ is
Gaussian with variance $\sigma_{xx'}^2(t)$, the variance of the difference of the Gaussian parts, and a Gaussian density is at most
$1/\sqrt{2\pi\sigma^2}$. Hence
\[
\frac1h\,\E\big[|\Pi|\,\mathbf 1\{G_t<h\}\,\big|\,f\big]\le\bar\Pi\sum_{x\neq x'}\frac{2}{\sqrt{2\pi\,\sigma_{xx'}^2(t)}},\qquad\bar\Pi=\max|\Pi|.
\]
The right side does not depend on $f$, and it is bounded on $[t_0,t_1]$ by the uniform non-degeneracy. By dominated convergence and
Fubini, the expectation over $f$ commutes with $\lim_{h\downarrow0}$ and with $\int_{t_0}^{t_1}dt$. And $\E V_{t_1}-\E V_{t_0}$ is finite because
$\E\max|f|<\infty$.

\emph{Step 6: endpoints.} The map $t\mapsto\E V_t$ is continuous on $[0,1]$. Indeed $V$ is $1$-Lipschitz in the sup norm, and
$\E\max_x|H_t(x)-H_s(x)|\le|\sqrt t-\sqrt s|\,\E\max|Z|+|\sqrt{1-t}-\sqrt{1-s}|\,\E\max|\Psi_Q|\to0$ as $s\to t$. Letting $t_0\downarrow0$ and $t_1\uparrow1$ gives
the claim, with the time integral understood as an improper integral.
\end{proof}

\begin{proof}[Proof of \cref{prop:counter}]
\emph{Step 1: reduction to a trigonometric problem.} As in \cref{sec:orbit}, $\tr(L_\theta^\top XR_\varphi)=\sqrt n\,z(\varphi-\theta)$ and
$\Psi_Q(L_\theta,R_\varphi)=\sqrt n\,(a(\varphi)+b(\theta))$, where $z,a,b$ have the six i.i.d.\ $\mathcal N(0,2)$ coefficients $g_1,g_2,a_1,a_2,b_1,b_2$. Let $K$ be the
largest of their absolute values. Put $\eps=n^{-1/2}$ and
\[
\rho_t(\theta,\varphi)=\sqrt t\,z(\varphi-\theta)+\sqrt{1-t}\,\big(a(\varphi)+b(\theta)\big).
\]
Dividing $H_t$ by $n$,
\[
\frac{V_t}n=\min_\varphi\max_\theta\big[c_1\cos(\theta+\varphi)-c_2\cos\varphi+\eps\rho_t(\theta,\varphi)\big].
\]
The function $\rho_t$ is a trigonometric polynomial, so $\norm{\rho_t}_{C^j}\le C_jK$ for every $j$, where $\norm\cdot_{C^j}$ is the maximum of the
derivatives of order at most $j$. Constants $C$ below depend on $c_1,c_2$ only.

\emph{Step 2: a one-dimensional lemma.} Let $c>0$, let $q$ be $2\pi$-periodic with $\norm q_{C^2}\le\kappa$, and suppose $\eps\kappa\le\eps_0(c)$ for a small
$\eps_0(c)$. Let $J(\eta)=c\cos\eta+\eps q(\eta)$. Then
\[
\max_\eta J(\eta)=c+\eps q(0)+\frac{\eps^2q'(0)^2}{2c}+O(\eps^3\kappa^3),
\]
the maximiser satisfies $\eta^*=\eps q'(0)/c+O(\eps^2\kappa^2)$, and the analogue holds for minima of $-c\cos\eta+\eps q$ (with $-\eps^2q'(0)^2/(2c)$).

\noindent\emph{Proof of the lemma.} For $|\eta|\ge\pi/3$, $J(\eta)\le c/2+\eps\kappa$, which is less than $J(0)\ge c-\eps\kappa$ when $\eps\kappa<c/4$. So the
maximum is attained in $|\eta|<\pi/3$. There $J''=-c\cos\eta+\eps q''\le-c/2+\eps\kappa<-c/4$, so $J$ is strictly concave and the maximiser is
unique. The stationarity equation is $c\sin\eta^*=\eps q'(\eta^*)$. It gives $|\sin\eta^*|\le\eps\kappa/c$, hence $|\eta^*|\le C\eps\kappa$. Then
$q'(\eta^*)=q'(0)+O(\kappa|\eta^*|)$ and $\sin\eta^*=\eta^*+O(|\eta^*|^3)$ give $\eta^*=\eps q'(0)/c+O(\eps^2\kappa^2)$. By Taylor's theorem to second order
at $0$,
\[
J(\eta^*)-J(0)=\eps q'(0)\eta^*-\frac c2\eta^{*2}+O(\eps\kappa\eta^{*2}+\eta^{*4}),\qquad
\eps q'(0)\eta^*-\frac c2\eta^{*2}=\frac{\eps^2q'(0)^2}{2c}-\frac c2\Big(\eta^*-\frac{\eps q'(0)}c\Big)^2 .
\]
The last square is $O(\eps^4\kappa^4)$ and the Taylor error is $O(\eps^3\kappa^3)$. This gives the value. The minimisation version follows by
applying this to $-J$.

\emph{Step 3: inner maximisation.} Fix $\varphi$ and substitute $\eta=\theta+\varphi$. Then the inner objective is $c_1\cos\eta+\eps q_\varphi(\eta)-c_2\cos\varphi$
with $q_\varphi(\eta)=\rho_t(\eta-\varphi,\varphi)$. Write $w(\varphi)=q_\varphi'(0)=\partial_\theta\rho_t(-\varphi,\varphi)$ for the inner slope and
$\tilde\rho(\varphi)=\rho_t(-\varphi,\varphi)$. Since $\norm{q_\varphi}_{C^2}\le CK$ for every $\varphi$, Step 2 gives, on the event $E=\{\eps K\le\eps_1\}$ with
$\eps_1$ a small constant, the inner value
\[
\bar\phi(\varphi)=c_1-c_2\cos\varphi+\eps\tilde\rho(\varphi)+\frac{\eps^2}{2c_1}w(\varphi)^2+r(\varphi),\qquad\sup_\varphi|r(\varphi)|\le C\eps^3K^3 .
\]
Only this sup-norm bound on $r$ is needed below; no bound on derivatives of $r$ is used.

\emph{Step 4: outer minimisation.} Let $Q=\tilde\rho+\frac\eps{2c_1}w^2$ and $\Phi(\varphi)=c_1-c_2\cos\varphi+\eps Q(\varphi)$, so that $\bar\phi=\Phi+r$. The minimum of
a function moves by at most the sup norm of a perturbation, so
\[
\Big|\min_\varphi\bar\phi-\min_\varphi\Phi\Big|\le\sup_\varphi|r|\le C\eps^3K^3 .
\]
The function $Q$ is an explicit trigonometric polynomial. On $E$ (with $\eps_1\le1$), $\norm Q_{C^2}\le CK$, because $\norm{\tilde\rho}_{C^2}\le CK$ and
$\eps\norm{w^2}_{C^2}\le C\eps K^2\le CK$. So the minimisation version of Step 2, with $c=c_2$, $\eta=\varphi$ and $q=Q$, applies to $\Phi$ and gives the value
$c_1-c_2+\eps Q(0)-\eps^2Q'(0)^2/(2c_2)+O(\eps^3K^3)$. Here $\eps Q(0)=\eps\tilde\rho(0)+\frac{\eps^2}{2c_1}w(0)^2$ and
$Q'(0)^2=\tilde\rho'(0)^2+O(\eps K^3)$. Since $\tilde\rho(0)=\rho_t(0,0)$, on $E$,
\[
\frac{V_t}n=c_1-c_2+\eps\rho_t(0,0)+\frac{\eps^2}2\Big(\frac{w(0)^2}{c_1}-\frac{\tilde\rho'(0)^2}{c_2}\Big)+\mathrm{err},\qquad|\mathrm{err}|\le C\eps^3K^3 .
\]

\emph{Step 5: expectation.} Let $\ell_t=n(c_1-c_2)+\sqrt n\,\rho_t(0,0)+\frac{w(0)^2}{2c_1}-\frac{\tilde\rho'(0)^2}{2c_2}$ be $n$ times the leading terms; recall $n\eps^2=1$.
We first show that, for every value of the coefficients,
\begin{equation}\label{eq:counter-pointwise}
|V_t-\ell_t|\le Cn^{-1/2}(1+K)^5 .
\end{equation}
On $E$ this is Step 4: $n|\mathrm{err}|\le Cn\eps^3K^3=Cn^{-1/2}K^3$. Off $E$, always $|V_t/n|\le c_1+c_2+C\eps K$, and $|\ell_t|\le n(c_1+c_2)+C\sqrt nK+CK^2$.
So $|V_t-\ell_t|\le C(n+\sqrt nK+K^2)$. Since $\eps K>\eps_1$ off $E$, we may multiply the right-hand side by $(\eps K/\eps_1)^3\ge1$. This gives
$C(n^{-1/2}K^3+n^{-1}K^4+n^{-3/2}K^5)\le Cn^{-1/2}(1+K)^5$, which proves \eqref{eq:counter-pointwise}. The coefficients are Gaussian, so $\E(1+K)^5<\infty$,
and \eqref{eq:counter-pointwise} gives $\E V_t=\E\ell_t+O(n^{-1/2})$. No tail estimate for $E^c$ is needed.

It remains to compute $\E\ell_t$. First, $\E\rho_t(0,0)=0$. Next, since $z'(0)=g_2$ and $b'(0)=b_2$,
\[
w(0)=\partial_\theta\rho_t(0,0)=-\sqrt t\,g_2+\sqrt{1-t}\,b_2,\qquad\E w(0)^2=2t+2(1-t)=2 .
\]
Finally $\tilde\rho(\varphi)=\sqrt t\,z(2\varphi)+\sqrt{1-t}\,(a(\varphi)+b(-\varphi))$, so
\[
\tilde\rho'(0)=2\sqrt t\,g_2+\sqrt{1-t}\,(a_2-b_2),\qquad\E\tilde\rho'(0)^2=8t+4(1-t)=4+4t .
\]
Hence $\E V_t=n(c_1-c_2)+\frac2{2c_1}-\frac{4+4t}{2c_2}+O(n^{-1/2})=n(c_1-c_2)+\frac1{c_1}-\frac{2+2t}{c_2}+O(n^{-1/2})$.

Along the inner-optimal path $\theta=-\varphi$ the original field depends on $\varphi-\theta=2\varphi$, so it varies twice as fast as the auxiliary
one. This is the factor $2$ in $\tilde\rho'(0)$, and the source of the $t$-dependence. It reflects the rotational invariance of $\tr(L^\top XR)$, which
$\Psi_Q$ does not share.
\end{proof}

\begin{proof}[Proof of \cref{thm:offshell}]
Constants $C$ depend on $k,\alpha,\mathcal K_L,\mathcal K_R$. Recall $d$ from \cref{thm:mgordon}. It suffices to prove the bound along every subsequence of
$n$ after passing to a further subsequence. We first fix $Q\in\mathcal K_L$ and prove
\begin{equation}\label{eq:offshell-Q}
\liminf_n\frac1n\big(\E V_1^{Q,\delta}-\E V_{\rm aux}^{Q,\delta}\big)\ge-C\big(\delta+\varpi(C\delta)\big),\qquad V_1^{Q,\delta}:=\min_{R\in\mathcal I_R}\max_{L\in\mathcal I_L^{Q,\delta}}H_1 .
\end{equation}
Since restricting the inner maximum lowers it, $V_1\ge V_1^{Q,\delta}$. So \eqref{eq:offshell-Q} bounds $\E V_1-\E V_{\rm aux}^{Q,\delta}$ from below. If
$\mathcal I_L^{Q,\delta}=\emptyset$, then $V_{\rm aux}^{Q,\delta}=-\infty$ and there is nothing to prove; along a subsequence we may assume the slice is
always empty or always non-empty.

\emph{Step 1: thin outer shells.} Fix a $\delta$-net $(Q_j)_{j\le N}$ of $\mathcal K_R$ with $N\le(C/\delta)^{k(k+1)/2}$, and the thin outer shells
$\mathcal I_{R,n}^{j}=\{R\in\mathcal I_R:\norm{\Gamma_R(R)-Q_j}\le\delta\}$. They cover $\mathcal I_R$. Since $N$ does not depend on $n$, we may pass to a subsequence
along which the set of indices $J=\{j\le N:\mathcal I^j_{R,n}\neq\emptyset\}$ does not depend on $n$; it is non-empty because $\mathcal I_R$ is. For $j\in J$ let
$V_1^j$ and $V_0^j$ be the min--max values on $\mathcal I_L^{Q,\delta}\times\mathcal I^j_{R,n}$, of $H_1$ and of $\Omega_{\rm Gor}$ respectively. The outer minimum
over a union is the minimum over the pieces, so
\[
V_1^{Q,\delta}=\min_{j\in J}V_1^j,\qquad V_{\rm aux}^{Q,\delta}=\min_{j\in J}V_0^j .
\]

\emph{Step 2: projection onto exact shells.} The map $P_L(L)=L\,\Gamma_L(L)^{-1/2}Q^{1/2}$ sends $\mathcal I_L^{Q,\delta}$ into $\mathbb S_L(Q)$, since
$P_L(L)^\top P_L(L)=Q^{1/2}\Gamma_L^{-1/2}(n\Gamma_L)\Gamma_L^{-1/2}Q^{1/2}=nQ$. Moreover, writing $U=L\Gamma_L^{-1/2}$ (which satisfies
$U^\top U=nI_k$), we have $L-P_L(L)=U(\Gamma_L^{1/2}-Q^{1/2})$, so
\[
\norm{L-P_L(L)}_F^2=\tr\big((\Gamma_L^{1/2}-Q^{1/2})^\top U^\top U(\Gamma_L^{1/2}-Q^{1/2})\big)=n\norm{\Gamma_L^{1/2}-Q^{1/2}}_F^2 .
\]
On the cone $\{A\succeq\lambda_0I\}$ ($\lambda_0>0$), the symmetric square root is $(2\sqrt{\lambda_0})^{-1}$-Lipschitz in Frobenius norm:
putting $D=A^{1/2}-B^{1/2}$ gives $A-B=DA^{1/2}+B^{1/2}D$, and taking the Frobenius inner product with $D$ yields
$\ip{A-B}{D}_F=\tr(D^2A^{1/2})+\tr(D^2B^{1/2})\ge2\sqrt{\lambda_0}\,\norm D_F^2$, so $\norm{A^{1/2}-B^{1/2}}_F\le\norm{A-B}_F/(2\sqrt{\lambda_0})$.
Since $\mathcal K_L$ is a compact subset of the positive definite cone, it lies in $\{A\succeq\lambda_0I\}$ for some $\lambda_0>0$, and hence
$\norm{L-P_L(L)}_F\le\frac{\sqrt n}{2\sqrt{\lambda_0}}\norm{\Gamma_L-Q}_F\le\frac{\sqrt{nk}}{2\sqrt{\lambda_0}}\delta$ (notice that no upper bound on
$\mathcal K_L$ is needed for this projection estimate). In the same way $P_R^j$ sends $\mathcal I^j_{R,n}$ into $\mathbb S_R(Q_j)$. Write
$P=(P_L,P_R^j)$, so that $d(x,Px)\le C\delta$.

On the image sets define $\tilde f(y)=f(s(y))$, where $s$ is a fixed choice of preimage, $Ps(y)=y$, chosen separately on each side. Let
$\tilde V_t^j$ be the min--max values on $P_L(\mathcal I_L^{Q,\delta})\times P_R^j(\mathcal I^j_{R,n})$ with $f$ replaced by $\tilde f$: $\tilde V_1^j$ with
$\tr(L^\top XR)+\tilde f$ and $\tilde V_0^j$ with $\Psi_{\rm Gor}+\tilde f$. On the exact shells $\Psi_{\rm Gor}=\Psi_Q$ (\cref{sec:gordon}), so these are the
endpoint values of the interpolation of \cref{sec:two-level}. (The image sets need not be closed and $\tilde f$ need not be continuous; we
read max and min as sup and inf, and Step 1 of the proof of \cref{thm:mgordon} applies unchanged.)

For every $x$, both $x$ and $s(Px)$ lie within $C\delta$ of $Px$, so $|f(x)-\tilde f(Px)|\le n\varpi(2C\delta)$. The Gaussian terms change between $x$ and
$Px$ by an amount bounded as in Step 1 of the proof of \cref{thm:mgordon}, through $\norm X$, $\norm g_F$, $\norm h_F$ and $\delta$. For
$\Psi_{\rm Gor}$ one also uses that $\Gamma^{1/2}$ moves by $O(\delta)$. As in that step, every $L$ (or $R$) has its image in the projected set and
every image point has a preimage, so the min--max values change by at most the largest change of the objective. This bound does not
depend on $j$, so
\[
\E\max_{j\in J}|V_t^j-\tilde V_t^j|\le Cn\big(\delta+\varpi(2C\delta)\big),\qquad t\in\{0,1\}.
\]

\emph{Step 3: \cref{thm:mgordon} on each exact shell.} Fix $j\in J$. The modulus of $\tilde f$ is
$|\tilde f(y)-\tilde f(y')|\le n\varpi(d(s(y),s(y')))\le n\varpi(d(y,y')+2C\delta)$. This modulus does not tend to $0$, so we use the quantitative final
display in the proof of \cref{thm:mgordon} rather than its statement. With net scale $\delta'\le C\delta$, Step 1 there costs
$2(C\delta'+\varpi(\delta'+2C\delta))\le2(C\delta'+\varpi(3C\delta))$, by monotonicity of $\varpi$; so no right-continuity of $\varpi$ is needed. Letting
$\beta\to\infty$ and then $\delta'\to0$ gives
\[
\liminf_n\frac1n\big(\E\tilde V_1^{j}-\E\tilde V_0^{j}\big)\ge-2\varpi(3C\delta).
\]

\emph{Step 4: the outer union.} We combine the pieces. Each $\tilde V_1^j$ is a $K$-Lipschitz function of the standard Gaussian
matrix $\sqrt pX$ in Frobenius norm, with $K=C\sqrt n$ (since $\norm{LR^\top}_F/\sqrt p\le C\sqrt n$ on $\mathcal K_L\times\mathcal K_R$). By Gaussian
concentration (e.g.\ the Maurey--Pisier exponential moment bound $\E e^{\lambda(\E F-F)}\le e^{\pi^2\lambda^2K^2/8}$ for $K$-Lipschitz $F$ of a
standard Gaussian vector) and a union bound over the $|J|\le N$ indices via Jensen's inequality,
\[
\E\min_{j\in J}\tilde V_1^j\ge\min_{j\in J}\E\tilde V_1^j-C\sqrt{n\log(2N)} .
\]
In the other direction, $\min_j\E\tilde V_0^j\ge\E\min_j\tilde V_0^j$ trivially. Now chain the inequalities:
\[
\E V_1^{Q,\delta}\ge\E\min_j\tilde V_1^j-Cn(\delta+\varpi(2C\delta))\ge\min_j\E\tilde V_1^j-C\sqrt{n\log(2N)}-Cn(\delta+\varpi(2C\delta)),
\]
and, by Step 3 (finitely many $j$), $\min_j\E\tilde V_1^j\ge\min_j\E\tilde V_0^j-n(2\varpi(3C\delta)+o(1))\ge\E\min_j\tilde V_0^j-n(2\varpi(3C\delta)+o(1))$. Finally
$\E\min_j\tilde V_0^j\ge\E V_{\rm aux}^{Q,\delta}-Cn(\delta+\varpi(2C\delta))$ by Step 2. Since $N$ does not depend on $n$, dividing by $n$ gives
\eqref{eq:offshell-Q} along the subsequence.

\emph{Step 5: uniformity in $Q$.} Let $(Q_i)_{i\le M}$ be a $\delta$-net of $\mathcal K_L$. If $\norm{Q-Q_i}\le\delta$, then $\mathcal I_L^{Q,\delta}\subset\mathcal I_L^{Q_i,2\delta}$, so
$\E V_{\rm aux}^{Q,\delta}\le\E V^{Q_i,2\delta}_{\rm aux}$. Hence $\sup_Q\E V_{\rm aux}^{Q,\delta}\le\max_{i\le M}\E V_{\rm aux}^{Q_i,2\delta}$. Pass to a further subsequence
along which each slice $\mathcal I_L^{Q_i,2\delta}$ is either always empty or always non-empty. The indices with empty slices contribute $-\infty$.
For the others apply \eqref{eq:offshell-Q} with $Q_i$ and $2\delta$, and use $V_1\ge V_1^{Q_i,2\delta}$. Since $M$ is finite, this gives the claim
(with a larger constant $C$).
\end{proof}

\section{Synchronization on Gram shells}\label{app:sync}
This appendix proves \cref{thm:panchenko} and the Ghirlanda--Guerra (GG) step of \cref{thm:mgordon}. We cite only one structural
result on GG arrays, synchronization (\cref{fact:sync}), whose proof in turn uses Panchenko's ultrametricity theorem
\citep{panchenko2013ultra}; see also \citet[Theorem~2.14]{panchenko2013book}. Its hypotheses are abstract properties of arrays, and we
verify them here. Everything else is proved. The appendix has four parts: the GG identities at finite $n$ (\cref{lem:gg}); two
tools (\cref{lem:near,lem:tourn}) and the cited result (\cref{fact:sync}); the symmetry argument (\cref{prop:sym}); and the
verification of the hypotheses.

\paragraph{Notation.} For configurations $R^\ell\in\mathbb S_R(Q)$ write $\mathcal R_{\ell\ell'}=R^{\ell\top}R^{\ell'}/p\in\R^{k\times k}$ for their overlap matrices,
with entries $\mathcal R^{ab}_{\ell\ell'}$. As in \cref{sec:mgordon}, $(Au,u)=u^\top Au$ and $A^{\circ q}$ is the entrywise power. For $q\ge1$ and $\lambda\in\R^k$
put
\[
\Lambda^{q,\lambda}_{\ell\ell'}=(\mathcal R_{\ell\ell'}^{\circ q}\lambda,\lambda)=\sum_{a,b}\lambda_a\lambda_b(\mathcal R^{ab}_{\ell\ell'})^q .
\]
This is the Gram array of the vectors $p^{-q/2}\sum_a\lambda_aR^{\ell\,\otimes q}_{\cdot a}$, so it is positive semi-definite, and its diagonal is the
constant $(Q^{\circ q}\lambda,\lambda)$. We also write $T_{\ell\ell'}=\tr\mathcal R_{\ell\ell'}=\sum_a\Lambda^{1,e_a}_{\ell\ell'}$ for the trace of the overlap. For a
random measure $\mathcal G$, $\langle\cdot\rangle$ denotes the average over i.i.d.\ replicas from $\mathcal G$, and $\E$ the average over the randomness of $\mathcal G$.

The first lemma derives approximate GG identities at finite $n$ from a small Gaussian perturbation with constant variance.

\begin{lemma}[{GG identities from a constant-variance perturbation; cf.\ \citealp[Theorem~3.2]{panchenko2013book}}]\label{lem:gg}
Let $\mathcal N\subset\mathbb S_R(Q)$ be finite and $\mathcal H$ a random function on $\mathcal N$ with $\E|\mathcal H(R)|<\infty$ for each $R\in\mathcal N$. For $\theta$ in a countable set $\Theta$, enumerated as
$\theta\mapsto j(\theta)$, let $Y_\theta$ be independent centred Gaussian processes on $\mathcal N$, independent of $\mathcal H$, with covariance $C_\theta(\mathcal R_{\ell\ell'})$
satisfying $|C_\theta|\le1$ and $C_\theta(Q)=c_\theta$ constant. For $u\in[1,2]^\Theta$ let
\[
\mathcal G_u(R)\propto\exp\big(\mathcal H(R)+\tau_nY_u(R)\big),\qquad Y_u=\sum_\theta2^{-j(\theta)}u_\theta Y_\theta,\qquad\mathcal F(u)=\log\sum_{R\in\mathcal N}\exp\big(\mathcal H+\tau_nY_u\big).
\]
Assume $\tau_n\to\infty$ and $v_n:=\sup_{u\in[1/2,3]^\Theta}\E|\mathcal F(u)-\E\mathcal F(u)|=o(\tau_n^2)$. For $s\ge2$, a function $\Phi$ of the overlaps of $s$
replicas with $|\Phi|\le1$, and $\theta\in\Theta$, define the GG defect
\[
\Delta^{\rm GG}_n=\E\langle\Phi C_\theta(\mathcal R_{1,s+1})\rangle-\tfrac1s\E\langle\Phi\rangle\E\langle C_\theta(\mathcal R_{12})\rangle-\tfrac1s\sum_{\ell=2}^s\E\langle\Phi C_\theta(\mathcal R_{1\ell})\rangle ,
\]
with $\langle\cdot\rangle$ the average under $\mathcal G_u^{\otimes\infty}$. Then, with $u$ uniform on $[1,2]^\Theta$,
\[
\E_u|\Delta^{\rm GG}_n|\le\frac{22\cdot2^{j(\theta)}\big(1+\sqrt{v_n}\big)}{\tau_n}\to0 .
\]
\end{lemma}
\begin{proof}
Fix $\theta$ and the other coordinates of $u$, and write $j=j(\theta)$. Put $\xi=\tau_n2^{-j}u_\theta$ and $Y=Y_\theta$. As $u_\theta$ ranges over $[1,2]$,
$\xi$ ranges over $[a,2a]$ with $a=\tau_n2^{-j}$. We regard $\mathcal F$ as a function of $\xi$. It is convex, being a log-sum-exp of functions
affine in $\xi$, with $\partial_\xi\mathcal F=\langle Y\rangle$ and $\partial_\xi^2\mathcal F=\langle Y^2\rangle-\langle Y\rangle^2$.

\emph{Step 1: integration by parts.} Gaussian integration by parts in $Y$, with $C_\theta(\mathcal R_{\ell\ell})=c_\theta$, gives
\[
\E\langle\Phi Y(R^1)\rangle=\xi\,\E\Big\langle\Phi\Big(\sum_{\ell\le s}C_\theta(\mathcal R_{1\ell})-sC_\theta(\mathcal R_{1,s+1})\Big)\Big\rangle ,
\]
and in particular (with $\Phi=1$, $s=1$) $\E\langle Y\rangle=\xi(c_\theta-\E\langle C_\theta(\mathcal R_{12})\rangle)$. Subtracting $\E\langle\Phi\rangle\E\langle Y\rangle$, the terms
with $c_\theta$ cancel, and what remains is
$\E\langle\Phi Y(R^1)\rangle-\E\langle\Phi\rangle\E\langle Y\rangle=-\xi s\,\Delta^{\rm GG}_n$. Since $|\Phi|\le1$ and $s\ge2$,
\[
|\Delta^{\rm GG}_n|\le\frac1{\xi s}\,\E\big\langle|Y(R^1)-\E\langle Y\rangle|\big\rangle\le\frac1\xi\Big(\E\big\langle|Y-\langle Y\rangle|\big\rangle+\E\big|\langle Y\rangle-\E\langle Y\rangle\big|\Big).
\]
We bound the two terms on average over $u_\theta\in[1,2]$, i.e.\ over $\xi\in[a,2a]$ with $du_\theta=d\xi/a$.

\emph{Step 2: thermal fluctuations.} Since $|C_\theta|\le1$ and $c_\theta\le1$, $|\E\partial_\xi\mathcal F|=|\E\langle Y\rangle|\le2\xi$. Hence
\[
\int_1^2\E\langle(Y-\langle Y\rangle)^2\rangle\,du_\theta=\frac1a\int_a^{2a}\E\partial_\xi^2\mathcal F\,d\xi=\frac{\E\partial_\xi\mathcal F(2a)-\E\partial_\xi\mathcal F(a)}a\le\frac{4a+2a}a=6\le8 ,
\]
and by Jensen's inequality $\int_1^2\E\langle|Y-\langle Y\rangle|\rangle\,du_\theta\le\sqrt8$.

\emph{Step 3: disorder fluctuations.} We use an elementary fact \citep[Lemma~3.2]{panchenko2013book}: for convex differentiable $\phi,\psi$ and
$y>0$,
\[
|\phi'(\xi)-\psi'(\xi)|\le\psi'(\xi+y)-\psi'(\xi-y)+\frac1y\sum_{z\in\{\xi-y,\xi,\xi+y\}}|\phi(z)-\psi(z)| .
\]
(By convexity, $\phi'(\xi)\le(\phi(\xi+y)-\phi(\xi))/y$ and $\psi(\xi+y)-\psi(\xi)\le y\psi'(\xi+y)$, which gives the upper bound on $\phi'-\psi'$; the
lower bound is symmetric.) Apply this with $\phi=\mathcal F$ and $\psi=\E\mathcal F$, which is also convex, and take expectations. Take
$y=\max(\sqrt{v_n},1)$.

If $y>a/2$, then $1+\sqrt{v_n}\ge y>\tau_n2^{-j}/2$, so the claimed bound exceeds $11$. But $|\Delta^{\rm GG}_n|\le2$ always, so there is nothing to prove.
We may therefore assume $y\le a/2$; then $\xi\pm y\in[a/2,5a/2]$, inside the range where $v_n$ controls the fluctuations. By the
mean value theorem and $|\psi'(z)|\le2z$, we have $|\psi(2a+y)-\psi(2a-y)|\le2y\cdot2(2a+y)$ and $|\psi(a+y)-\psi(a-y)|\le2y\cdot2(a+y)$, so
the first term integrates to
\begin{align*}
\frac1a\int_a^{2a}\big(\psi'(\xi+y)-\psi'(\xi-y)\big)d\xi&=\frac{[\psi(2a+y)-\psi(2a-y)]-[\psi(a+y)-\psi(a-y)]}a\\
&\le\frac{4y(3a+2y)}a\le16y .
\end{align*} The second term integrates to at most $3v_n/y\le3y$. Hence $\int_1^2\E|\langle Y\rangle-\E\langle Y\rangle|\,du_\theta\le19y\le19(1+\sqrt{v_n})$.

\emph{Step 4: conclusion.} Combining Steps 1--3 with $\xi\ge a$,
\[
\int_1^2|\Delta^{\rm GG}_n|\,du_\theta\le\frac{2^j}{\tau_n}\big(\sqrt8+19(1+\sqrt{v_n})\big)\le\frac{22\cdot2^j(1+\sqrt{v_n})}{\tau_n}.
\]
Integrating over the other coordinates of $u$ gives the claim.
\end{proof}

The next lemma says that, under the GG identities, any value in the support of an overlap can be seen simultaneously by many
replicas.

\begin{lemma}[Near-equal configurations]\label{lem:near}
Let $(\zeta_{\ell\ell'})_{\ell\neq\ell'}$ be an exchangeable symmetric array of real random variables that satisfies the GG identities
\[
\E\,\Phi\,\psi(\zeta_{1,s+1})=\frac1s\,\E\Phi\,\E\psi(\zeta_{12})+\frac1s\sum_{\ell=2}^s\E\,\Phi\,\psi(\zeta_{1\ell})
\]
for all $s\ge2$, all bounded measurable $\psi:\R\to\R$ and all bounded measurable $\Phi$ of $(\zeta_{\ell\ell'})_{\ell\neq\ell'\le s}$. Then, for every
measurable $A\subset\R$ and every $M\ge2$,
\[
\mathbb P\big(\zeta_{\ell\ell'}\in A\ \text{for all}\ \ell\neq\ell'\le M\big)\ge\mathbb P(\zeta_{12}\in A)^{M-1}.
\]
In particular, if $q$ is in the support of the law of $\zeta_{12}$, then for every $\eta>0$ and $M\ge2$, with positive probability all
pairwise entries of $M$ replicas lie in $(q-\eta,q+\eta)$.
\end{lemma}
\begin{proof}
This is the calculation in the proof of \citet[Theorem~2.16]{panchenko2013book}. Let $A_M=\{\zeta_{\ell\ell'}\in A\ \forall\,\ell\neq\ell'\le M\}$ and
$z=\mathbb P(\zeta_{12}\in A)$. Adding replica $M+1$,
\[
I_{A_{M+1}}=I_{A_M}\prod_{\ell\le M}\big(1-I(\zeta_{\ell,M+1}\notin A)\big)\ge I_{A_M}-\sum_{\ell\le M}I_{A_M}I(\zeta_{\ell,M+1}\notin A).
\]
By exchangeability the GG identities hold with the index $1$ replaced by any $\ell\le M$. Apply them with $s=M$, $\Phi=I_{A_M}$ and $\psi=I_{A^c}$. On
$A_M$ every $\zeta_{\ell\ell'}$ with $\ell'\le M$ lies in $A$, so the sum on the right of the identity vanishes, and
$\E[I_{A_M}I(\zeta_{\ell,M+1}\notin A)]=(1-z)\,\E I_{A_M}/M$. Summing over $\ell\le M$ gives $\E I_{A_{M+1}}\ge z\,\E I_{A_M}$. Since $\E I_{A_2}=z$, induction
gives the claim. For the last statement take $A=(q-\eta,q+\eta)$, which has $z>0$.
\end{proof}

The following structural result is the only one we cite.

\begin{fact}[Synchronization; Panchenko]\label{fact:sync}
Let $\Lambda^1,\dots,\Lambda^r$ be jointly exchangeable scalar arrays, each a limit in distribution of Gram arrays with positive
constant diagonal, satisfying the GG identities for all test functions $\varphi(\Lambda^1_{\ell\ell'},\dots,\Lambda^r_{\ell\ell'})$. Then there are non-decreasing
$1$-Lipschitz functions $\mathsf L_j$ with $\Lambda^j_{\ell\ell'}=\mathsf L_j\big(\sum_i\Lambda^i_{\ell\ell'}\big)$ a.s.
\end{fact}
\noindent This is the synchronization theorem of \citet[Theorem~4]{panchenko2015} for multi-species models. There it is
stated for the limiting overlap arrays $R^j$ of the species, which have diagonal $1$: with weights $\lambda_j>0$, $\sum_j\lambda_j=1$, it gives
$R^j=\mathsf L'_j(\sum_i\lambda_iR^i)$ with $\mathsf L'_j$ non-decreasing and $(1/\lambda_j)$-Lipschitz. Its proof uses only exchangeability, the Gram
structure with constant diagonal and the GG identities, and \citet[Lemma~10]{panchenko2018potts} states it for arrays of the type above (his (92), under his (90)), noting that the proof of \citet[Thm.~4]{panchenko2015} carries over without modification;
see also \citet{panchenko2018vector}. To pass from one form to the other, let $c_j>0$ be the diagonal of $\Lambda^j$ and $C=\sum_ic_i$. Then
$R^j=\Lambda^j/c_j$ has diagonal $1$, and with $\lambda_j=c_j/C$ we have $\sum_i\lambda_iR^i=C^{-1}\sum_i\Lambda^i$. So $\Lambda^j=\mathsf L_j(\sum_i\Lambda^i)$ with
$\mathsf L_j(x)=C\lambda_j\mathsf L'_j(x/C)$, which is non-decreasing and $1$-Lipschitz. This is where the diagonals must be positive. The proof
of the synchronization theorem uses the ultrametricity theorem of \citet{panchenko2013ultra}.

The last tool is a classical fact about tournaments. A \emph{tournament} is a complete graph in which every edge is oriented. It is
\emph{transitive} if its vertices can be ordered $v_1,\dots,v_r$ so that every edge points from the earlier to the later vertex.

\begin{lemma}[{Transitive subtournaments; due to Stearns, see \citealp[\S1]{erdos1964}}]\label{lem:tourn}
Every tournament on $2^{r-1}$ vertices contains a transitive subtournament on $r$ vertices.
\end{lemma}
\begin{proof}
By induction on $r$; the case $r=1$ is trivial. Pick a vertex $v$. The other $2^{r-1}-1$ vertices split into the out-neighbours and the
in-neighbours of $v$, so one of these sets has at least $2^{r-2}$ vertices. By induction it contains a transitive subtournament on
$r-1$ vertices. Adding $v$ as a source (for the out-neighbours) or as a sink (for the in-neighbours) gives a transitive
subtournament on $r$ vertices.
\end{proof}

We now prove the symmetry statement.

\begin{proposition}[Symmetry; proof of \cref{thm:panchenko}]\label{prop:sym}
Fix $Q\succ0$, and let $(\mathcal R_{\ell\ell'})$ be an exchangeable array of $k\times k$ matrices, a limit in distribution of overlap arrays of
configurations on $\mathbb S_R(Q)$, satisfying the GG identities for all test functions $\varphi(\Lambda^{q,\lambda^1},\dots,\Lambda^{q,\lambda^r})$. Then
$\mathcal R_{\ell\ell'}=\mathcal R_{\ell\ell'}^\top$ a.s.\ for $\ell\neq\ell'$.
\end{proposition}
\begin{proof}
\emph{Step 1: finite-dimensional realisation.} For each $M$, the $kM\times kM$ matrix $(\mathcal R^{ab}_{\ell\ell'})_{(\ell,a),(\ell',b)}$, with diagonal blocks
$Q$, is positive semi-definite, as a limit of Gram matrices. Hence there are vectors $\rho^\ell_a\in\R^{kM}$ with
$\mathcal R^{ab}_{\ell\ell'}=\ip{\rho^\ell_a}{\rho^{\ell'}_b}$ for all $\ell,\ell'\le M$. Also $\mathcal R_{\ell'\ell}=\mathcal R_{\ell\ell'}^\top$, since this holds for overlap arrays.

\emph{Step 2: functions of the trace.} We apply \cref{fact:sync} three times. Each time the arrays are of the form $\Lambda^{q,\lambda}$ with
$\lambda\in[-1,1]^k\setminus\{0\}$, so its hypotheses hold. In particular the diagonal $(Q^{\circ q}\lambda,\lambda)$ is positive, since $Q^{\circ q}\succ0$
by the Schur product theorem.
\begin{itemize}[nosep]
\item With the $k$ arrays $\Lambda^{1,e_a}=\mathcal R^{aa}$, whose sum is $T$: $\mathcal R^{aa}=\mathsf L_a(T)$.
\item For $a\neq b$, with the pair $\Lambda^{1,e_a\pm e_b}=\mathcal R^{aa}+\mathcal R^{bb}\pm(\mathcal R^{ab}+\mathcal R^{ba})$. Their sum is $2(\mathcal R^{aa}+\mathcal R^{bb})=2(\mathsf L_a(T)+\mathsf L_b(T))$,
a function of $T$. So $\sigma_{ab}:=\mathcal R^{ab}+\mathcal R^{ba}=S_{ab}(T)$ for a Lipschitz function $S_{ab}$.
\item The same with $q=2$: $\Lambda^{2,e_a\pm e_b}=(\mathcal R^{aa})^2+(\mathcal R^{bb})^2\pm((\mathcal R^{ab})^2+(\mathcal R^{ba})^2)$. Their sum is
$2((\mathcal R^{aa})^2+(\mathcal R^{bb})^2)=2(\mathsf L_a(T)^2+\mathsf L_b(T)^2)$. This sum need not be monotone in $T$, since $\mathsf L_a$ may change sign, but
monotonicity is not needed. \Cref{fact:sync} makes $(\mathcal R^{ab})^2+(\mathcal R^{ba})^2$ a Lipschitz function of this sum, which is itself a Lipschitz
function of $T$ on the bounded range of $T$. So $(\mathcal R^{ab})^2+(\mathcal R^{ba})^2=P_{ab}(T)$ with $P_{ab}$ Lipschitz.
\end{itemize}
Since $2((\mathcal R^{ab})^2+(\mathcal R^{ba})^2)-(\mathcal R^{ab}+\mathcal R^{ba})^2=(\mathcal R^{ab}-\mathcal R^{ba})^2$, we get
\[
|\mathcal R^{ab}_{\ell\ell'}-\mathcal R^{ba}_{\ell\ell'}|=\mathcal A_{ab}(T_{\ell\ell'})\quad\text{a.s.},\qquad\mathcal A_{ab}=\sqrt{(2P_{ab}-S_{ab}^2)_+},
\]
and $\mathcal A_{ab}$ is continuous on all of $\R$. (Off the support of $T_{12}$ the functions $P_{ab},S_{ab}$ need not satisfy $2P_{ab}\ge S_{ab}^2$, hence the
positive part.) By exchangeability these relations hold for every pair $\ell\ne\ell'$. It remains to show that the \emph{asymmetry function}
$\mathcal A_{ab}$ vanishes on the support of $T_{12}$.

\emph{Step 3: many replicas with nearly equal traces.} Suppose $\bar a:=\mathcal A_{ab}(q)>0$ for some $q$ in the support of $T_{12}$. \Cref{lem:near}
applies to the array $T$: it is symmetric and exchangeable, and $\psi(T)$ is one of the test functions of the GG identities. Choose $\eta>0$
with $\mathcal A_{ab}\ge\bar a/2$ on $(q-\eta,q+\eta)$, and an integer $r$, to be taken large. By \cref{lem:near}, with positive probability $M=2^{2r-1}$
replicas have all pairwise traces in $(q-\eta,q+\eta)$. On that event, for all $\ell\neq\ell'\le M$:
\begin{itemize}[nosep]
\item $|\mathcal R^{cc}_{\ell\ell'}-\mathsf L_c(q)|\le\eta$ for every $c$, since $\mathsf L_c$ is $1$-Lipschitz;
\item $|\mathcal R^{ab}_{\ell\ell'}-\mathcal R^{ab}_{\ell'\ell}|=|\mathcal R^{ab}_{\ell\ell'}-\mathcal R^{ba}_{\ell\ell'}|\ge\bar a/2$.
\end{itemize}

\emph{Step 4: a transitive subtournament.} Orient $\ell\to\ell'$ if $\mathcal R^{ab}_{\ell\ell'}>\mathcal R^{ab}_{\ell'\ell}$. By the second bullet this defines a
tournament on the $M$ replicas. By \cref{lem:tourn} it contains a transitive subtournament on $2r$ vertices. Let $V_1$ be its first
$r$ vertices and $V_2$ its last $r$ vertices, in the transitive order. Then every edge between them points from $V_1$ to $V_2$, so
\[
\mathcal R^{ab}_{\ell\ell'}-\mathcal R^{ba}_{\ell\ell'}\ge\bar a/2\qquad\text{for all }\ell\in V_1,\ \ell'\in V_2 .
\]

\emph{Step 5: averaging gives a contradiction.} Let $U^c_i=r^{-1}\sum_{\ell\in V_i}\rho^\ell_c$ be the average Gram vector of group $i$ for the
coordinate $c$. Put $\kappa=\max_cQ_{cc}$; by Cauchy--Schwarz $|\mathcal R^{cc}_{\ell\ell'}|\le Q_{cc}\le\kappa$, so also $|\mathsf L_c(q)|\le\kappa$. Expanding
the squares, with $\mathcal R^{cc}_{\ell\ell}=Q_{cc}$ on the diagonal and $|\mathcal R^{cc}_{\ell\ell'}-\mathsf L_c(q)|\le\eta$ off it, each group satisfies
\[
\norm{U^c_i}^2=\frac{Q_{cc}}r+\Big(1-\frac1r\Big)\,\underset{\ell\neq\ell'\in V_i}{\mathrm{avg}}\,\mathcal R^{cc}_{\ell\ell'}\le\frac{Q_{cc}}r+\Big(1-\frac1r\Big)\big(\mathsf L_c(q)+\eta\big)\le\kappa+\eta,
\]
and the cross-inner product satisfies $\ip{U^c_1}{U^c_2}=r^{-2}\sum_{\ell\in V_1,\ell'\in V_2}\mathcal R^{cc}_{\ell\ell'}\ge\mathsf L_c(q)-\eta$, so
\[
\norm{U^c_1-U^c_2}^2=\norm{U^c_1}^2+\norm{U^c_2}^2-2\ip{U^c_1}{U^c_2}\le\frac2r\big(Q_{cc}-\mathsf L_c(q)\big)+4\eta\le\frac{4\kappa}r+4\eta
\]
for $c\in\{a,b\}$ (using $Q_{cc}-\mathsf L_c(q)\le2\kappa$). Now consider the averages of $\mathcal R^{ab}$ and $\mathcal R^{ba}$ over $V_1\times V_2$,
\[
\bar x=\ip{U^a_1}{U^b_2},\qquad\bar y=\ip{U^b_1}{U^a_2}.
\]
By Step 4, $\bar x-\bar y\ge\bar a/2$. On the other hand, adding and subtracting $\ip{U^a_2}{U^b_2}=\ip{U^b_2}{U^a_2}$ gives
\[
|\bar x-\bar y|=\big|\ip{U^a_1-U^a_2}{U^b_2}+\ip{U^a_2}{U^b_2-U^b_1}\big|\le2\sqrt{\kappa+\eta}\,\Big(\frac{4\kappa}r+4\eta\Big)^{1/2}.
\]
For $r$ large and $\eta$ small the right side is below $\bar a/2$, a contradiction. Hence $\mathcal A_{ab}=0$ on the support of $T_{12}$. Since $T_{12}$
lies in its support a.s., $\mathcal R^{ab}_{12}=\mathcal R^{ba}_{12}$ a.s., for all $a\neq b$.
\end{proof}

\paragraph{Verification of the hypotheses in \cref{thm:mgordon}.}
\begin{itemize}[nosep]
\item \emph{\Cref{lem:gg}.} It applies to $\pi^u_t$ with $\mathcal H=-m\log Z_R(t)$. The covariances $\prod_j(\Lambda^{q,\lambda^j})^{n_j}$ are divided by their
(finite) supremum over the shell, which does not change the GG identities. They have constant diagonal on the shell, and
$v_n=O(\beta m\sqrt n+\tau_n)=o(\tau_n^2)$ (Step~3 of the proof of \cref{thm:mgordon}).
\item \emph{Limit identities.} The identities pass from the monomials $\prod_j(\Lambda^{q,\lambda^j})^{n_j}$ to polynomials by linearity, to continuous $\varphi$
by Stone--Weierstrass (the arrays are bounded), to bounded measurable $\varphi$ by a monotone-class argument, and to all
$\lambda\in[-1,1]^k$ by continuity. Limits in distribution preserve exchangeability, the Gram structure and the constant diagonal. A
countable family of monomials and continuous $\Phi$ therefore suffices in Step~4 of the proof of \cref{thm:mgordon}.
\item \emph{\Cref{lem:near,fact:sync}.} Their hypotheses are exactly these properties of the limiting arrays $T_{\ell\ell'}$ and $\Lambda^{q,\lambda}$.
\end{itemize}

\section{Scripts}\label{app:scripts}
All scripts are Python 3 (\texttt{numpy}, \texttt{scipy}) and are in \texttt{scripts/}, available on GitHub\footnote{\url{https://github.com/DBosch0/Gaussian-Comparison-Formalization/tree/master/python}.}; run them from that directory. Logs of the runs
reported above are in \texttt{results/}.
\begin{longtable}{>{\ttfamily}p{3.3cm}p{11.5cm}}\toprule
\normalfont file & purpose / claim supported\\\midrule
rsbcheck.py & Two-level nested identity on Gram shells with exact constants, sym/skew split, zero-temperature one-sided
comparison for $k=1,2$ (\cref{prop:rsb,thm:rsb}, \cref{tab:rsb}).\\
rsbcheck2.py & The $k=2$, $(\beta,m,t)=(1,0.3,0.7)$ identity check with $16000$ samples (\cref{tab:rsb}).\\
rsbskew.py & $k=2$ rotation-orbit test: the skew term makes $\frac d{dt}F$ negative (\cref{rem:rsb}, \cref{tab:rsb}).\\
skewdecomp.py & Exact skew decomposition (\cref{lem:skewdec}) on random measures, $k=2,3$.\\
orbitscale.py & Large-$n$ orbit model: intra-basin skew $=-2/c_2$, inter-basin scaling $\sqrt n$ (\cref{cor:intra}, \cref{rem:regimes},
\cref{tab:skewscale}, \cref{fig:static}(a,c)).\\
crossing.py & Zero-temperature level-crossing identity (\cref{prop:crossing}, \cref{tab:skewscale}, \cref{fig:static}(d)). Default: $40\times40$
sets at $p=20$; \texttt{small}: $12\times10$ sets at $p=10$ with the non-degeneracy check; \texttt{rank}: the check alone
(\cref{rem:crossing-size}).\\
orbitzeroT.py & Finite-$n$ counterexample for $k=2$, exact inner maximisation (\cref{prop:counter}, \cref{tab:skewscale},
\cref{fig:static}(b)).\\
gammacheck.py & Monte Carlo check of the off-shell covariance formula with the matrix $\gamma$-term (\cref{lem:offshell}).\\\bottomrule
\end{longtable}

\end{document}